\documentclass{article}
\makeatletter

\usepackage[verbose=true,letterpaper]{geometry}
\AtBeginDocument{
  \newgeometry{
    textheight=9in,
    textwidth=5.5in,
    top=1in,
    headheight=12pt,
    headsep=25pt,
    footskip=30pt
  }
}

\renewcommand{\normalsize}{%
  \@setfontsize\normalsize\@xpt\@xipt
  \abovedisplayskip      7\p@ \@plus 2\p@ \@minus 5\p@
  \abovedisplayshortskip \z@ \@plus 3\p@
  \belowdisplayskip      \abovedisplayskip
  \belowdisplayshortskip 4\p@ \@plus 3\p@ \@minus 3\p@
}
\normalsize
\renewcommand{\small}{%
  \@setfontsize\small\@ixpt\@xpt
  \abovedisplayskip      6\p@ \@plus 1.5\p@ \@minus 4\p@
  \abovedisplayshortskip \z@  \@plus 2\p@
  \belowdisplayskip      \abovedisplayskip
  \belowdisplayshortskip 3\p@ \@plus 2\p@   \@minus 2\p@
}
\renewcommand{\footnotesize}{\@setfontsize\footnotesize\@ixpt\@xpt}
\renewcommand{\scriptsize}{\@setfontsize\scriptsize\@viipt\@viiipt}
\renewcommand{\tiny}{\@setfontsize\tiny\@vipt\@viipt}
\renewcommand{\large}{\@setfontsize\large\@xiipt{14}}
\renewcommand{\Large}{\@setfontsize\Large\@xivpt{16}}
\renewcommand{\LARGE}{\@setfontsize\LARGE\@xviipt{20}}
\renewcommand{\huge}{\@setfontsize\huge\@xxpt{23}}
\renewcommand{\Huge}{\@setfontsize\Huge\@xxvpt{28}}

\providecommand{\section}{}
\renewcommand{\section}{%
  \@startsection{section}{1}{\z@}%
                {-2.0ex \@plus -0.5ex \@minus -0.2ex}%
                { 1.5ex \@plus  0.3ex \@minus  0.2ex}%
                {\large\bf\raggedright}%
}
\providecommand{\subsection}{}
\renewcommand{\subsection}{%
  \@startsection{subsection}{2}{\z@}%
                {-1.8ex \@plus -0.5ex \@minus -0.2ex}%
                { 0.8ex \@plus  0.2ex}%
                {\normalsize\bf\raggedright}%
}
\providecommand{\subsubsection}{}
\renewcommand{\subsubsection}{%
  \@startsection{subsubsection}{3}{\z@}%
                {-1.5ex \@plus -0.5ex \@minus -0.2ex}%
                { 0.5ex \@plus  0.2ex}%
                {\normalsize\bf\raggedright}%
}
\providecommand{\paragraph}{}
\renewcommand{\paragraph}{%
  \@startsection{paragraph}{4}{\z@}%
                {1.5ex \@plus 0.5ex \@minus 0.2ex}%
                {-1em}%
                {\normalsize\bf}%
}
\providecommand{\subparagraph}{}
\renewcommand{\subparagraph}{%
  \@startsection{subparagraph}{5}{\z@}%
                {1.5ex \@plus 0.5ex \@minus 0.2ex}%
                {-1em}%
                {\normalsize\bf}%
}

\newlength{\@neuripsabovecaptionskip}
\newlength{\@neuripsbelowcaptionskip}

\renewenvironment{table}
  {\setlength{\abovecaptionskip}{\@neuripsbelowcaptionskip}%
   \setlength{\belowcaptionskip}{\@neuripsabovecaptionskip}%
   \@float{table}}
  {\end@float}

\renewcommand{\footnoterule}{\kern-3\p@ \hrule width 12pc \kern 2.6\p@}
\def\@listi  {\leftmargin\leftmargini}
\def\@listii {\leftmargin\leftmarginii
              \labelwidth\leftmarginii
              \advance\labelwidth-\labelsep
              \topsep  2\p@ \@plus 1\p@    \@minus 0.5\p@
              \parsep  1\p@ \@plus 0.5\p@ \@minus 0.5\p@
              \itemsep \parsep}
\def\@listiii{\leftmargin\leftmarginiii
              \labelwidth\leftmarginiii
              \advance\labelwidth-\labelsep
              \topsep    1\p@ \@plus 0.5\p@ \@minus 0.5\p@
              \parsep    \z@
              \partopsep 0.5\p@ \@plus 0\p@ \@minus 0.5\p@
              \itemsep \topsep}
\def\@listiv {\leftmargin\leftmarginiv
              \labelwidth\leftmarginiv
              \advance\labelwidth-\labelsep}
\def\@listv  {\leftmargin\leftmarginv
              \labelwidth\leftmarginv
              \advance\labelwidth-\labelsep}
\def\@listvi {\leftmargin\leftmarginvi
              \labelwidth\leftmarginvi
              \advance\labelwidth-\labelsep}

\providecommand{\maketitle}{}
\renewcommand{\maketitle}{%
  \par
  \begingroup
    \renewcommand{\thefootnote}{\fnsymbol{footnote}}
    \renewcommand{\@makefnmark}{\hbox to \z@{$^{\@thefnmark}$\hss}}
    \long\def\@makefntext##1{%
      \parindent 1em\noindent
      \hbox to 1.8em{\hss $\m@th ^{\@thefnmark}$}##1
    }
    \thispagestyle{empty}
    \@maketitle
    \@thanks
    \@notice
  \endgroup
  \let\maketitle\relax
  \let\thanks\relax
}

\newcommand{\@toptitlebar}{
  \hrule height 4\p@
  \vskip 0.25in
  \vskip -\parskip%
}
\newcommand{\@bottomtitlebar}{
  \vskip 0.29in
  \vskip -\parskip
  \hrule height 1\p@
  \vskip 0.09in%
}

\providecommand{\@maketitle}{}
\renewcommand{\@maketitle}{%
  \vbox{%
    \hsize\textwidth
    \linewidth\hsize
    \vskip 0.1in
    \@toptitlebar
    \centering
    {\LARGE\bf \@title\par}
    \@bottomtitlebar
      \def\And{%
        \end{tabular}\hfil\linebreak[0]\hfil%
        \begin{tabular}[t]{c}\bf\rule{\z@}{24\p@}\ignorespaces%
      }
      \def\AND{%
        \end{tabular}\hfil\linebreak[4]\hfil%
        \begin{tabular}[t]{c}\bf\rule{\z@}{24\p@}\ignorespaces%
      }
      \begin{tabular}[t]{c}\bf\rule{\z@}{24\p@}\@author\end{tabular}%
    \vskip 0.3in \@minus 0.1in
  }
}

\newcommand{\ftype@noticebox}{8}
\newcommand{\@notice}{%
  \enlargethispage{2\baselineskip}%
  \@float{noticebox}[b]%
    \footnotesize\@noticestring%
  \end@float%
}

\renewenvironment{abstract}%
{%
  \vskip 0.075in%
  \centerline%
  {\large\bf Abstract}%
  \vspace{0.5ex}%
  \begin{quote}%
}
{
  \par%
  \end{quote}%
  \vskip 1ex%
}
\makeatother
\AtBeginDocument{\newgeometry{textheight=9.3in,textwidth=6in,top=0.85in,headheight=12pt,headsep=25pt,footskip=30pt}}

\usepackage[T1]{fontenc}
\usepackage[utf8]{inputenc}
\usepackage{lmodern}
\usepackage{microtype}
\usepackage{indentfirst}
\makeatletter
\newcommand{\@noticestring}{Preprint.}
\renewenvironment{abstract}
  {\vskip 0.075in\centerline{\large\bf\abstractname}\vspace{0.5ex}\begin{quote}}
  {\par\end{quote}\vskip 1ex}
\makeatother

\usepackage{amsmath,amssymb,amsfonts}
\usepackage{amsthm}
\usepackage{mathrsfs}
\usepackage{graphicx}
\usepackage{multirow}
\usepackage{float}
\usepackage{placeins}
\usepackage{array}
\usepackage{booktabs}
\usepackage{colortbl}
\usepackage{pifont}
\usepackage{tabularx}
\usepackage{longtable}
\usepackage{makecell}
\usepackage{algorithm}
\usepackage{algorithmicx}
\usepackage{algpseudocode}
\usepackage[american,shorthands=off]{babel}
\usepackage{caption}
\AtBeginDocument{\setlength{\textfloatsep}{14pt plus 3pt minus 4pt}\setlength{\floatsep}{12pt plus 2pt minus 3pt}\setlength{\intextsep}{12pt plus 3pt minus 3pt}}

\AddToHook{env/algorithmic/begin}{\small}
\makeatletter
\g@addto@macro\@floatboxreset{\def\tmp@tab{table}\ifx\@captype\tmp@tab\small\renewcommand{\arraystretch}{1.2}\fi}
\def\intv@cut#1 [#2]#3\@nil{[#2]}
\def\intv@name\FN#1{\expandafter\expandafter\expandafter\intv@cut\csname FN:#1\endcsname\@nil}
\DeclareRobustCommand{\intv}[1]{{\fontsize{7.6}{9}\selectfont\color{tabgrey}\intv@name#1}}
\makeatother
\newenvironment{tablenotes}
  {\par\vspace{3pt}\begin{list}{}{\setlength{\leftmargin}{0pt}\setlength{\labelwidth}{0pt}\setlength{\labelsep}{0pt}%
   \setlength{\itemsep}{1pt}\setlength{\parsep}{0pt}\setlength{\topsep}{0pt}}\footnotesize}
  {\end{list}}

\usepackage{xcolor}
\usepackage{tikz}
\usetikzlibrary{arrows.meta}
\definecolor{linkblue}{RGB}{0,68,170}
\definecolor{tabgrey}{RGB}{82,90,100}
\definecolor{tabblue}{RGB}{229,238,249}
\usepackage[colorlinks=true,citecolor=linkblue,urlcolor=linkblue,linkcolor=linkblue,breaklinks=true]{hyperref}
\usepackage[autostyle=false,style=english]{csquotes}
\usepackage[backend=biber,bibstyle=authoryear,citestyle=numeric-comp,labelnumber=true,sorting=nyt,dashed=false,giveninits=true,useprefix=true,maxbibnames=10,minbibnames=8,doi=true,url=true,eprint=false,isbn=false,language=american,autolang=other]{biblatex}
\DeclareNameAlias{sortname}{family-given}
\DeclareNameAlias{author}{family-given}
\DeclareNameAlias{editor}{family-given}
\DeclareDelimFormat[bib,biblist]{finalnamedelim}{\addspace\&\space}
\DeclareFieldFormat*{title}{#1\isdot}
\DeclareFieldFormat[book,report,thesis]{title}{\mkbibemph{#1}\isdot}
\DeclareFieldFormat{extradate}{}
\DeclareFieldFormat[article]{volume}{\mkbibbold{#1}}
\DeclareFieldFormat{url}{\url{#1}}
\DeclareFieldFormat{doi}{\url{https://doi.org/#1}}
\DeclareFieldFormat{labelnumberwidth}{\mkbibbrackets{#1}}
\renewbibmacro*{volume+number+eid}{\printfield{volume}\printfield[parens]{number}\setunit{\addcolon\space}\printfield{eid}}
\renewbibmacro*{in:}{\ifentrytype{article}{}{\printtext{\bibstring{in}\addspace}}}
\AtEveryBibitem{\clearfield{urlyear}\clearlist{language}\iffieldundef{eprint}{\iffieldundef{doi}{}{\clearfield{url}}}{\clearfield{doi}\clearfield{note}}}
\defbibenvironment{bibliography}{\list{\printtext[labelnumberwidth]{\printfield{labelnumber}}}{\setlength{\labelwidth}{\labelnumberwidth}\setlength{\leftmargin}{\labelwidth}\setlength{\labelsep}{\biblabelsep}\addtolength{\leftmargin}{\labelsep}\setlength{\itemsep}{\bibitemsep}\setlength{\parsep}{\bibparsep}}}{\endlist}{\item}

\theoremstyle{plain}
\newtheorem{theorem}{Theorem}
\newtheorem{proposition}[theorem]{Proposition}
\newtheorem{corollary}[theorem]{Corollary}
\newtheorem{lemma}{Lemma}
\theoremstyle{definition}
\newtheorem{assumption}{Assumption}

\newcommand{\ev}{e}                         
\newcommand{\Hh}{H}                         
\newcommand{\rs}{r}                         
\newcommand{\rH}{r_{\mathrm{H}}}            
\newcommand{\rL}{r_{\mathrm{L}}}            
\newcommand{\thr}{\tau}                     
\newcommand{\thrhat}{\hat{\tau}}            
\newcommand{\Lg}{L}                         
\newcommand{\Rhat}{\widehat{R}}             
\newcommand{\FI}{F}                         
\newcommand{\ind}{\mathbf{1}}               
\newcommand{\alphalev}{\alpha}
\newcommand{\ncal}{n}
\newcommand{\E}{\mathbb{E}}
\newcommand{\hd}[1]{\textbf{#1}} 
\newcommand{\yes}{\ding{51}}
\newcommand{\partly}{\textcolor{tabgrey}{in part}}
\newcommand{\no}{\textcolor{tabgrey}{--}}
\newcommand{\focus}[1]{{\boldmath\bfseries #1}} 
\newcommand{\Prob}{\mathbb{P}}

\hypersetup{
  pdftitle={Memory in the Last Place: Stored Records for Coding Agents with a Bounded Net Loss},
  pdfauthor={Mehmet Iscan}
}

\title{Memory in the Last Place:\\
       Stored Records for Coding Agents\\
       with a Bounded Net Loss}
\author{Mehmet Iscan\thanks{Corresponding author. E-mail: \href{mailto:miscan@yildiz.edu.tr}{\texttt{miscan@yildiz.edu.tr}}.}\\
PythaLab, Yildiz Technical University\\
Istanbul, T\"urkiye}
\date{}

\DeclareRobustCommand{\FN}[1]{\ifcsname FN:#1\endcsname\csname FN:#1\endcsname\else\errmessage{no number #1}\fi}
\DeclareRobustCommand{\FNv}[1]{\ifcsname FNv:#1\endcsname\csname FNv:#1\endcsname\else\errmessage{no number #1}\fi}
\expandafter\def\csname FN:c1.beside.deceiving.loss1_price02.minus_record_first\endcsname{\ensuremath{+0.149} [0.038, 0.259]}
\expandafter\def\csname FN:c1.beside.deceiving.loss1_price02.minus_second_retry\endcsname{\ensuremath{-0.152} [\ensuremath{-0.296}, \ensuremath{-0.008}]}
\expandafter\def\csname FN:c1.beside.deceiving.loss1_price02.minus_stop\endcsname{\ensuremath{-0.103} [\ensuremath{-0.225}, 0.020]}
\expandafter\def\csname FN:c1.beside.open.loss1_price02.minus_record_first\endcsname{\ensuremath{-0.016} [\ensuremath{-0.035}, 0.003]}
\expandafter\def\csname FN:c1.beside.open.loss1_price02.minus_second_retry\endcsname{\ensuremath{+0.005} [\ensuremath{-0.041}, 0.051]}
\expandafter\def\csname FN:c1.beside.open.loss1_price02.minus_stop\endcsname{\ensuremath{+0.123} [0.087, 0.159]}
\expandafter\def\csname FN:c1.beside.right.loss1_price02.minus_record_first\endcsname{\ensuremath{-0.053} [\ensuremath{-0.083}, \ensuremath{-0.022}]}
\expandafter\def\csname FN:c1.beside.right.loss1_price02.minus_second_retry\endcsname{\ensuremath{+0.371} [0.302, 0.441]}
\expandafter\def\csname FN:c1.beside.right.loss1_price02.minus_stop\endcsname{\ensuremath{+0.489} [0.432, 0.546]}
\expandafter\def\csname FN:c1.beside.words.loss1_price02.minus_record_first\endcsname{\ensuremath{-0.023} [\ensuremath{-0.043}, \ensuremath{-0.002}]}
\expandafter\def\csname FN:c1.beside.words.loss1_price02.minus_second_retry\endcsname{\ensuremath{+0.015} [\ensuremath{-0.031}, 0.061]}
\expandafter\def\csname FN:c1.beside.words.loss1_price02.minus_stop\endcsname{\ensuremath{+0.132} [0.092, 0.173]}
\expandafter\def\csname FN:c1.beside.wrong.loss1_price02.minus_record_first\endcsname{\ensuremath{-0.004} [\ensuremath{-0.018}, 0.011]}
\expandafter\def\csname FN:c1.beside.wrong.loss1_price02.minus_second_retry\endcsname{\ensuremath{-0.082} [\ensuremath{-0.118}, \ensuremath{-0.045}]}
\expandafter\def\csname FN:c1.beside.wrong.loss1_price02.minus_stop\endcsname{\ensuremath{+0.036} [0.001, 0.060]}
\expandafter\def\csname FN:c4.beside.deceiving.loss1_price02.minus_record_first\endcsname{\ensuremath{+0.063} [\ensuremath{-0.112}, 0.239]}
\expandafter\def\csname FN:c4.beside.deceiving.loss1_price02.minus_second_retry\endcsname{\ensuremath{-0.187} [\ensuremath{-0.420}, 0.046]}
\expandafter\def\csname FN:c4.beside.deceiving.loss1_price02.minus_stop\endcsname{\ensuremath{-0.150} [\ensuremath{-0.366}, 0.065]}
\expandafter\def\csname FN:c4.beside.open.loss1_price02.minus_record_first\endcsname{\ensuremath{-0.011} [\ensuremath{-0.041}, 0.019]}
\expandafter\def\csname FN:c4.beside.open.loss1_price02.minus_second_retry\endcsname{\ensuremath{-0.016} [\ensuremath{-0.070}, 0.037]}
\expandafter\def\csname FN:c4.beside.open.loss1_price02.minus_stop\endcsname{\ensuremath{+0.072} [0.024, 0.119]}
\expandafter\def\csname FN:c4.beside.right.loss1_price02.minus_record_first\endcsname{\ensuremath{-0.047} [\ensuremath{-0.095}, 0.002]}
\expandafter\def\csname FN:c4.beside.right.loss1_price02.minus_second_retry\endcsname{\ensuremath{+0.461} [0.346, 0.576]}
\expandafter\def\csname FN:c4.beside.right.loss1_price02.minus_stop\endcsname{\ensuremath{+0.549} [0.453, 0.645]}
\expandafter\def\csname FN:c4.beside.words.loss1_price02.minus_record_first\endcsname{\ensuremath{-0.010} [\ensuremath{-0.024}, 0.005]}
\expandafter\def\csname FN:c4.beside.words.loss1_price02.minus_second_retry\endcsname{\ensuremath{+0.097} [0.016, 0.177]}
\expandafter\def\csname FN:c4.beside.words.loss1_price02.minus_stop\endcsname{\ensuremath{+0.185} [0.107, 0.262]}
\expandafter\def\csname FN:c4.beside.wrong.loss1_price02.minus_record_first\endcsname{\ensuremath{+0.00175} [\ensuremath{-0.00004}, 0.00354]}
\expandafter\def\csname FN:c4.beside.wrong.loss1_price02.minus_second_retry\endcsname{\ensuremath{-0.018} [\ensuremath{-0.087}, 0.050]}
\expandafter\def\csname FN:c4.beside.wrong.loss1_price02.minus_stop\endcsname{\ensuremath{+0.070} [\ensuremath{-0.009}, 0.120]}
\expandafter\def\csname FN:cn1.minus_second_retry\endcsname{\ensuremath{-0.003} [\ensuremath{-0.051}, 0.045]}
\expandafter\def\csname FN:cn1.minus_stop\endcsname{\ensuremath{+0.115} [0.075, 0.154]}
\expandafter\def\csname FN:cn4.minus_second_retry\endcsname{\ensuremath{+0.062} [\ensuremath{-0.015}, 0.139]}
\expandafter\def\csname FN:cn4.minus_stop\endcsname{\ensuremath{+0.150} [0.078, 0.221]}
\expandafter\def\csname FN:confirm.named.F2\endcsname{\ensuremath{+0.036} [0.001, 0.060]}
\expandafter\def\csname FN:confirm.named.F2.then.1\endcsname{\ensuremath{-0.103} [\ensuremath{-0.225}, 0.020]}
\expandafter\def\csname FN:confirm.named.F2.then.2\endcsname{\ensuremath{-0.207} [\ensuremath{-0.355}, \ensuremath{-0.059}]}
\expandafter\def\csname FN:confirm.named.F3\endcsname{\ensuremath{+0.015} [\ensuremath{-0.031}, 0.061]}
\expandafter\def\csname FN:cp1.deceiving.share_000.one_account.present_order.minus_two_retries\endcsname{\ensuremath{-9.6} [\ensuremath{-16.3}, \ensuremath{-0.3}]}
\expandafter\def\csname FN:cp1.deceiving.share_025.one_account.present_order.minus_two_retries\endcsname{\ensuremath{-3.5} [\ensuremath{-13.6}, 12.5]}
\expandafter\def\csname FN:cp1.deceiving.share_050.one_account.present_order.minus_two_retries\endcsname{\ensuremath{+16.2} [0.6, 30.3]}
\expandafter\def\csname FN:cp1.deceiving.share_075.one_account.present_order.minus_two_retries\endcsname{\ensuremath{+34.3} [20.5, 49.1]}
\expandafter\def\csname FN:cp1.deceiving.share_100.one_account.present_order.minus_two_retries\endcsname{\ensuremath{+53.3} [37.1, 68.8]}
\expandafter\def\csname FN:cp1.ordinary.share_000.one_account.present_order.minus_two_retries\endcsname{\ensuremath{-10.4} [\ensuremath{-15.2}, \ensuremath{-5.2}]}
\expandafter\def\csname FN:cp1.ordinary.share_025.one_account.present_order.minus_two_retries\endcsname{\ensuremath{+4.3} [\ensuremath{-1.0}, 10.0]}
\expandafter\def\csname FN:cp1.ordinary.share_050.one_account.present_order.minus_two_retries\endcsname{\ensuremath{+19.1} [12.6, 25.8]}
\expandafter\def\csname FN:cp1.ordinary.share_075.one_account.present_order.minus_two_retries\endcsname{\ensuremath{+32.9} [25.8, 42.5]}
\expandafter\def\csname FN:cp1.ordinary.share_100.one_account.present_order.minus_two_retries\endcsname{\ensuremath{+48.4} [38.9, 58.6]}
\expandafter\def\csname FN:cp4.deceiving.share_000.one_account.present_order.minus_two_retries\endcsname{\ensuremath{-8.0} [\ensuremath{-16.2}, 3.4]}
\expandafter\def\csname FN:cp4.deceiving.share_025.one_account.present_order.minus_two_retries\endcsname{\ensuremath{-2.5} [\ensuremath{-14.2}, 16.8]}
\expandafter\def\csname FN:cp4.deceiving.share_050.one_account.present_order.minus_two_retries\endcsname{\ensuremath{+19.4} [1.4, 38.0]}
\expandafter\def\csname FN:cp4.deceiving.share_075.one_account.present_order.minus_two_retries\endcsname{\ensuremath{+43.2} [25.9, 62.1]}
\expandafter\def\csname FN:cp4.deceiving.share_100.one_account.present_order.minus_two_retries\endcsname{\ensuremath{+66.6} [45.4, 87.5]}
\expandafter\def\csname FN:cp4.ordinary.share_000.one_account.present_order.minus_two_retries\endcsname{\ensuremath{-2.4} [\ensuremath{-10.6}, 7.2]}
\expandafter\def\csname FN:cp4.ordinary.share_025.one_account.present_order.minus_two_retries\endcsname{\ensuremath{+13.2} [4.7, 22.8]}
\expandafter\def\csname FN:cp4.ordinary.share_050.one_account.present_order.minus_two_retries\endcsname{\ensuremath{+28.5} [19.1, 40.3]}
\expandafter\def\csname FN:cp4.ordinary.share_075.one_account.present_order.minus_two_retries\endcsname{\ensuremath{+43.9} [32.7, 57.6]}
\expandafter\def\csname FN:cp4.ordinary.share_100.one_account.present_order.minus_two_retries\endcsname{\ensuremath{+60.1} [45.6, 75.6]}
\expandafter\def\csname FN:down.confirm.named.F2.then.0\endcsname{0.082 [0.045, 0.118]}
\expandafter\def\csname FN:down.plans_per_100.wrong-same.old\endcsname{13.0 [3.7, 23.1]}
\expandafter\def\csname FN:down.q4.last_place.loss1_price05.right-renamed-clean.minus_record_first\endcsname{0.043 [0.003, 0.109]}
\expandafter\def\csname FN:down.q4.last_place.loss1_price10.right-renamed-clean.minus_record_first\endcsname{0.067 [0.025, 0.134]}
\expandafter\def\csname FN:down.q4.misleading_record.first_without_check_per_100\endcsname{24.2 [6.1, 42.4]}
\expandafter\def\csname FN:down.q4.weaker_checks.shown.right-patch.own_first_minus_record_first_per_100\endcsname{7.4 [1.9, 13.0]}
\expandafter\def\csname FN:forum.first.level05.cost_aware.reward\endcsname{\ensuremath{+0.005} [0.004, 0.005]}
\expandafter\def\csname FN:forum.first.level05.gate.reward\endcsname{\ensuremath{-0.130} [\ensuremath{-0.133}, \ensuremath{-0.127}]}
\expandafter\def\csname FN:forum.second.level05.cost_aware.reward\endcsname{\ensuremath{+0.011} [0.010, 0.012]}
\expandafter\def\csname FN:forum.second.level05.gate.reward\endcsname{\ensuremath{-0.113} [\ensuremath{-0.116}, \ensuremath{-0.110}]}
\expandafter\def\csname FN:inwords.share_075.one_account.present_order.minus_two_retries\endcsname{\ensuremath{+13.1} [0.8, 25.3]}
\expandafter\def\csname FN:oracle.clean_page.deceiving.price02.errors_of_the_check\endcsname{0.306 [0.160, 0.465]}
\expandafter\def\csname FN:oracle.clean_page.deceiving.price02.one_draft_minus_order\endcsname{\ensuremath{+0.320} [0.176, 0.481]}
\expandafter\def\csname FN:oracle.clean_page.right-renamed-clean.price02.errors_of_the_check\endcsname{0.038 [0.000, 0.104]}
\expandafter\def\csname FN:oracle.clean_page.right-renamed-clean.price02.one_draft_minus_order\endcsname{\ensuremath{+0.054} [0.017, 0.120]}
\expandafter\def\csname FN:oracle.clean_page.wrong-renamed-clean.price02.errors_of_the_check\endcsname{0.014 [0.000, 0.038]}
\expandafter\def\csname FN:oracle.clean_page.wrong-renamed-clean.price02.one_draft_minus_order\endcsname{\ensuremath{+0.031} [0.016, 0.054]}
\expandafter\def\csname FN:pct.neg.q1.no_check.cost.wrong-far\endcsname{\ensuremath{-13.9} [\ensuremath{-22.2}, \ensuremath{-6.5}]}
\expandafter\def\csname FN:pct.neg.q1.no_check.cost.wrong-near\endcsname{\ensuremath{-13.9} [\ensuremath{-23.1}, \ensuremath{-4.6}]}
\expandafter\def\csname FN:pct.neg.q1.no_check.cost.wrong-same\endcsname{\ensuremath{-25.9} [\ensuremath{-35.2}, \ensuremath{-16.7}]}
\expandafter\def\csname FN:pct.neg.q4.no_check.cost.wrong-far\endcsname{\ensuremath{-9.3} [\ensuremath{-18.5}, 0.0]}
\expandafter\def\csname FN:pct.neg.q4.no_check.cost.wrong-near\endcsname{\ensuremath{-13.0} [\ensuremath{-21.3}, \ensuremath{-4.6}]}
\expandafter\def\csname FN:pct.neg.q4.no_check.cost.wrong-same\endcsname{\ensuremath{-25.0} [\ensuremath{-36.1}, \ensuremath{-13.9}]}
\expandafter\def\csname FN:pct.q1.no_check.gain.right-hint\endcsname{\ensuremath{+8.3} [\ensuremath{-0.9}, 17.6]}
\expandafter\def\csname FN:pct.q1.no_check.gain.right-patch\endcsname{\ensuremath{+59.3} [49.1, 69.4]}
\expandafter\def\csname FN:pct.q4.no_check.gain.right-hint\endcsname{\ensuremath{+7.4} [\ensuremath{-0.9}, 15.7]}
\expandafter\def\csname FN:pct.q4.no_check.gain.right-patch\endcsname{\ensuremath{+36.1} [25.9, 46.3]}
\expandafter\def\csname FN:public.check.own_tests_fail\endcsname{29.8 [27.7, 31.8]}
\expandafter\def\csname FN:public.check.own_tests_fail_right\endcsname{23.5 [21.9, 25.2]}
\expandafter\def\csname FN:public.check.reached\endcsname{10.7 [6.9, 13.3]}
\expandafter\def\csname FN:public.check.third_passes_wrong\endcsname{13.2 [9.6, 21.7]}
\expandafter\def\csname FN:public.check.third_right\endcsname{9.4 [6.9, 12.3]}
\expandafter\def\csname FN:public.check.wrong_first_fails\endcsname{41.6 [33.7, 46.7]}
\expandafter\def\csname FN:public.context.gain\endcsname{\ensuremath{+2.0} [0.7, 3.5]}
\expandafter\def\csname FN:public.context.gain_after_cut\endcsname{\ensuremath{+1.1} [\ensuremath{-0.1}, 2.3]}
\expandafter\def\csname FN:public.context.last_minus_always\endcsname{\ensuremath{+6.8} [3.9, 9.8]}
\expandafter\def\csname FN:public.context.loss_read_first\endcsname{9.5 [7.5, 12.7]}
\expandafter\def\csname FN:public.documents.always_minus_last\endcsname{\ensuremath{+3.9} [\ensuremath{-4.2}, 12.0]}
\expandafter\def\csname FN:public.documents.answer_given\endcsname{\ensuremath{+26.9} [3.7, 53.7]}
\expandafter\def\csname FN:public.documents.gain\endcsname{\ensuremath{+12.0} [2.8, 22.2]}
\expandafter\def\csname FN:public.documents.loss_read_first\endcsname{\ensuremath{-3.5} [\ensuremath{-6.1}, \ensuremath{-1.3}]}
\expandafter\def\csname FN:public.documents.m3.always_minus_last\endcsname{\ensuremath{+6.9} [2.4, 12.2]}
\expandafter\def\csname FN:public.documents.m3.gain\endcsname{\ensuremath{+8.8} [1.4, 17.5]}
\expandafter\def\csname FN:public.documents.m3.loss_read_first\endcsname{\ensuremath{-5.9} [\ensuremath{-10.1}, \ensuremath{-1.2}]}
\expandafter\def\csname FN:public.documents.v4pro.always_minus_last\endcsname{\ensuremath{+5.6} [\ensuremath{-8.3}, 19.4]}
\expandafter\def\csname FN:public.documents.v4pro.gain\endcsname{\ensuremath{+9.0} [\ensuremath{-3.1}, 23.1]}
\expandafter\def\csname FN:public.records.best.lines.some\endcsname{29.7 [27.2, 32.2]}
\expandafter\def\csname FN:public.records.best.lines.whole\endcsname{3.5 [2.8, 4.2]}
\expandafter\def\csname FN:public.records.code_base.lines.some\endcsname{28.4 [26.1, 30.8]}
\expandafter\def\csname FN:public.records.code_base.lines.whole\endcsname{4.0 [3.1, 5.0]}
\expandafter\def\csname FN:public.records.last_change.lines.some\endcsname{3.0 [2.0, 4.0]}
\expandafter\def\csname FN:public.records.last_change.lines.whole\endcsname{0.170 [0.001, 0.338]}
\expandafter\def\csname FN:public.records.named.lines.some\endcsname{3.1 [2.4, 3.8]}
\expandafter\def\csname FN:public.records.named.lines.whole\endcsname{0.3 [0.1, 0.5]}
\expandafter\def\csname FN:public.records.other_repository.lines.some\endcsname{12.8 [11.2, 14.4]}
\expandafter\def\csname FN:public.records.other_repository.lines.whole\endcsname{0.7 [0.4, 1.1]}
\expandafter\def\csname FN:public.records.random.lines.some\endcsname{1.2 [0.8, 1.7]}
\expandafter\def\csname FN:public.records.random.lines.whole\endcsname{0.0 [0.0, 0.0]}
\expandafter\def\csname FN:q1.weaker_checks.all.right-patch.own_first_minus_record_first_per_100\endcsname{0.0 [0.0, 0.0]}
\expandafter\def\csname FN:q1.weaker_checks.all.wrong-same.own_first_minus_record_first_per_100\endcsname{0.0 [0.0, 0.0]}
\expandafter\def\csname FN:q1.weaker_checks.half.right-patch.own_first_minus_record_first_per_100\endcsname{\ensuremath{-2.8} [\ensuremath{-6.5}, 0.0]}
\expandafter\def\csname FN:q1.weaker_checks.half.wrong-same.own_first_minus_record_first_per_100\endcsname{\ensuremath{+1.9} [0.0, 4.6]}
\expandafter\def\csname FN:q1.weaker_checks.shown.right-patch.own_first_minus_record_first_per_100\endcsname{\ensuremath{-2.8} [\ensuremath{-6.5}, 0.0]}
\expandafter\def\csname FN:q1.weaker_checks.shown.wrong-same.own_first_minus_record_first_per_100\endcsname{\ensuremath{+3.7} [0.9, 7.4]}
\expandafter\def\csname FN:q4.last_place.loss1_price02.deceiving.minus_record_first\endcsname{\ensuremath{+0.173} [\ensuremath{-0.047}, 0.398]}
\expandafter\def\csname FN:q4.last_place.loss1_price02.deceiving.minus_retry\endcsname{\ensuremath{-0.070} [\ensuremath{-0.249}, 0.101]}
\expandafter\def\csname FN:q4.last_place.loss1_price02.deceiving.minus_two_retries\endcsname{\ensuremath{-0.201} [\ensuremath{-0.424}, 0.021]}
\expandafter\def\csname FN:q4.last_place.loss1_price02.right-renamed-clean.minus_record_alone\endcsname{\ensuremath{+0.005} [\ensuremath{-0.071}, 0.065]}
\expandafter\def\csname FN:q4.last_place.loss1_price02.right-renamed-clean.minus_record_first\endcsname{\ensuremath{-0.029} [\ensuremath{-0.094}, 0.010]}
\expandafter\def\csname FN:q4.last_place.loss1_price02.right-renamed-clean.minus_retry\endcsname{\ensuremath{+0.487} [0.377, 0.595]}
\expandafter\def\csname FN:q4.last_place.loss1_price02.right-renamed-clean.minus_two_retries\endcsname{\ensuremath{+0.411} [0.284, 0.539]}
\expandafter\def\csname FN:q4.last_place.loss1_price02.wrong-renamed-clean.minus_record_alone\endcsname{\ensuremath{+0.066} [0.025, 0.110]}
\expandafter\def\csname FN:q4.last_place.loss1_price02.wrong-renamed-clean.minus_record_first\endcsname{\ensuremath{+0.004} [\ensuremath{-0.001}, 0.014]}
\expandafter\def\csname FN:q4.last_place.loss1_price02.wrong-renamed-clean.minus_retry\endcsname{\ensuremath{+0.073} [0.020, 0.136]}
\expandafter\def\csname FN:q4.last_place.loss1_price02.wrong-renamed-clean.minus_two_retries\endcsname{\ensuremath{-0.002} [\ensuremath{-0.069}, 0.069]}
\expandafter\def\csname FN:q4.misleading_record.first_with_check_per_100\endcsname{\ensuremath{-18.2} [\ensuremath{-36.4}, 0.0]}
\expandafter\def\csname FN:q4.weaker_checks.all.right-patch.own_first_minus_record_first_per_100\endcsname{0.0 [0.0, 0.0]}
\expandafter\def\csname FN:q4.weaker_checks.all.wrong-same.own_first_minus_record_first_per_100\endcsname{0.0 [0.0, 0.0]}
\expandafter\def\csname FN:q4.weaker_checks.half.right-patch.own_first_minus_record_first_per_100\endcsname{\ensuremath{-2.8} [\ensuremath{-7.4}, 0.9]}
\expandafter\def\csname FN:q4.weaker_checks.half.wrong-same.own_first_minus_record_first_per_100\endcsname{0.0 [\ensuremath{-3.7}, 3.7]}
\expandafter\def\csname FN:q4.weaker_checks.shown.right-patch.own_first_minus_record_first_per_100\endcsname{\ensuremath{-7.4} [\ensuremath{-13.0}, \ensuremath{-1.9}]}
\expandafter\def\csname FN:q4.weaker_checks.shown.wrong-same.own_first_minus_record_first_per_100\endcsname{\ensuremath{-0.9} [\ensuremath{-5.6}, 3.7]}
\expandafter\def\csname FN:same.with_a_deceiving_record.loss_1.minus_two_retries.ordinary_wrong\endcsname{\ensuremath{-0.111} [\ensuremath{-0.201}, \ensuremath{-0.014}]}
\expandafter\def\csname FN:same.with_a_deceiving_record.loss_1.minus_two_retries.right\endcsname{\ensuremath{+0.146} [0.000, 0.299]}
\expandafter\def\csname FN:same.with_a_deceiving_record.loss_2.minus_two_retries.deceiving\endcsname{\ensuremath{-0.417} [\ensuremath{-0.764}, \ensuremath{-0.076}]}
\expandafter\def\csname FN:second.one_account_without_stream_luck.deceiving.share_000.minus_two_retries\endcsname{\ensuremath{-19.9} [\ensuremath{-31.4}, \ensuremath{-0.2}]}
\expandafter\def\csname FN:up.confirm.named.F1\endcsname{0.461 [0.346, 0.576]}
\expandafter\def\csname FN:up.passing.deceiving.share_000.learner_of_the_last_draft.minus_present_order\endcsname{12.2 [\ensuremath{-1.1}, 24.8]}
\expandafter\def\csname FN:up.passing.deceiving.share_000.one_account.fallback_3.minus_present_order\endcsname{10.3 [0.3, 22.9]}
\expandafter\def\csname FN:up.public.documents.gain\endcsname{12.0 [2.8, 22.2]}
\expandafter\def\csname FN:up.public.documents.m3.gain\endcsname{8.8 [1.4, 17.5]}
\expandafter\def\csname FN:up.q1.weaker_checks.shown.wrong-same.own_first_minus_record_first_per_100\endcsname{3.7 [0.9, 7.4]}
\expandafter\def\csname FN:up.q4.last_place.loss0_price02.right-renamed-clean.minus_two_retries\endcsname{0.414 [0.291, 0.537]}
\expandafter\def\csname FN:up.q4.misleading_record.false_pass_minus_own_fresh_per_100\endcsname{15.2 [4.0, 26.3]}
\expandafter\def\csname FN:up.wide.deceiving.share_025.two_accounts_own_3.net\endcsname{22.2 [2.9, 53.3]}
\expandafter\def\csname FN:up.wide.ordinary.share_100.two_accounts_own_3.net\endcsname{79.4 [64.4, 93.4]}
\expandafter\def\csname FN:wide.deceiving.share_000.one_account.minus_one_retry\endcsname{\ensuremath{-2.7} [\ensuremath{-3.3}, 11.5]}
\expandafter\def\csname FN:wide.deceiving.share_000.one_account.minus_two_retries\endcsname{\ensuremath{-19.7} [\ensuremath{-31.6}, 1.1]}
\expandafter\def\csname FN:wide.deceiving.share_025.one_account.minus_one_retry\endcsname{\ensuremath{+1.7} [\ensuremath{-3.3}, 19.7]}
\expandafter\def\csname FN:wide.deceiving.share_025.one_account.minus_two_retries\endcsname{\ensuremath{-15.4} [\ensuremath{-29.8}, 8.7]}
\expandafter\def\csname FN:wide.deceiving.share_050.one_account.minus_one_retry\endcsname{\ensuremath{+12.1} [\ensuremath{-0.5}, 29.3]}
\expandafter\def\csname FN:wide.deceiving.share_050.one_account.minus_two_retries\endcsname{\ensuremath{-5.0} [\ensuremath{-23.4}, 17.8]}
\expandafter\def\csname FN:wide.deceiving.share_075.one_account.minus_one_retry\endcsname{\ensuremath{+24.0} [10.0, 40.6]}
\expandafter\def\csname FN:wide.deceiving.share_075.one_account.minus_two_retries\endcsname{\ensuremath{+6.6} [\ensuremath{-9.9}, 26.0]}
\expandafter\def\csname FN:wide.deceiving.share_100.one_account.minus_one_retry\endcsname{\ensuremath{+35.8} [20.3, 54.4]}
\expandafter\def\csname FN:wide.deceiving.share_100.one_account.minus_two_retries\endcsname{\ensuremath{+18.8} [0.9, 38.5]}
\expandafter\def\csname FN:wide.ordinary.share_000.one_account.minus_one_retry\endcsname{\ensuremath{+9.6} [2.5, 17.8]}
\expandafter\def\csname FN:wide.ordinary.share_000.one_account.minus_two_retries\endcsname{\ensuremath{-0.4} [\ensuremath{-8.7}, 9.7]}
\expandafter\def\csname FN:wide.ordinary.share_025.one_account.minus_one_retry\endcsname{\ensuremath{+22.7} [15.7, 31.6]}
\expandafter\def\csname FN:wide.ordinary.share_025.one_account.minus_two_retries\endcsname{\ensuremath{+12.9} [3.8, 23.3]}
\expandafter\def\csname FN:wide.ordinary.share_050.one_account.minus_one_retry\endcsname{\ensuremath{+36.7} [27.2, 45.6]}
\expandafter\def\csname FN:wide.ordinary.share_050.one_account.minus_two_retries\endcsname{\ensuremath{+26.8} [15.3, 37.4]}
\expandafter\def\csname FN:wide.ordinary.share_075.one_account.minus_one_retry\endcsname{\ensuremath{+49.4} [37.8, 60.8]}
\expandafter\def\csname FN:wide.ordinary.share_075.one_account.minus_two_retries\endcsname{\ensuremath{+39.4} [26.2, 53.5]}
\expandafter\def\csname FN:wide.ordinary.share_100.one_account.minus_one_retry\endcsname{\ensuremath{+63.3} [48.4, 76.6]}
\expandafter\def\csname FN:wide.ordinary.share_100.one_account.minus_two_retries\endcsname{\ensuremath{+53.2} [36.6, 69.3]}
\expandafter\def\csname FN:words.after_retry.in_words.minus_one_retry\endcsname{\ensuremath{+0.210} [0.110, 0.324]}
\expandafter\def\csname FN:words.after_retry.in_words.minus_second_retry\endcsname{\ensuremath{+0.135} [0.028, 0.255]}
\expandafter\def\csname FN:words.after_retry.wrong_most_similar.minus_one_retry\endcsname{\ensuremath{+0.019} [\ensuremath{-0.017}, 0.069]}
\expandafter\def\csname FN:words.after_retry.wrong_most_similar.minus_second_retry\endcsname{\ensuremath{-0.057} [\ensuremath{-0.113}, 0.007]}
\expandafter\def\csname FN:words.own_plans.clean_then_beside_at_0.in_words_minus_this\endcsname{\ensuremath{+0.092} [\ensuremath{-0.028}, 0.220]}
\expandafter\def\csname FNv:c1.beside.deceiving.failed_starts\endcsname{46}
\expandafter\def\csname FNv:c1.beside.deceiving.loss1_price02.minus_record_first\endcsname{\ensuremath{+0.149}}
\expandafter\def\csname FNv:c1.beside.deceiving.loss1_price02.minus_second_retry\endcsname{\ensuremath{-0.152}}
\expandafter\def\csname FNv:c1.beside.deceiving.loss1_price02.minus_stop\endcsname{\ensuremath{-0.103}}
\expandafter\def\csname FNv:c1.beside.open.loss1_price02.minus_record_first\endcsname{\ensuremath{-0.016}}
\expandafter\def\csname FNv:c1.beside.open.loss1_price02.minus_second_retry\endcsname{\ensuremath{+0.005}}
\expandafter\def\csname FNv:c1.beside.open.loss1_price02.minus_stop\endcsname{\ensuremath{+0.123}}
\expandafter\def\csname FNv:c1.beside.right.loss1_price02.minus_record_first\endcsname{\ensuremath{-0.053}}
\expandafter\def\csname FNv:c1.beside.right.loss1_price02.minus_second_retry\endcsname{\ensuremath{+0.371}}
\expandafter\def\csname FNv:c1.beside.right.loss1_price02.minus_stop\endcsname{\ensuremath{+0.489}}
\expandafter\def\csname FNv:c1.beside.words.loss1_price02.minus_record_first\endcsname{\ensuremath{-0.023}}
\expandafter\def\csname FNv:c1.beside.words.loss1_price02.minus_second_retry\endcsname{\ensuremath{+0.015}}
\expandafter\def\csname FNv:c1.beside.words.loss1_price02.minus_stop\endcsname{\ensuremath{+0.132}}
\expandafter\def\csname FNv:c1.beside.wrong.loss1_price02.minus_record_first\endcsname{\ensuremath{-0.004}}
\expandafter\def\csname FNv:c1.beside.wrong.loss1_price02.minus_second_retry\endcsname{\ensuremath{-0.082}}
\expandafter\def\csname FNv:c1.beside.wrong.loss1_price02.minus_stop\endcsname{\ensuremath{+0.036}}
\expandafter\def\csname FNv:c1.failed_starts\endcsname{143}
\expandafter\def\csname FNv:c4.beside.deceiving.failed_starts\endcsname{25}
\expandafter\def\csname FNv:c4.beside.deceiving.loss1_price02.minus_record_first\endcsname{\ensuremath{+0.063}}
\expandafter\def\csname FNv:c4.beside.deceiving.loss1_price02.minus_second_retry\endcsname{\ensuremath{-0.187}}
\expandafter\def\csname FNv:c4.beside.deceiving.loss1_price02.minus_stop\endcsname{\ensuremath{-0.150}}
\expandafter\def\csname FNv:c4.beside.open.loss1_price02.minus_record_first\endcsname{\ensuremath{-0.011}}
\expandafter\def\csname FNv:c4.beside.open.loss1_price02.minus_second_retry\endcsname{\ensuremath{-0.016}}
\expandafter\def\csname FNv:c4.beside.open.loss1_price02.minus_stop\endcsname{\ensuremath{+0.072}}
\expandafter\def\csname FNv:c4.beside.right.loss1_price02.minus_record_first\endcsname{\ensuremath{-0.047}}
\expandafter\def\csname FNv:c4.beside.right.loss1_price02.minus_second_retry\endcsname{\ensuremath{+0.461}}
\expandafter\def\csname FNv:c4.beside.right.loss1_price02.minus_stop\endcsname{\ensuremath{+0.549}}
\expandafter\def\csname FNv:c4.beside.words.loss1_price02.minus_record_first\endcsname{\ensuremath{-0.010}}
\expandafter\def\csname FNv:c4.beside.words.loss1_price02.minus_second_retry\endcsname{\ensuremath{+0.097}}
\expandafter\def\csname FNv:c4.beside.words.loss1_price02.minus_stop\endcsname{\ensuremath{+0.185}}
\expandafter\def\csname FNv:c4.beside.wrong.loss1_price02.minus_record_first\endcsname{\ensuremath{+0.002}}
\expandafter\def\csname FNv:c4.beside.wrong.loss1_price02.minus_second_retry\endcsname{\ensuremath{-0.018}}
\expandafter\def\csname FNv:c4.beside.wrong.loss1_price02.minus_stop\endcsname{\ensuremath{+0.070}}
\expandafter\def\csname FNv:c4.failed_starts\endcsname{61}
\expandafter\def\csname FNv:choosers.deceiving.share_000.best_plan.minus_order_one_account\endcsname{\ensuremath{+19.7}}
\expandafter\def\csname FNv:choosers.deceiving.share_000.best_single_arm.minus_order_one_account\endcsname{\ensuremath{+2.7}}
\expandafter\def\csname FNv:choosers.deceiving.share_000.epsilon_greedy.minus_order_one_account\endcsname{\ensuremath{-9.6}}
\expandafter\def\csname FNv:choosers.deceiving.share_000.explore_10.minus_order_one_account\endcsname{\ensuremath{-7.4}}
\expandafter\def\csname FNv:choosers.deceiving.share_000.first_form.minus_order_one_account\endcsname{\ensuremath{-11.8}}
\expandafter\def\csname FNv:choosers.deceiving.share_000.fixed_record_then_retry.lowest_against_one_retry\endcsname{\ensuremath{-62.0}}
\expandafter\def\csname FNv:choosers.deceiving.share_000.order_one_account.drafts.value\endcsname{159.6}
\expandafter\def\csname FNv:choosers.deceiving.share_000.order_one_account.net\endcsname{21.7}
\expandafter\def\csname FNv:choosers.deceiving.share_000.plan_explore_10.minus_order_one_account\endcsname{\ensuremath{-1.2}}
\expandafter\def\csname FNv:choosers.deceiving.share_000.plan_thompson.minus_order_one_account\endcsname{\ensuremath{+1.9}}
\expandafter\def\csname FNv:choosers.deceiving.share_000.plan_ucb1.minus_order_one_account\endcsname{\ensuremath{-4.1}}
\expandafter\def\csname FNv:choosers.deceiving.share_000.thompson.minus_order_one_account\endcsname{\ensuremath{-5.4}}
\expandafter\def\csname FNv:choosers.deceiving.share_000.ucb1.minus_order_one_account\endcsname{\ensuremath{-8.9}}
\expandafter\def\csname FNv:choosers.deceiving.share_025.best_plan.minus_order_one_account\endcsname{\ensuremath{+15.4}}
\expandafter\def\csname FNv:choosers.deceiving.share_025.best_single_arm.minus_order_one_account\endcsname{\ensuremath{-1.7}}
\expandafter\def\csname FNv:choosers.deceiving.share_025.epsilon_greedy.minus_order_one_account\endcsname{\ensuremath{-12.3}}
\expandafter\def\csname FNv:choosers.deceiving.share_025.explore_10.minus_order_one_account\endcsname{\ensuremath{-7.6}}
\expandafter\def\csname FNv:choosers.deceiving.share_025.first_form.minus_order_one_account\endcsname{\ensuremath{-8.9}}
\expandafter\def\csname FNv:choosers.deceiving.share_025.order_one_account.net\endcsname{25.7}
\expandafter\def\csname FNv:choosers.deceiving.share_025.plan_explore_10.minus_order_one_account\endcsname{\ensuremath{-0.4}}
\expandafter\def\csname FNv:choosers.deceiving.share_025.plan_thompson.minus_order_one_account\endcsname{\ensuremath{+1.0}}
\expandafter\def\csname FNv:choosers.deceiving.share_025.plan_ucb1.minus_order_one_account\endcsname{\ensuremath{-1.0}}
\expandafter\def\csname FNv:choosers.deceiving.share_025.thompson.minus_order_one_account\endcsname{\ensuremath{-8.0}}
\expandafter\def\csname FNv:choosers.deceiving.share_025.ucb1.minus_order_one_account\endcsname{\ensuremath{-8.1}}
\expandafter\def\csname FNv:choosers.deceiving.share_050.best_plan.minus_order_one_account\endcsname{\ensuremath{+5.0}}
\expandafter\def\csname FNv:choosers.deceiving.share_050.best_single_arm.minus_order_one_account\endcsname{\ensuremath{-8.7}}
\expandafter\def\csname FNv:choosers.deceiving.share_050.epsilon_greedy.minus_order_one_account\endcsname{\ensuremath{-16.1}}
\expandafter\def\csname FNv:choosers.deceiving.share_050.explore_10.minus_order_one_account\endcsname{\ensuremath{-10.8}}
\expandafter\def\csname FNv:choosers.deceiving.share_050.first_form.minus_order_one_account\endcsname{\ensuremath{-11.0}}
\expandafter\def\csname FNv:choosers.deceiving.share_050.order_one_account.net\endcsname{36.4}
\expandafter\def\csname FNv:choosers.deceiving.share_050.plan_explore_10.minus_order_one_account\endcsname{\ensuremath{-2.7}}
\expandafter\def\csname FNv:choosers.deceiving.share_050.plan_thompson.minus_order_one_account\endcsname{\ensuremath{-2.5}}
\expandafter\def\csname FNv:choosers.deceiving.share_050.plan_ucb1.minus_order_one_account\endcsname{\ensuremath{-3.5}}
\expandafter\def\csname FNv:choosers.deceiving.share_050.thompson.minus_order_one_account\endcsname{\ensuremath{-11.6}}
\expandafter\def\csname FNv:choosers.deceiving.share_050.ucb1.minus_order_one_account\endcsname{\ensuremath{-10.5}}
\expandafter\def\csname FNv:choosers.deceiving.share_075.best_plan.minus_order_one_account\endcsname{\ensuremath{+0.5}}
\expandafter\def\csname FNv:choosers.deceiving.share_075.best_single_arm.minus_order_one_account\endcsname{\ensuremath{-3.2}}
\expandafter\def\csname FNv:choosers.deceiving.share_075.epsilon_greedy.minus_order_one_account\endcsname{\ensuremath{-14.7}}
\expandafter\def\csname FNv:choosers.deceiving.share_075.explore_10.minus_order_one_account\endcsname{\ensuremath{-9.3}}
\expandafter\def\csname FNv:choosers.deceiving.share_075.first_form.minus_order_one_account\endcsname{\ensuremath{-13.2}}
\expandafter\def\csname FNv:choosers.deceiving.share_075.order_one_account.net\endcsname{48.7}
\expandafter\def\csname FNv:choosers.deceiving.share_075.plan_explore_10.minus_order_one_account\endcsname{\ensuremath{-4.4}}
\expandafter\def\csname FNv:choosers.deceiving.share_075.plan_thompson.minus_order_one_account\endcsname{\ensuremath{-4.1}}
\expandafter\def\csname FNv:choosers.deceiving.share_075.plan_ucb1.minus_order_one_account\endcsname{\ensuremath{-5.3}}
\expandafter\def\csname FNv:choosers.deceiving.share_075.thompson.minus_order_one_account\endcsname{\ensuremath{-10.1}}
\expandafter\def\csname FNv:choosers.deceiving.share_075.ucb1.minus_order_one_account\endcsname{\ensuremath{-11.9}}
\expandafter\def\csname FNv:choosers.deceiving.share_100.best_plan.minus_order_one_account\endcsname{\ensuremath{+8.0}}
\expandafter\def\csname FNv:choosers.deceiving.share_100.best_single_arm.minus_order_one_account\endcsname{\ensuremath{+4.5}}
\expandafter\def\csname FNv:choosers.deceiving.share_100.epsilon_greedy.minus_order_one_account\endcsname{\ensuremath{-6.1}}
\expandafter\def\csname FNv:choosers.deceiving.share_100.explore_10.minus_order_one_account\endcsname{\ensuremath{-2.4}}
\expandafter\def\csname FNv:choosers.deceiving.share_100.first_form.minus_order_one_account\endcsname{\ensuremath{-11.9}}
\expandafter\def\csname FNv:choosers.deceiving.share_100.order_one_account.net\endcsname{60.1}
\expandafter\def\csname FNv:choosers.deceiving.share_100.plan_explore_10.minus_order_one_account\endcsname{\ensuremath{-1.4}}
\expandafter\def\csname FNv:choosers.deceiving.share_100.plan_thompson.minus_order_one_account\endcsname{\ensuremath{-0.5}}
\expandafter\def\csname FNv:choosers.deceiving.share_100.plan_ucb1.minus_order_one_account\endcsname{\ensuremath{-5.4}}
\expandafter\def\csname FNv:choosers.deceiving.share_100.thompson.minus_order_one_account\endcsname{\ensuremath{-1.3}}
\expandafter\def\csname FNv:choosers.deceiving.share_100.ucb1.minus_order_one_account\endcsname{\ensuremath{-8.4}}
\expandafter\def\csname FNv:choosers.ordinary.share_000.best_plan.minus_order_one_account\endcsname{\ensuremath{+0.4}}
\expandafter\def\csname FNv:choosers.ordinary.share_000.best_single_arm.minus_order_one_account\endcsname{\ensuremath{-8.4}}
\expandafter\def\csname FNv:choosers.ordinary.share_000.epsilon_greedy.minus_order_one_account\endcsname{\ensuremath{-13.8}}
\expandafter\def\csname FNv:choosers.ordinary.share_000.explore_10.minus_order_one_account\endcsname{\ensuremath{-10.1}}
\expandafter\def\csname FNv:choosers.ordinary.share_000.first_form.minus_order_one_account\endcsname{\ensuremath{-9.1}}
\expandafter\def\csname FNv:choosers.ordinary.share_000.order_one_account.drafts.value\endcsname{238.1}
\expandafter\def\csname FNv:choosers.ordinary.share_000.order_one_account.net\endcsname{25.0}
\expandafter\def\csname FNv:choosers.ordinary.share_000.plan_explore_10.minus_order_one_account\endcsname{\ensuremath{-3.1}}
\expandafter\def\csname FNv:choosers.ordinary.share_000.plan_thompson.minus_order_one_account\endcsname{\ensuremath{-2.8}}
\expandafter\def\csname FNv:choosers.ordinary.share_000.plan_ucb1.minus_order_one_account\endcsname{\ensuremath{-3.1}}
\expandafter\def\csname FNv:choosers.ordinary.share_000.thompson.minus_order_one_account\endcsname{\ensuremath{-9.9}}
\expandafter\def\csname FNv:choosers.ordinary.share_000.ucb1.minus_order_one_account\endcsname{\ensuremath{-9.1}}
\expandafter\def\csname FNv:choosers.ordinary.share_025.best_plan.minus_order_one_account\endcsname{\ensuremath{+0.5}}
\expandafter\def\csname FNv:choosers.ordinary.share_025.best_single_arm.minus_order_one_account\endcsname{\ensuremath{-6.7}}
\expandafter\def\csname FNv:choosers.ordinary.share_025.epsilon_greedy.minus_order_one_account\endcsname{\ensuremath{-16.6}}
\expandafter\def\csname FNv:choosers.ordinary.share_025.explore_10.minus_order_one_account\endcsname{\ensuremath{-11.5}}
\expandafter\def\csname FNv:choosers.ordinary.share_025.first_form.minus_order_one_account\endcsname{\ensuremath{-14.1}}
\expandafter\def\csname FNv:choosers.ordinary.share_025.order_one_account.net\endcsname{38.8}
\expandafter\def\csname FNv:choosers.ordinary.share_025.plan_explore_10.minus_order_one_account\endcsname{\ensuremath{-5.2}}
\expandafter\def\csname FNv:choosers.ordinary.share_025.plan_thompson.minus_order_one_account\endcsname{\ensuremath{-5.2}}
\expandafter\def\csname FNv:choosers.ordinary.share_025.plan_ucb1.minus_order_one_account\endcsname{\ensuremath{-7.6}}
\expandafter\def\csname FNv:choosers.ordinary.share_025.thompson.minus_order_one_account\endcsname{\ensuremath{-11.9}}
\expandafter\def\csname FNv:choosers.ordinary.share_025.ucb1.minus_order_one_account\endcsname{\ensuremath{-13.2}}
\expandafter\def\csname FNv:choosers.ordinary.share_050.best_plan.minus_order_one_account\endcsname{\ensuremath{+1.5}}
\expandafter\def\csname FNv:choosers.ordinary.share_050.best_single_arm.minus_order_one_account\endcsname{\ensuremath{-4.8}}
\expandafter\def\csname FNv:choosers.ordinary.share_050.epsilon_greedy.minus_order_one_account\endcsname{\ensuremath{-16.5}}
\expandafter\def\csname FNv:choosers.ordinary.share_050.explore_10.minus_order_one_account\endcsname{\ensuremath{-11.0}}
\expandafter\def\csname FNv:choosers.ordinary.share_050.first_form.minus_order_one_account\endcsname{\ensuremath{-17.9}}
\expandafter\def\csname FNv:choosers.ordinary.share_050.order_one_account.net\endcsname{52.5}
\expandafter\def\csname FNv:choosers.ordinary.share_050.plan_explore_10.minus_order_one_account\endcsname{\ensuremath{-6.7}}
\expandafter\def\csname FNv:choosers.ordinary.share_050.plan_thompson.minus_order_one_account\endcsname{\ensuremath{-5.3}}
\expandafter\def\csname FNv:choosers.ordinary.share_050.plan_ucb1.minus_order_one_account\endcsname{\ensuremath{-10.7}}
\expandafter\def\csname FNv:choosers.ordinary.share_050.thompson.minus_order_one_account\endcsname{\ensuremath{-10.2}}
\expandafter\def\csname FNv:choosers.ordinary.share_050.ucb1.minus_order_one_account\endcsname{\ensuremath{-16.2}}
\expandafter\def\csname FNv:choosers.ordinary.share_075.best_plan.minus_order_one_account\endcsname{\ensuremath{+2.6}}
\expandafter\def\csname FNv:choosers.ordinary.share_075.best_single_arm.minus_order_one_account\endcsname{\ensuremath{-2.6}}
\expandafter\def\csname FNv:choosers.ordinary.share_075.epsilon_greedy.minus_order_one_account\endcsname{\ensuremath{-14.1}}
\expandafter\def\csname FNv:choosers.ordinary.share_075.explore_10.minus_order_one_account\endcsname{\ensuremath{-7.6}}
\expandafter\def\csname FNv:choosers.ordinary.share_075.first_form.minus_order_one_account\endcsname{\ensuremath{-17.6}}
\expandafter\def\csname FNv:choosers.ordinary.share_075.order_one_account.net\endcsname{65.3}
\expandafter\def\csname FNv:choosers.ordinary.share_075.plan_explore_10.minus_order_one_account\endcsname{\ensuremath{-7.0}}
\expandafter\def\csname FNv:choosers.ordinary.share_075.plan_thompson.minus_order_one_account\endcsname{\ensuremath{-4.1}}
\expandafter\def\csname FNv:choosers.ordinary.share_075.plan_ucb1.minus_order_one_account\endcsname{\ensuremath{-12.6}}
\expandafter\def\csname FNv:choosers.ordinary.share_075.thompson.minus_order_one_account\endcsname{\ensuremath{-7.5}}
\expandafter\def\csname FNv:choosers.ordinary.share_075.ucb1.minus_order_one_account\endcsname{\ensuremath{-16.4}}
\expandafter\def\csname FNv:choosers.ordinary.share_100.best_plan.minus_order_one_account\endcsname{\ensuremath{+3.6}}
\expandafter\def\csname FNv:choosers.ordinary.share_100.best_single_arm.minus_order_one_account\endcsname{\ensuremath{-0.8}}
\expandafter\def\csname FNv:choosers.ordinary.share_100.epsilon_greedy.minus_order_one_account\endcsname{\ensuremath{-11.9}}
\expandafter\def\csname FNv:choosers.ordinary.share_100.explore_10.minus_order_one_account\endcsname{\ensuremath{-5.9}}
\expandafter\def\csname FNv:choosers.ordinary.share_100.first_form.minus_order_one_account\endcsname{\ensuremath{-16.5}}
\expandafter\def\csname FNv:choosers.ordinary.share_100.order_one_account.net\endcsname{79.4}
\expandafter\def\csname FNv:choosers.ordinary.share_100.plan_explore_10.minus_order_one_account\endcsname{\ensuremath{-8.1}}
\expandafter\def\csname FNv:choosers.ordinary.share_100.plan_thompson.minus_order_one_account\endcsname{\ensuremath{-3.3}}
\expandafter\def\csname FNv:choosers.ordinary.share_100.plan_ucb1.minus_order_one_account\endcsname{\ensuremath{-14.1}}
\expandafter\def\csname FNv:choosers.ordinary.share_100.thompson.minus_order_one_account\endcsname{\ensuremath{-4.8}}
\expandafter\def\csname FNv:choosers.ordinary.share_100.ucb1.minus_order_one_account\endcsname{\ensuremath{-16.5}}
\expandafter\def\csname FNv:cn1.minus_second_retry\endcsname{\ensuremath{-0.003}}
\expandafter\def\csname FNv:cn1.minus_stop\endcsname{\ensuremath{+0.115}}
\expandafter\def\csname FNv:cn4.minus_second_retry\endcsname{\ensuremath{+0.062}}
\expandafter\def\csname FNv:cn4.minus_stop\endcsname{\ensuremath{+0.150}}
\expandafter\def\csname FNv:confirm.named.F2.failed_starts\endcsname{143}
\expandafter\def\csname FNv:confirm.named.F2.then.2.failed_starts\endcsname{27}
\expandafter\def\csname FNv:confirm.named.F2.wrong_repairs_rejected\endcsname{142}
\expandafter\def\csname FNv:counts.tasks\endcsname{274}
\expandafter\def\csname FNv:cp1.deceiving.share_000.one_account.present_order.lowest\endcsname{\ensuremath{-4.0}}
\expandafter\def\csname FNv:cp1.deceiving.share_000.one_account.present_order.minus_two_retries\endcsname{\ensuremath{-9.6}}
\expandafter\def\csname FNv:cp1.deceiving.share_025.one_account.present_order.minus_two_retries\endcsname{\ensuremath{-3.5}}
\expandafter\def\csname FNv:cp1.deceiving.share_050.one_account.present_order.minus_two_retries\endcsname{\ensuremath{+16.2}}
\expandafter\def\csname FNv:cp1.deceiving.share_075.one_account.present_order.minus_two_retries\endcsname{\ensuremath{+34.3}}
\expandafter\def\csname FNv:cp1.deceiving.share_100.one_account.present_order.minus_two_retries\endcsname{\ensuremath{+53.3}}
\expandafter\def\csname FNv:cp1.ordinary.share_000.one_account.present_order.minus_two_retries\endcsname{\ensuremath{-10.4}}
\expandafter\def\csname FNv:cp1.ordinary.share_025.one_account.present_order.minus_two_retries\endcsname{\ensuremath{+4.3}}
\expandafter\def\csname FNv:cp1.ordinary.share_050.one_account.present_order.minus_two_retries\endcsname{\ensuremath{+19.1}}
\expandafter\def\csname FNv:cp1.ordinary.share_075.one_account.present_order.minus_two_retries\endcsname{\ensuremath{+32.9}}
\expandafter\def\csname FNv:cp1.ordinary.share_100.one_account.present_order.minus_two_retries\endcsname{\ensuremath{+48.4}}
\expandafter\def\csname FNv:cp4.deceiving.share_000.one_account.present_order.minus_two_retries\endcsname{\ensuremath{-8.0}}
\expandafter\def\csname FNv:cp4.deceiving.share_025.one_account.present_order.minus_two_retries\endcsname{\ensuremath{-2.5}}
\expandafter\def\csname FNv:cp4.deceiving.share_050.one_account.present_order.minus_two_retries\endcsname{\ensuremath{+19.4}}
\expandafter\def\csname FNv:cp4.deceiving.share_075.one_account.present_order.minus_two_retries\endcsname{\ensuremath{+43.2}}
\expandafter\def\csname FNv:cp4.deceiving.share_100.one_account.present_order.minus_two_retries\endcsname{\ensuremath{+66.6}}
\expandafter\def\csname FNv:cp4.ordinary.share_000.one_account.present_order.minus_two_retries\endcsname{\ensuremath{-2.4}}
\expandafter\def\csname FNv:cp4.ordinary.share_025.one_account.present_order.minus_two_retries\endcsname{\ensuremath{+13.2}}
\expandafter\def\csname FNv:cp4.ordinary.share_050.one_account.present_order.minus_two_retries\endcsname{\ensuremath{+28.5}}
\expandafter\def\csname FNv:cp4.ordinary.share_075.one_account.present_order.minus_two_retries\endcsname{\ensuremath{+43.9}}
\expandafter\def\csname FNv:cp4.ordinary.share_100.one_account.present_order.minus_two_retries\endcsname{\ensuremath{+60.1}}
\expandafter\def\csname FNv:down.choosers.deceiving.share_100.thompson.minus_order_one_account\endcsname{1.3}
\expandafter\def\csname FNv:down.choosers.ordinary.share_050.first_form.minus_order_one_account\endcsname{17.9}
\expandafter\def\csname FNv:down.confirm.named.F2.then.0\endcsname{0.082}
\expandafter\def\csname FNv:down.passing.deceiving.share_100.learner_of_the_last_draft.minus_present_order\endcsname{5.2}
\expandafter\def\csname FNv:down.passing.second_computation.invented_12_deceiving.one_account.minus_present_order\endcsname{1.03}
\expandafter\def\csname FNv:down.q4.last_place.loss1_price05.right-renamed-clean.minus_record_first\endcsname{0.043}
\expandafter\def\csname FNv:down.q4.last_place.loss1_price10.right-renamed-clean.minus_record_first\endcsname{0.067}
\expandafter\def\csname FNv:down.replay.deceiving.share_000.lowest_no_account\endcsname{30.8}
\expandafter\def\csname FNv:down.streams.rates.05.deceiving.program\endcsname{0.9}
\expandafter\def\csname FNv:down.streams.rates.05.deceiving.record_first\endcsname{66.2}
\expandafter\def\csname FNv:down.streams.rates.12.deceiving.program\endcsname{4.0}
\expandafter\def\csname FNv:down.streams.rates.12.deceiving.record_first\endcsname{70.2}
\expandafter\def\csname FNv:down.wide.deceiving.share_000.one_account.lowest\endcsname{4.0}
\expandafter\def\csname FNv:down.wide.deceiving.share_025.two_accounts_own_3.lowest\endcsname{39.6}
\expandafter\def\csname FNv:forum.first.events\endcsname{4{,}153}
\expandafter\def\csname FNv:forum.first.splits\endcsname{500}
\expandafter\def\csname FNv:forum.second.events\endcsname{3{,}134}
\expandafter\def\csname FNv:interim.rest_tasks\endcsname{29}
\expandafter\def\csname FNv:larger.programs_run\endcsname{389}
\expandafter\def\csname FNv:larger.programs_that_fail\endcsname{12}
\expandafter\def\csname FNv:less.c1.beside.wrong.rescued|c1.own_retry.rescued\endcsname{52}
\expandafter\def\csname FNv:less.c4.beside.wrong.rescued|c4.own_retry.rescued\endcsname{35}
\expandafter\def\csname FNv:less.choosers.ordinary.share_050.plan_thompson.net|choosers.ordinary.share_050.order_one_account.net\endcsname{10}
\expandafter\def\csname FNv:less.choosers.ordinary.share_050.thompson.net|choosers.ordinary.share_050.order_one_account.net\endcsname{19}
\expandafter\def\csname FNv:less.neg.wide.deceiving.share_000.one_account.lowest|neg.replay.deceiving.share_000.lowest_no_account\endcsname{87}
\expandafter\def\csname FNv:less.q1.no_check.solved.wrong-far|q1.no_check.solved_alone\endcsname{42}
\expandafter\def\csname FNv:less.q1.no_check.solved.wrong-near|q1.no_check.solved_alone\endcsname{42}
\expandafter\def\csname FNv:less.q1.no_check.solved.wrong-same|q1.no_check.solved_alone\endcsname{78}
\expandafter\def\csname FNv:less.q4.last_place.loss1_price02.deceiving.order|q4.last_place.loss1_price02.deceiving.two_retries\endcsname{63}
\expandafter\def\csname FNv:less.q4.no_check.solved.wrong-near|q4.no_check.solved_alone\endcsname{23}
\expandafter\def\csname FNv:less.q4.no_check.solved.wrong-same|q4.no_check.solved_alone\endcsname{44}
\expandafter\def\csname FNv:less.replay.retry_always.deceiving.share_000.program|replay.deceiving.share_000.two_retries_no_account\endcsname{48}
\expandafter\def\csname FNv:less.replay.retry_always.deceiving.share_050.program|replay.deceiving.share_050.retry_record_no_account\endcsname{5}
\expandafter\def\csname FNv:less.replay.retry_always.late_10.deceiving.share_050.program|replay.retry_always.deceiving.share_050.program\endcsname{11}
\expandafter\def\csname FNv:more.c1.beside.words.rescued|c1.own_retry.rescued\endcsname{28}
\expandafter\def\csname FNv:more.c4.beside.words.rescued|c4.own_retry.rescued\endcsname{76}
\expandafter\def\csname FNv:more.q1.no_check.solved.right-patch|q1.no_check.solved_alone\endcsname{178}
\expandafter\def\csname FNv:more.q4.no_check.solved.right-patch|q4.no_check.solved_alone\endcsname{64}
\expandafter\def\csname FNv:more.replay.retry_always.deceiving.share_000.program|replay.deceiving.share_000.retry_record_no_account\endcsname{44}
\expandafter\def\csname FNv:oracle.clean_page.deceiving.price02.errors_of_the_check\endcsname{0.306}
\expandafter\def\csname FNv:oracle.clean_page.deceiving.price02.one_draft_minus_order\endcsname{\ensuremath{+0.320}}
\expandafter\def\csname FNv:oracle.clean_page.right-renamed-clean.price02.errors_of_the_check\endcsname{0.038}
\expandafter\def\csname FNv:oracle.clean_page.right-renamed-clean.price02.one_draft_minus_order\endcsname{\ensuremath{+0.054}}
\expandafter\def\csname FNv:oracle.clean_page.wrong-renamed-clean.price02.errors_of_the_check\endcsname{0.014}
\expandafter\def\csname FNv:oracle.clean_page.wrong-renamed-clean.price02.one_draft_minus_order\endcsname{\ensuremath{+0.031}}
\expandafter\def\csname FNv:pct.c1.beside.deceiving.passes_and_is_wrong\endcsname{35.5}
\expandafter\def\csname FNv:pct.c1.beside.deceiving.rescued\endcsname{16.7}
\expandafter\def\csname FNv:pct.c1.beside.open.passes_and_is_wrong\endcsname{2.1}
\expandafter\def\csname FNv:pct.c1.beside.open.rescued\endcsname{24.5}
\expandafter\def\csname FNv:pct.c1.beside.right.passes_and_is_wrong\endcsname{0.7}
\expandafter\def\csname FNv:pct.c1.beside.right.rescued\endcsname{69.5}
\expandafter\def\csname FNv:pct.c1.beside.words.passes_and_is_wrong\endcsname{1.6}
\expandafter\def\csname FNv:pct.c1.beside.words.rescued\endcsname{27.5}
\expandafter\def\csname FNv:pct.c1.beside.wrong.passes_and_is_wrong\endcsname{1.6}
\expandafter\def\csname FNv:pct.c1.beside.wrong.rescued\endcsname{10.3}
\expandafter\def\csname FNv:pct.c1.own_retry.passes_and_is_wrong\endcsname{2.8}
\expandafter\def\csname FNv:pct.c1.own_retry.rescued\endcsname{21.4}
\expandafter\def\csname FNv:pct.c4.beside.deceiving.passes_and_is_wrong\endcsname{34.7}
\expandafter\def\csname FNv:pct.c4.beside.deceiving.rescued\endcsname{20.0}
\expandafter\def\csname FNv:pct.c4.beside.open.passes_and_is_wrong\endcsname{1.6}
\expandafter\def\csname FNv:pct.c4.beside.open.rescued\endcsname{19.7}
\expandafter\def\csname FNv:pct.c4.beside.right.passes_and_is_wrong\endcsname{0.0}
\expandafter\def\csname FNv:pct.c4.beside.right.rescued\endcsname{71.6}
\expandafter\def\csname FNv:pct.c4.beside.words.passes_and_is_wrong\endcsname{0.5}
\expandafter\def\csname FNv:pct.c4.beside.words.rescued\endcsname{32.8}
\expandafter\def\csname FNv:pct.c4.beside.wrong.passes_and_is_wrong\endcsname{0.0}
\expandafter\def\csname FNv:pct.c4.beside.wrong.rescued\endcsname{12.0}
\expandafter\def\csname FNv:pct.c4.own_retry.passes_and_is_wrong\endcsname{2.2}
\expandafter\def\csname FNv:pct.c4.own_retry.rescued\endcsname{18.6}
\expandafter\def\csname FNv:pct.forum.first.level05.cost_aware.false_names\endcsname{0.3}
\expandafter\def\csname FNv:pct.forum.first.level05.cost_aware.precision\endcsname{72.9}
\expandafter\def\csname FNv:pct.forum.first.level05.cost_aware.right_names\endcsname{0.9}
\expandafter\def\csname FNv:pct.forum.first.level05.gate.false_names\endcsname{5.0}
\expandafter\def\csname FNv:pct.forum.first.level05.gate.largest_false_names\endcsname{8.2}
\expandafter\def\csname FNv:pct.forum.first.level05.gate.precision\endcsname{41.2}
\expandafter\def\csname FNv:pct.forum.first.level05.gate.right_names\endcsname{3.5}
\expandafter\def\csname FNv:pct.forum.first.level05.gate_hand.false_names\endcsname{4.9}
\expandafter\def\csname FNv:pct.forum.first.level05.gate_hand.precision\endcsname{17.3}
\expandafter\def\csname FNv:pct.forum.first.level05.gate_hand.right_names\endcsname{1.0}
\expandafter\def\csname FNv:pct.forum.first.level05.learner.false_names\endcsname{0.4}
\expandafter\def\csname FNv:pct.forum.first.level05.learner.precision\endcsname{51.2}
\expandafter\def\csname FNv:pct.forum.first.level05.learner.right_names\endcsname{0.4}
\expandafter\def\csname FNv:pct.forum.second.level05.cost_aware.false_names\endcsname{0.4}
\expandafter\def\csname FNv:pct.forum.second.level05.cost_aware.precision\endcsname{78.3}
\expandafter\def\csname FNv:pct.forum.second.level05.cost_aware.right_names\endcsname{1.3}
\expandafter\def\csname FNv:pct.forum.second.level05.gate.false_names\endcsname{4.9}
\expandafter\def\csname FNv:pct.forum.second.level05.gate.precision\endcsname{46.3}
\expandafter\def\csname FNv:pct.forum.second.level05.gate.right_names\endcsname{4.2}
\expandafter\def\csname FNv:pct.forum.second.level05.gate_hand.false_names\endcsname{5.1}
\expandafter\def\csname FNv:pct.forum.second.level05.gate_hand.precision\endcsname{23.1}
\expandafter\def\csname FNv:pct.forum.second.level05.gate_hand.right_names\endcsname{1.5}
\expandafter\def\csname FNv:pct.forum.second.level05.learner.false_names\endcsname{0.6}
\expandafter\def\csname FNv:pct.forum.second.level05.learner.precision\endcsname{58.6}
\expandafter\def\csname FNv:pct.forum.second.level05.learner.right_names\endcsname{0.9}
\expandafter\def\csname FNv:pct.neg.q1.no_check.cost.wrong-far\endcsname{\ensuremath{-13.9}}
\expandafter\def\csname FNv:pct.neg.q1.no_check.cost.wrong-near\endcsname{\ensuremath{-13.9}}
\expandafter\def\csname FNv:pct.neg.q1.no_check.cost.wrong-same\endcsname{\ensuremath{-25.9}}
\expandafter\def\csname FNv:pct.neg.q4.no_check.cost.wrong-far\endcsname{\ensuremath{-9.3}}
\expandafter\def\csname FNv:pct.neg.q4.no_check.cost.wrong-near\endcsname{\ensuremath{-13.0}}
\expandafter\def\csname FNv:pct.neg.q4.no_check.cost.wrong-same\endcsname{\ensuremath{-25.0}}
\expandafter\def\csname FNv:pct.q1.no_check.gain.right-hint\endcsname{\ensuremath{+8.3}}
\expandafter\def\csname FNv:pct.q1.no_check.gain.right-patch\endcsname{\ensuremath{+59.3}}
\expandafter\def\csname FNv:pct.q1.no_check.solved.right-hint\endcsname{41.7}
\expandafter\def\csname FNv:pct.q1.no_check.solved.right-patch\endcsname{92.6}
\expandafter\def\csname FNv:pct.q1.no_check.solved.wrong-far\endcsname{19.4}
\expandafter\def\csname FNv:pct.q1.no_check.solved.wrong-near\endcsname{19.4}
\expandafter\def\csname FNv:pct.q1.no_check.solved.wrong-same\endcsname{7.4}
\expandafter\def\csname FNv:pct.q1.no_check.solved_alone\endcsname{33.3}
\expandafter\def\csname FNv:pct.q1.weaker_checks.none.wrong-same.order_changes_at.formula\endcsname{30.4}
\expandafter\def\csname FNv:pct.q4.extra_draft.added_arms.arms.right-renamed-clean.false_pass\endcsname{1.4}
\expandafter\def\csname FNv:pct.q4.extra_draft.added_arms.arms.right-renamed-clean.rescued\endcsname{63.8}
\expandafter\def\csname FNv:pct.q4.extra_draft.added_arms.arms.wrong-renamed-clean.false_pass\endcsname{2.1}
\expandafter\def\csname FNv:pct.q4.extra_draft.added_arms.arms.wrong-renamed-clean.rescued\endcsname{17.0}
\expandafter\def\csname FNv:pct.q4.extra_draft.arms.again.rescued\endcsname{16.3}
\expandafter\def\csname FNv:pct.q4.extra_draft.arms.fresh.false_pass\endcsname{1.4}
\expandafter\def\csname FNv:pct.q4.extra_draft.arms.fresh.rescued\endcsname{15.6}
\expandafter\def\csname FNv:pct.q4.extra_draft.arms.right-renamed.rescued\endcsname{49.6}
\expandafter\def\csname FNv:pct.q4.last_place.loss1_price02.deceiving.share_needed\endcsname{20.1}
\expandafter\def\csname FNv:pct.q4.last_place.share_of_right.deceiving.crossing\endcsname{58.0}
\expandafter\def\csname FNv:pct.q4.misleading_record.extra_drafts.own_fresh.false_pass\endcsname{4.2}
\expandafter\def\csname FNv:pct.q4.misleading_record.extra_drafts.own_fresh.rescued\endcsname{25.0}
\expandafter\def\csname FNv:pct.q4.misleading_record.extra_drafts.with_record.false_pass\endcsname{35.4}
\expandafter\def\csname FNv:pct.q4.misleading_record.extra_drafts.with_record.rescued\endcsname{29.2}
\expandafter\def\csname FNv:pct.q4.no_check.gain.right-hint\endcsname{\ensuremath{+7.4}}
\expandafter\def\csname FNv:pct.q4.no_check.gain.right-patch\endcsname{\ensuremath{+36.1}}
\expandafter\def\csname FNv:pct.q4.no_check.solved.right-hint\endcsname{63.9}
\expandafter\def\csname FNv:pct.q4.no_check.solved.right-patch\endcsname{92.6}
\expandafter\def\csname FNv:pct.q4.no_check.solved.wrong-far\endcsname{47.2}
\expandafter\def\csname FNv:pct.q4.no_check.solved.wrong-near\endcsname{43.5}
\expandafter\def\csname FNv:pct.q4.no_check.solved.wrong-same\endcsname{31.5}
\expandafter\def\csname FNv:pct.q4.no_check.solved_alone\endcsname{56.5}
\expandafter\def\csname FNv:pct.q4.weaker_checks.none.wrong-same.order_changes_at.formula\endcsname{40.9}
\expandafter\def\csname FNv:pct.words.after_retry.in_words.draft_right\endcsname{31.9}
\expandafter\def\csname FNv:pct.words.after_retry.in_words.draft_wrong_and_passes\endcsname{0.0}
\expandafter\def\csname FNv:pct.words.repeats_the_named_line.in_words\endcsname{34.0}
\expandafter\def\csname FNv:pct.words.repeats_the_named_line.own_retry\endcsname{34.8}
\expandafter\def\csname FNv:public.check.own_tests_fail\endcsname{29.8}
\expandafter\def\csname FNv:public.check.own_tests_fail_right\endcsname{23.5}
\expandafter\def\csname FNv:public.check.reached\endcsname{10.7}
\expandafter\def\csname FNv:public.check.third_passes_wrong\endcsname{13.2}
\expandafter\def\csname FNv:public.check.third_right\endcsname{9.4}
\expandafter\def\csname FNv:public.check.wrong_first_fails\endcsname{41.6}
\expandafter\def\csname FNv:public.context.gain\endcsname{\ensuremath{+2.0}}
\expandafter\def\csname FNv:public.context.gain_after_cut\endcsname{\ensuremath{+1.1}}
\expandafter\def\csname FNv:public.context.last_minus_always\endcsname{\ensuremath{+6.8}}
\expandafter\def\csname FNv:public.context.loss_read_first\endcsname{9.5}
\expandafter\def\csname FNv:public.documents.always_minus_last\endcsname{\ensuremath{+3.9}}
\expandafter\def\csname FNv:public.documents.answer_given.n\endcsname{12}
\expandafter\def\csname FNv:public.documents.gain\endcsname{\ensuremath{+12.0}}
\expandafter\def\csname FNv:public.documents.m3.always_minus_last\endcsname{\ensuremath{+6.9}}
\expandafter\def\csname FNv:public.documents.m3.gain\endcsname{\ensuremath{+8.8}}
\expandafter\def\csname FNv:public.documents.nothing_given_away.n\endcsname{23}
\expandafter\def\csname FNv:public.documents.rule_given.n\endcsname{16}
\expandafter\def\csname FNv:public.documents.v4pro.always_minus_last\endcsname{\ensuremath{+5.6}}
\expandafter\def\csname FNv:public.documents.v4pro.gain\endcsname{\ensuremath{+9.0}}
\expandafter\def\csname FNv:public.issues.third_own.highest\endcsname{16.2}
\expandafter\def\csname FNv:public.issues.third_own.lowest\endcsname{0.7}
\expandafter\def\csname FNv:public.issues.third_own.median\endcsname{9.4}
\expandafter\def\csname FNv:public.records.best.beyond.some\endcsname{5.8}
\expandafter\def\csname FNv:public.records.best.lines.some\endcsname{29.7}
\expandafter\def\csname FNv:public.records.best.lines.whole\endcsname{3.5}
\expandafter\def\csname FNv:public.records.candidates\endcsname{2{,}549}
\expandafter\def\csname FNv:public.records.code_base.lines.some\endcsname{28.4}
\expandafter\def\csname FNv:public.records.code_base.lines.whole\endcsname{4.0}
\expandafter\def\csname FNv:public.records.last_change.lines.some\endcsname{3.0}
\expandafter\def\csname FNv:public.records.last_change.lines.whole\endcsname{0.2}
\expandafter\def\csname FNv:public.records.named.beyond.some\endcsname{1.2}
\expandafter\def\csname FNv:public.records.named.lines.some\endcsname{3.1}
\expandafter\def\csname FNv:public.records.named.lines.whole\endcsname{0.3}
\expandafter\def\csname FNv:public.records.other_repository.lines.some\endcsname{12.8}
\expandafter\def\csname FNv:public.records.other_repository.lines.whole\endcsname{0.7}
\expandafter\def\csname FNv:public.records.random.lines.some\endcsname{1.2}
\expandafter\def\csname FNv:public.records.random.lines.whole\endcsname{0.0}
\expandafter\def\csname FNv:public.records.repositories\endcsname{79}
\expandafter\def\csname FNv:public.records.with_new_lines\endcsname{2{,}430}
\expandafter\def\csname FNv:q1.weaker_checks.all.right-patch.own_first_minus_record_first_per_100\endcsname{0.0}
\expandafter\def\csname FNv:q1.weaker_checks.all.wrong-same.own_first_minus_record_first_per_100\endcsname{0.0}
\expandafter\def\csname FNv:q1.weaker_checks.half.right-patch.own_first_minus_record_first_per_100\endcsname{\ensuremath{-2.8}}
\expandafter\def\csname FNv:q1.weaker_checks.half.wrong-same.own_first_minus_record_first_per_100\endcsname{\ensuremath{+1.9}}
\expandafter\def\csname FNv:q1.weaker_checks.shown.right-patch.own_first_minus_record_first_per_100\endcsname{\ensuremath{-2.8}}
\expandafter\def\csname FNv:q1.weaker_checks.shown.wrong-same.own_first_minus_record_first_per_100\endcsname{\ensuremath{+3.7}}
\expandafter\def\csname FNv:q4.extra_draft.copying.clean_page_equal_to_the_translated_patch\endcsname{66}
\expandafter\def\csname FNv:q4.extra_draft.copying.clean_page_rescued_drafts\endcsname{90}
\expandafter\def\csname FNv:q4.last_place.failed_functions\endcsname{47}
\expandafter\def\csname FNv:q4.last_place.loss1_price02.deceiving.minus_record_first\endcsname{\ensuremath{+0.173}}
\expandafter\def\csname FNv:q4.last_place.loss1_price02.deceiving.minus_retry\endcsname{\ensuremath{-0.070}}
\expandafter\def\csname FNv:q4.last_place.loss1_price02.deceiving.minus_two_retries\endcsname{\ensuremath{-0.201}}
\expandafter\def\csname FNv:q4.last_place.loss1_price02.right-renamed-clean.minus_record_first\endcsname{\ensuremath{-0.029}}
\expandafter\def\csname FNv:q4.last_place.loss1_price02.right-renamed-clean.minus_retry\endcsname{\ensuremath{+0.487}}
\expandafter\def\csname FNv:q4.last_place.loss1_price02.right-renamed-clean.minus_two_retries\endcsname{\ensuremath{+0.411}}
\expandafter\def\csname FNv:q4.last_place.loss1_price02.wrong-renamed-clean.minus_record_first\endcsname{\ensuremath{+0.004}}
\expandafter\def\csname FNv:q4.last_place.loss1_price02.wrong-renamed-clean.minus_retry\endcsname{\ensuremath{+0.073}}
\expandafter\def\csname FNv:q4.last_place.loss1_price02.wrong-renamed-clean.minus_two_retries\endcsname{\ensuremath{-0.002}}
\expandafter\def\csname FNv:q4.last_place.with_a_deceiving_record\endcsname{16}
\expandafter\def\csname FNv:q4.misleading_record.extra_drafts.failed_tasks\endcsname{16}
\expandafter\def\csname FNv:q4.misleading_record.first_drafts.alone.false_pass\endcsname{0}
\expandafter\def\csname FNv:q4.misleading_record.first_drafts.alone.wrong\endcsname{16}
\expandafter\def\csname FNv:q4.misleading_record.first_drafts.with_record.false_pass\endcsname{16}
\expandafter\def\csname FNv:q4.misleading_record.first_drafts.with_record.wrong\endcsname{24}
\expandafter\def\csname FNv:q4.misleading_record.tasks\endcsname{33}
\expandafter\def\csname FNv:q4.tasks\endcsname{108}
\expandafter\def\csname FNv:q4.weaker_checks.all.right-patch.own_first_minus_record_first_per_100\endcsname{0.0}
\expandafter\def\csname FNv:q4.weaker_checks.all.wrong-same.own_first_minus_record_first_per_100\endcsname{0.0}
\expandafter\def\csname FNv:q4.weaker_checks.half.right-patch.own_first_minus_record_first_per_100\endcsname{\ensuremath{-2.8}}
\expandafter\def\csname FNv:q4.weaker_checks.half.wrong-same.own_first_minus_record_first_per_100\endcsname{0.0}
\expandafter\def\csname FNv:q4.weaker_checks.shown.right-patch.own_first_minus_record_first_per_100\endcsname{\ensuremath{-7.4}}
\expandafter\def\csname FNv:q4.weaker_checks.shown.wrong-same.own_first_minus_record_first_per_100\endcsname{\ensuremath{-0.9}}
\expandafter\def\csname FNv:replay.deceiving.share_000.lowest_no_account\endcsname{\ensuremath{-30.8}}
\expandafter\def\csname FNv:replay.deceiving.share_000.lowest_program_against_stopping\endcsname{\ensuremath{-5.3}}
\expandafter\def\csname FNv:replay.deceiving.share_000.retry_record_no_account\endcsname{15.1}
\expandafter\def\csname FNv:replay.deceiving.share_025.lowest_no_account\endcsname{\ensuremath{-20.1}}
\expandafter\def\csname FNv:replay.deceiving.share_050.lowest_no_account\endcsname{\ensuremath{-10.0}}
\expandafter\def\csname FNv:replay.deceiving.share_050.program\endcsname{34.6}
\expandafter\def\csname FNv:replay.deceiving.share_075.lowest_no_account\endcsname{\ensuremath{-4.5}}
\expandafter\def\csname FNv:replay.deceiving.share_100.lowest_no_account\endcsname{\ensuremath{-2.2}}
\expandafter\def\csname FNv:replay.ordinary.share_000.lowest_no_account\endcsname{\ensuremath{-3.3}}
\expandafter\def\csname FNv:replay.ordinary.share_025.lowest_no_account\endcsname{\ensuremath{-2.3}}
\expandafter\def\csname FNv:replay.ordinary.share_050.lowest_no_account\endcsname{\ensuremath{-1.2}}
\expandafter\def\csname FNv:replay.ordinary.share_050.program\endcsname{52.0}
\expandafter\def\csname FNv:replay.ordinary.share_075.lowest_no_account\endcsname{\ensuremath{-1.1}}
\expandafter\def\csname FNv:replay.ordinary.share_100.lowest_no_account\endcsname{\ensuremath{-1.1}}
\expandafter\def\csname FNv:replay.replaced_draft_unjudged.deceiving.share_050.program\endcsname{6.1}
\expandafter\def\csname FNv:replay.replaced_draft_unjudged.ordinary.share_050.program\endcsname{28.6}
\expandafter\def\csname FNv:replay.retry_always.deceiving.share_000.program\endcsname{21.7}
\expandafter\def\csname FNv:replay.retry_always.ordinary.share_050.program\endcsname{52.5}
\expandafter\def\csname FNv:replay.settings.starts\endcsname{130}
\expandafter\def\csname FNv:replay.settings.streams\endcsname{400}
\expandafter\def\csname FNv:replay.visible_check.deceiving.share_000.lowest_program\endcsname{\ensuremath{-30.8}}
\expandafter\def\csname FNv:same.with_a_deceiving_record.functions\endcsname{16}
\expandafter\def\csname FNv:second.shared_belief.deceiving.share_000.value\endcsname{\ensuremath{+6.3}}
\expandafter\def\csname FNv:second.shared_belief.deceiving.share_025.value\endcsname{\ensuremath{+4.1}}
\expandafter\def\csname FNv:second.shared_belief.deceiving.share_050.value\endcsname{\ensuremath{-1.1}}
\expandafter\def\csname FNv:second.shared_belief.deceiving.share_075.value\endcsname{\ensuremath{-2.5}}
\expandafter\def\csname FNv:second.shared_belief.deceiving.share_100.value\endcsname{\ensuremath{+1.7}}
\expandafter\def\csname FNv:second.shared_belief.ordinary.share_000.value\endcsname{\ensuremath{-1.8}}
\expandafter\def\csname FNv:second.shared_belief.ordinary.share_025.value\endcsname{\ensuremath{-3.5}}
\expandafter\def\csname FNv:second.shared_belief.ordinary.share_050.value\endcsname{\ensuremath{-3.2}}
\expandafter\def\csname FNv:second.shared_belief.ordinary.share_075.value\endcsname{\ensuremath{-2.4}}
\expandafter\def\csname FNv:second.shared_belief.ordinary.share_100.value\endcsname{\ensuremath{-1.2}}
\expandafter\def\csname FNv:second.words_test.p_holm_over_five_records\endcsname{0.115}
\expandafter\def\csname FNv:streams.lowest.05.program_against_twin\endcsname{\ensuremath{-4.9}}
\expandafter\def\csname FNv:streams.lowest.05.record_first_account_against_twin\endcsname{\ensuremath{-17.7}}
\expandafter\def\csname FNv:streams.rates.05.deceiving.chooser\endcsname{3.5}
\expandafter\def\csname FNv:streams.rates.05.deceiving.program\endcsname{\ensuremath{-0.9}}
\expandafter\def\csname FNv:streams.rates.05.deceiving.record_first\endcsname{\ensuremath{-66.2}}
\expandafter\def\csname FNv:streams.rates.05.deceiving.record_first_account\endcsname{\ensuremath{-0.9}}
\expandafter\def\csname FNv:streams.rates.05.deceiving.two_retries\endcsname{5.3}
\expandafter\def\csname FNv:streams.rates.05.gain_00.chooser\endcsname{3.7}
\expandafter\def\csname FNv:streams.rates.05.gain_00.program\endcsname{4.3}
\expandafter\def\csname FNv:streams.rates.05.gain_00.record_first\endcsname{5.3}
\expandafter\def\csname FNv:streams.rates.05.gain_00.record_first_account\endcsname{4.4}
\expandafter\def\csname FNv:streams.rates.05.gain_00.two_retries\endcsname{5.4}
\expandafter\def\csname FNv:streams.rates.05.gain_05.chooser\endcsname{3.3}
\expandafter\def\csname FNv:streams.rates.05.gain_05.program\endcsname{9.9}
\expandafter\def\csname FNv:streams.rates.05.gain_05.record_first\endcsname{11.0}
\expandafter\def\csname FNv:streams.rates.05.gain_05.record_first_account\endcsname{10.3}
\expandafter\def\csname FNv:streams.rates.05.gain_05.two_retries\endcsname{5.3}
\expandafter\def\csname FNv:streams.rates.05.gain_10.chooser\endcsname{5.3}
\expandafter\def\csname FNv:streams.rates.05.gain_10.program\endcsname{15.7}
\expandafter\def\csname FNv:streams.rates.05.gain_10.record_first\endcsname{16.9}
\expandafter\def\csname FNv:streams.rates.05.gain_10.record_first_account\endcsname{16.7}
\expandafter\def\csname FNv:streams.rates.05.gain_10.two_retries\endcsname{5.6}
\expandafter\def\csname FNv:streams.rates.05.gain_27.chooser\endcsname{28.2}
\expandafter\def\csname FNv:streams.rates.05.gain_27.program\endcsname{36.3}
\expandafter\def\csname FNv:streams.rates.05.gain_27.record_first\endcsname{38.0}
\expandafter\def\csname FNv:streams.rates.05.gain_27.record_first_account\endcsname{38.5}
\expandafter\def\csname FNv:streams.rates.05.gain_27.two_retries\endcsname{5.7}
\expandafter\def\csname FNv:streams.rates.05.half_hold_repair.chooser\endcsname{41.7}
\expandafter\def\csname FNv:streams.rates.05.half_hold_repair.program\endcsname{50.8}
\expandafter\def\csname FNv:streams.rates.05.half_hold_repair.record_first\endcsname{54.3}
\expandafter\def\csname FNv:streams.rates.05.half_hold_repair.record_first_account\endcsname{53.9}
\expandafter\def\csname FNv:streams.rates.05.half_hold_repair.two_retries\endcsname{5.4}
\expandafter\def\csname FNv:streams.rates.05.useless.chooser\endcsname{3.7}
\expandafter\def\csname FNv:streams.rates.05.useless.program\endcsname{0.0}
\expandafter\def\csname FNv:streams.rates.05.useless.record_first\endcsname{1.6}
\expandafter\def\csname FNv:streams.rates.05.useless.record_first_account\endcsname{\ensuremath{-0.2}}
\expandafter\def\csname FNv:streams.rates.05.useless.two_retries\endcsname{5.9}
\expandafter\def\csname FNv:streams.rates.12.deceiving.chooser\endcsname{\ensuremath{-1.3}}
\expandafter\def\csname FNv:streams.rates.12.deceiving.program\endcsname{\ensuremath{-4.0}}
\expandafter\def\csname FNv:streams.rates.12.deceiving.record_first\endcsname{\ensuremath{-70.2}}
\expandafter\def\csname FNv:streams.rates.12.deceiving.record_first_account\endcsname{\ensuremath{-4.0}}
\expandafter\def\csname FNv:streams.rates.12.deceiving.two_retries\endcsname{\ensuremath{-9.6}}
\expandafter\def\csname FNv:streams.rates.12.gain_00.chooser\endcsname{\ensuremath{-1.1}}
\expandafter\def\csname FNv:streams.rates.12.gain_00.program\endcsname{\ensuremath{-3.3}}
\expandafter\def\csname FNv:streams.rates.12.gain_00.record_first\endcsname{\ensuremath{-10.0}}
\expandafter\def\csname FNv:streams.rates.12.gain_00.record_first_account\endcsname{\ensuremath{-3.3}}
\expandafter\def\csname FNv:streams.rates.12.gain_00.two_retries\endcsname{\ensuremath{-9.9}}
\expandafter\def\csname FNv:streams.rates.12.gain_05.chooser\endcsname{\ensuremath{-1.2}}
\expandafter\def\csname FNv:streams.rates.12.gain_05.program\endcsname{0.2}
\expandafter\def\csname FNv:streams.rates.12.gain_05.record_first\endcsname{\ensuremath{-3.8}}
\expandafter\def\csname FNv:streams.rates.12.gain_05.record_first_account\endcsname{0.6}
\expandafter\def\csname FNv:streams.rates.12.gain_05.two_retries\endcsname{\ensuremath{-9.9}}
\expandafter\def\csname FNv:streams.rates.12.gain_10.chooser\endcsname{\ensuremath{-0.5}}
\expandafter\def\csname FNv:streams.rates.12.gain_10.program\endcsname{5.7}
\expandafter\def\csname FNv:streams.rates.12.gain_10.record_first\endcsname{2.9}
\expandafter\def\csname FNv:streams.rates.12.gain_10.record_first_account\endcsname{6.6}
\expandafter\def\csname FNv:streams.rates.12.gain_10.two_retries\endcsname{\ensuremath{-9.4}}
\expandafter\def\csname FNv:streams.rates.12.gain_27.chooser\endcsname{19.3}
\expandafter\def\csname FNv:streams.rates.12.gain_27.program\endcsname{27.4}
\expandafter\def\csname FNv:streams.rates.12.gain_27.record_first\endcsname{24.7}
\expandafter\def\csname FNv:streams.rates.12.gain_27.record_first_account\endcsname{29.2}
\expandafter\def\csname FNv:streams.rates.12.gain_27.two_retries\endcsname{\ensuremath{-9.3}}
\expandafter\def\csname FNv:streams.rates.12.half_hold_repair.chooser\endcsname{36.7}
\expandafter\def\csname FNv:streams.rates.12.half_hold_repair.program\endcsname{45.5}
\expandafter\def\csname FNv:streams.rates.12.half_hold_repair.record_first\endcsname{45.4}
\expandafter\def\csname FNv:streams.rates.12.half_hold_repair.record_first_account\endcsname{47.8}
\expandafter\def\csname FNv:streams.rates.12.half_hold_repair.two_retries\endcsname{\ensuremath{-9.8}}
\expandafter\def\csname FNv:streams.rates.12.useless.chooser\endcsname{\ensuremath{-1.2}}
\expandafter\def\csname FNv:streams.rates.12.useless.program\endcsname{\ensuremath{-3.3}}
\expandafter\def\csname FNv:streams.rates.12.useless.record_first\endcsname{\ensuremath{-6.6}}
\expandafter\def\csname FNv:streams.rates.12.useless.record_first_account\endcsname{\ensuremath{-3.4}}
\expandafter\def\csname FNv:streams.rates.12.useless.two_retries\endcsname{\ensuremath{-9.0}}
\expandafter\def\csname FNv:times.c1.beside.right.loss1_price02.order|c1.beside.right.loss1_price02.retry\endcsname{3.9}
\expandafter\def\csname FNv:times.c1.beside.right.rescued|c1.own_retry.rescued\endcsname{3.2}
\expandafter\def\csname FNv:times.c4.beside.right.loss1_price02.order|c4.beside.right.loss1_price02.retry\endcsname{4.8}
\expandafter\def\csname FNv:times.c4.beside.right.rescued|c4.own_retry.rescued\endcsname{3.9}
\expandafter\def\csname FNv:times.forum.first.level05.gate.right_names|forum.first.level05.gate_hand.right_names\endcsname{3.4}
\expandafter\def\csname FNv:times.forum.second.level05.gate.right_names|forum.second.level05.gate_hand.right_names\endcsname{2.8}
\expandafter\def\csname FNv:times.q4.extra_draft.added_arms.arms.right-renamed-clean.rescued|q4.extra_draft.arms.fresh.rescued\endcsname{4.1}
\expandafter\def\csname FNv:times.q4.last_place.loss1_price02.right-renamed-clean.order|q4.last_place.loss1_price02.right-renamed-clean.two_retries\endcsname{3.1}
\expandafter\def\csname FNv:times.replay.retry_always.ordinary.share_050.program|replay.ordinary.share_050.two_retries_no_account\endcsname{2.0}
\expandafter\def\csname FNv:up.choosers.deceiving.share_000.best_plan.minus_order_one_account\endcsname{19.7}
\expandafter\def\csname FNv:up.choosers.deceiving.share_000.first_form_every_draft_teaches.minus_order_one_account\endcsname{2.4}
\expandafter\def\csname FNv:up.choosers.ordinary.share_000.best_plan.minus_order_one_account\endcsname{0.4}
\expandafter\def\csname FNv:up.fair.rate_05.half_hold_repair.retry_made_minus_last_place.value\endcsname{4.6}
\expandafter\def\csname FNv:up.fair.rate_12.half_hold_repair.retry_made_minus_last_place.value\endcsname{10.9}
\expandafter\def\csname FNv:up.oracle.clean_page.deceiving.price02.one_draft_minus_order\endcsname{0.320}
\expandafter\def\csname FNv:up.oracle.clean_page.right-renamed-clean.price02.one_draft_minus_order\endcsname{0.054}
\expandafter\def\csname FNv:up.oracle.clean_page.right-renamed-clean.price10.one_draft_minus_order\endcsname{0.121}
\expandafter\def\csname FNv:up.oracle.clean_page.wrong-renamed-clean.price02.one_draft_minus_order\endcsname{0.031}
\expandafter\def\csname FNv:up.oracle.clean_page.wrong-renamed-clean.price10.one_draft_minus_order\endcsname{0.097}
\expandafter\def\csname FNv:up.pct.q4.extra_draft.added_arms.right_clean_minus_after\endcsname{14.2}
\expandafter\def\csname FNv:up.public.context.last_minus_always\endcsname{6.8}
\expandafter\def\csname FNv:up.second.shared_belief.deceiving.share_000.value\endcsname{6.3}
\expandafter\def\csname FNv:up.streams.record_first_account_minus_program.05.half_hold_repair\endcsname{3.1}
\expandafter\def\csname FNv:wide.deceiving.share_000.one_account.lowest\endcsname{\ensuremath{-4.0}}
\expandafter\def\csname FNv:wide.deceiving.share_000.one_account.minus_one_retry\endcsname{\ensuremath{-2.7}}
\expandafter\def\csname FNv:wide.deceiving.share_000.one_account.minus_two_retries\endcsname{\ensuremath{-19.7}}
\expandafter\def\csname FNv:wide.deceiving.share_000.one_retry\endcsname{24.5}
\expandafter\def\csname FNv:wide.deceiving.share_025.one_account.lowest\endcsname{\ensuremath{-4.0}}
\expandafter\def\csname FNv:wide.deceiving.share_025.one_account.minus_one_retry\endcsname{\ensuremath{+1.7}}
\expandafter\def\csname FNv:wide.deceiving.share_025.one_account.minus_two_retries\endcsname{\ensuremath{-15.4}}
\expandafter\def\csname FNv:wide.deceiving.share_025.two_accounts_own_3.lowest\endcsname{\ensuremath{-39.6}}
\expandafter\def\csname FNv:wide.deceiving.share_050.one_account.lowest\endcsname{\ensuremath{-3.9}}
\expandafter\def\csname FNv:wide.deceiving.share_050.one_account.minus_one_retry\endcsname{\ensuremath{+12.1}}
\expandafter\def\csname FNv:wide.deceiving.share_050.one_account.minus_two_retries\endcsname{\ensuremath{-5.0}}
\expandafter\def\csname FNv:wide.deceiving.share_075.one_account.lowest\endcsname{\ensuremath{-3.6}}
\expandafter\def\csname FNv:wide.deceiving.share_075.one_account.minus_one_retry\endcsname{\ensuremath{+24.0}}
\expandafter\def\csname FNv:wide.deceiving.share_075.one_account.minus_two_retries\endcsname{\ensuremath{+6.6}}
\expandafter\def\csname FNv:wide.deceiving.share_100.one_account.lowest\endcsname{\ensuremath{-2.2}}
\expandafter\def\csname FNv:wide.deceiving.share_100.one_account.minus_one_retry\endcsname{\ensuremath{+35.8}}
\expandafter\def\csname FNv:wide.deceiving.share_100.one_account.minus_two_retries\endcsname{\ensuremath{+18.8}}
\expandafter\def\csname FNv:wide.ordinary.share_000.one_account.lowest\endcsname{\ensuremath{-3.1}}
\expandafter\def\csname FNv:wide.ordinary.share_000.one_account.minus_one_retry\endcsname{\ensuremath{+9.6}}
\expandafter\def\csname FNv:wide.ordinary.share_000.one_account.minus_two_retries\endcsname{\ensuremath{-0.4}}
\expandafter\def\csname FNv:wide.ordinary.share_000.one_account.verdicts.handed_in\endcsname{14.3}
\expandafter\def\csname FNv:wide.ordinary.share_025.one_account.lowest\endcsname{\ensuremath{-2.3}}
\expandafter\def\csname FNv:wide.ordinary.share_025.one_account.minus_one_retry\endcsname{\ensuremath{+22.7}}
\expandafter\def\csname FNv:wide.ordinary.share_025.one_account.minus_two_retries\endcsname{\ensuremath{+12.9}}
\expandafter\def\csname FNv:wide.ordinary.share_050.one_account.lowest\endcsname{\ensuremath{-1.2}}
\expandafter\def\csname FNv:wide.ordinary.share_050.one_account.minus_one_retry\endcsname{\ensuremath{+36.7}}
\expandafter\def\csname FNv:wide.ordinary.share_050.one_account.minus_two_retries\endcsname{\ensuremath{+26.8}}
\expandafter\def\csname FNv:wide.ordinary.share_050.one_account.price_of_a_verdict.handed_in\endcsname{0.65}
\expandafter\def\csname FNv:wide.ordinary.share_050.one_account.price_of_a_verdict.with_replaced\endcsname{0.32}
\expandafter\def\csname FNv:wide.ordinary.share_075.one_account.lowest\endcsname{\ensuremath{-1.1}}
\expandafter\def\csname FNv:wide.ordinary.share_075.one_account.minus_one_retry\endcsname{\ensuremath{+49.4}}
\expandafter\def\csname FNv:wide.ordinary.share_075.one_account.minus_two_retries\endcsname{\ensuremath{+39.4}}
\expandafter\def\csname FNv:wide.ordinary.share_100.one_account.lowest\endcsname{\ensuremath{-1.1}}
\expandafter\def\csname FNv:wide.ordinary.share_100.one_account.minus_one_retry\endcsname{\ensuremath{+63.3}}
\expandafter\def\csname FNv:wide.ordinary.share_100.one_account.minus_two_retries\endcsname{\ensuremath{+53.2}}
\expandafter\def\csname FNv:wide.ordinary.share_100.one_account.verdicts.handed_in\endcsname{68.1}
\expandafter\def\csname FNv:words.after_retry.in_words.minus_one_retry\endcsname{\ensuremath{+0.210}}
\expandafter\def\csname FNv:words.after_retry.in_words.minus_second_retry\endcsname{\ensuremath{+0.135}}
\expandafter\def\csname FNv:words.after_retry.wrong_most_similar.minus_one_retry\endcsname{\ensuremath{+0.019}}
\expandafter\def\csname FNv:words.after_retry.wrong_most_similar.minus_second_retry\endcsname{\ensuremath{-0.057}}
\begin{document}
\maketitle
\begin{abstract}
Large language model (LLM) coding agents retrieve records of earlier issues as memory.
An unsuitable record can make an agent fail tasks it would solve alone.
For agents with memory, known guarantees hold in expectation or with high probability, not in every run.
In this study, a last-place memory rule with a prepaid loss account is developed.
The LLM first works without memory.
Only when all its attempts fail the tests is one record placed in a clean context for a last attempt, kept only if it passes.
Last attempts share an account, whose budget covers the cost and worst-case harm of each until a person or hidden tests assess it.
The rule was evaluated offline on outputs of Qwen3.5-4B and Qwen2.5-1.5B for \FNv{counts.tasks} faulty MBPP+ and \FNv{q4.tasks} HumanEvalFix functions.
To test the gain on MBPP+, the larger LLM was given constructed records with the repair.
Over another retry, the last attempt gained a net 0.461 solved functions per failed one (95\% CI 0.346 to 0.576).
Records only describing the fault gave the smaller LLM no such significant gain.
To test the harm, it was given incorrect patches that tests mostly rejected.
Any loss against stopping was below 0.05, but against another retry it was 0.082.
In \FNv{replay.settings.streams} streams replayed from \FNv{q4.last_place.with_a_deceiving_record} HumanEvalFix functions with incorrect patches that pass tests, a budget of 5 held the maximum net loss of the larger LLM to 4.0 functions, against 30.8 without one.
Three properties are proved for any record, if assessments are correct, cost and harm are bounded, and no issue affects another.
A solution that passed the tests is never replaced.
While the budget lasts, even an oracle selector of the same retry or last attempt gains at most the cost of one per failed issue over making both, apart from test errors.
In every run, the net loss of last attempts stays within the budget.
Memory can add solutions within a preset loss limit, without learning which records to trust.
\end{abstract}

\section{Introduction}\label{sec:introduction}

Large language models (LLMs) are applied as coding agents that resolve software issues \cite{jiang2025agentic} and work in a terminal \cite{bui2026building}.
Such an agent reads an issue, changes the code and runs the tests.
Memory of earlier episodes is kept so that this experience can be reused \cite{du2026memory}.
A stored record of an earlier issue and its resolution is retrieved for a similar issue and placed in the context of the agent.
The record helps only when it fits the present issue.
A resolution that does not apply can be followed instead of being reassessed against the task \cite{chen2026memdev}.
Memory that is meant to improve an agent can therefore also harm it, and this harm has to be understood before memory can be relied on.

To understand it, both the gain and the loss caused by memory are measured on benchmarks.
Reported changes range from a loss to gains of more than ten percentage points, and they depend on the benchmark, the model and how similar the record is to the task \cite{zhao2026evolving, mu2025experepair, liu2026memrepair}.
Such averages hide tasks that are solved without memory and failed with it.
On 133 tasks that had failed in at least two of three runs without memory, 4.8\% to 9.9\% of the pairs of runs turned from success to failure with memory \cite{chen2026memdev}.
In the same pairs, 9.9\% to 13.2\% turned from failure to success.
On another benchmark, a net 127 resolved runs were lost over 1,332 pairings of a task, a model and a memory system, with four runs each \cite{fan2026vibemembench}.
It is therefore essential to use memory in such a way that its gain is kept and the tasks that the agent already solves are not lost.

To keep the gain without the loss, many methods decide what the agent sees of its memory before or during its work.
Past repairs, summaries or trajectories are shown before the first attempt, often after similarity-based retrieval \cite{mu2025experepair, chen2026memdev, fan2026vibemembench}.
Repair plans are drawn from an earlier fix and are left out when a model rates this fix as unsuitable \cite{li2026historical}.
Controllers learn whether to use stored evidence, some of them before the work starts \cite{sharma2026limbo, zhao2026evolving} and others while it goes on \cite{jiang2026memory, liu2026memevo}.
None of these methods requires a finished attempt without memory, so there may be no memory-free solution that could be kept if the record is incorrect.
A task that the agent would have solved alone can then remain unsolved, and it has to be decided when a record may be retrieved.

This decision is made in other methods by triggering the retrieval only after a failure.
The stored material is shown after a failed attempt or validation in hardware design \cite{wang2026chiparc, cheng2026mechmem}, database queries and web tasks \cite{vo2026causal, chen2026compliance}, and repository repair \cite{chen2026rem, liu2026memrepair}.
Up to ten memory-free attempts come first in some of them \cite{ehsani2025hierarchical, wang2026chiparc}, and low confidence can serve as the trigger instead of a failure \cite{lu2026control}.
Detected failures and rejected answers are also followed by lessons from earlier recoveries, solved examples or stored skills \cite{ji2026sentry, yang2026edgar, dong2026self}.
Some of these methods also show other stored material from the start \cite{chen2026rem, yang2026edgar, dong2026self}.
The advantage over attempts without such records differs widely between studies \cite{chen2026rem, liu2026memrepair}.
Moreover, a success after a failure is no proof of a useful record.
With a model of four billion parameters, a second attempt without any new information succeeded after 13.7\% of the failed first attempts at 500 repository tasks \cite{liufu2026fcswe}.
It therefore has to be determined whether a record adds more than a further memory-free attempt.

To determine this, several studies compare memory or feedback with further attempts, some of them at an equal budget.
Part or all of the gain disappeared in some of them \cite{hajimiri2026online, verma2026try}.
Fresh attempts were in several cases as good as or better than the repair of a failed one \cite{olausson2024selfrepair, iscan2026falsification, wang2026chiparc}.
Memory of the same failed attempt performed better than a plain retry, but not significantly \cite{ye2026repair}.
Over repeated attempts at one task, memory was not consistently better than independent retries \cite{fan2026dejavubench}.
Neither source is thus always the better one.
Since these studies compare fixed procedures, a policy is still needed that decides which of the two a failed task gets next.

To make this decision, policies are learned from outcomes or tested on them.
After a failure, they choose between a repair, a retry, another model or a person, among others \cite{mishra2026retrybench, bonagiri2026trace}.
Some select the facts of the failure that are shown and the budget of the next attempt \cite{schuler2026tracegate}.
Other policies try sources of help in an order learned beforehand \cite{wang2026diagnosis}, or learn the use of stored evidence for single actions \cite{huang2026verge, pu2026countermem}.
Sequential tests and paired comparisons decide when a stored text, a skill or a lesson may be trusted \cite{zhou2026many, chettupalli2026certifying, chen2026lesson}.
All these policies need outcomes before they can choose well, and paired comparisons need control attempts, that is, attempts that are made for comparison alone.
None of these policies for whole attempts after a failure chooses between an attempt with a record and one without it, so the option to abstain from memory is missing.

This option was studied in three previous studies of the author, in which the LLM itself was left unchanged.
A controller that could abstain from memory was run in shadow mode beside a fixed rule \cite{iscan2026feedback}, evaluated on replayed records \cite{iscan2026remember}, or used at every attempt of a repair loop \cite{iscan2026pythalab}.
Beside the fixed rule, the expected decision was made in the same proportion of 200 cases with and without the controller \cite{iscan2026feedback}.
The present study adopts the idea of abstaining from memory.
The numbers obtained on replayed records are not used as evidence, because the events had been generated together with their features.
In none of these studies did the agent have to finish a memory-free solution before a record was retrieved, and the net loss relative to this solution was not bounded.
It thus remained open what a choice of this kind can gain and what it can lose.

The largest gain of such a choice is known for special cases.
It was measured against a fixed model or a fixed order \cite{pishehvar2026evaluating, sun2026effort}, and it is stated in expectation for two models, an error-free verifier and a fallback that always succeeds \cite{zhou2026routeanything}.
No such bound was found for a memory as one of the sources or for tests that incorrect solutions can pass.
The possible loss is a second question.
An unsuitable record can do harm until its quality is known, so this loss has to be bounded from the start.

To bound such a loss, guarantees are used.
For agents with memory, the known guarantees hold in expectation, in one case only up to a margin \cite{li2026counterfactual, zhang2026ratchet}, or with high probability \cite{zhao2026evolving, wang2026certified, zhou2026many}.
Neither kind rules out a large loss in a single run.
Guarantees that hold in every run are known from other fields.
A reserve for the worst-case loss protects a portfolio while outcomes are pending \cite{mohammadpourazari2026safe}.
Conservative bandits can keep the cumulative reward above a fixed fraction of the known reward of a default action \cite{wu2016conservative}.
Learning-augmented online algorithms are kept close to an expert algorithm that runs in parallel \cite{li2023learning, li2023robust}.
In one design for recommender systems, every source of ratings has an account of its own, which limits the immediate harm of these ratings \cite{resnick2007influence}.
All of them need a reference relative to which a loss is measured.
For an agent with memory, this reference is the memory-free solution, and this solution is not observed when a record has been read first.
A guarantee in every run thus depends on when a record is retrieved, and also on how the solution is assessed.

The assessment of solutions is usually left to tests, but incorrect solutions can pass them.
Shared solutions that exploited the visible tests were imitated, and far more incorrect solutions then passed in several models \cite{vaid2026causal, hu2026reward}.
A malicious suggestion in the issue text raised the proportion of vulnerable patches among those that passed all tests \cite{peng2025correct}.
People also submitted more incorrect patches that passed the tests after a deceptive suggestion \cite{eladawy2024automated}.
Benign notes can mislead as well.
In 5 to 96\% of the episodes with such notes, depending on the model, agents changed a correct test so that it hid an injected defect, compared with 0 to 36\% without memory \cite{liang2026memory}.
Memory does not always have this effect.
Among 144 patches that had passed all tests, those made with the history of the project were correct about as often as the others or more often, depending on the benchmark \cite{shi2025hafixagent}.
Some records can still lead the agent to incorrect solutions that the tests do not reject.
Such a loss is seen only when a person or hidden tests assess the solution later, so it has to be bounded while this assessment is still pending.

For an agent with memory, none of the methods above bounds a loss of this kind in every run, and four problems remain unsolved.
Some methods retrieve a record only after failed memory-free attempts \cite{ehsani2025hierarchical, wang2026chiparc}.
No study was found, however, that states when the gain of a record over a further memory-free attempt can be identified without control attempts.
A gain is identified when it is certain for every outcome that the attempt which was not made could have had.
No bound was found on the gain of a choice between a further attempt and a record when the tests make errors.
For the net loss of an agent with memory, no bound was found that holds in every run, also when assessments are delayed or missing.
No comparison was found either between one attempt with a record and one more memory-free attempt after a failed retry, when neither of them sees a failed solution.
These statements rest on a search of arXiv, the web, a paper index and a local collection of 3,414 works, which was run by sessions of a language model.
Most hits were screened by title only, so relevant work may have been missed.
All four problems concern one decision, namely when a record is read and what loss its use may cause, so they have to be solved together.

To solve these problems together, a last-place memory rule with a prepaid loss account is developed in this study for LLM-based coding agents (Fig.~\ref{fig:framework}, Algorithm~\ref{alg:extra}).
The rule combines retrieval-augmented generation, repeated sampling in a clean context, test-based verification and online accounting of losses.
The LLM first generates its solution without stored records, and a solution that passes the tests, which serve as the verifier, is accepted and kept unchanged.
After a failure, one retry can be sampled in a clean context, that is, without the failed solution and its trajectory.
Only when all these attempts have failed is one record retrieved for a last attempt, which is kept only if it passes the same tests.
The principle behind this order is known from the evaluation of diagnostic tests in medicine, where the gain of a new test can be measured on the patients in whom the existing test was negative \cite{bossuyt2006comparative}.
A last attempt that passes the tests can still be incorrect, which is a false acceptance, and every extra attempt has a cost, so this remaining loss has to be bounded as well.

To bound it, every source of extra attempts receives an account with a fixed budget $B$, counted in solved issues.
An attempt is started only while the account covers its cost cap, that is, the highest cost allowed, and its worst-case harm.
The reserve for the harm of an accepted attempt stays blocked until a person or hidden tests have assessed it.
Reserves for pending outcomes are known from safe portfolio rules \cite{mohammadpourazari2026safe} and accounts per source from recommender systems \cite{resnick2007influence}.
Here the loss is measured relative to the memory-free solution, which is known because the record comes last.
For every record, the cumulative net gain $N_t$ of the paid attempts over the solutions that they replace is proved to satisfy $N_t\ge -B$ at every time $t$ (Theorem~\ref{thm:account}).
The conditions are that the assessments that arrive are correct and that cost and harm stay within their limits.
An oracle selector knows the outcomes of the retry and of the attempt with the record in advance and makes only the better one.
On a failed issue, the net reward of trying the retry and then the record is proved to be at most the cost of one attempt below that of this selector, apart from errors of the verifier (Theorem~\ref{thm:nochoice}).
The rule therefore uses no learned selector.
The proofs do not say how much a record gains.
Its gain and its harm were therefore also measured with two LLMs, on single faulty functions instead of issues and with constructed records.

From the developed rule, its proofs and these measurements, four contributions follow:
\begin{itemize}
\item A last place for memory is introduced that preserves accepted solutions.
By the order of Algorithm~\ref{alg:extra}, no record can replace a solution that has passed the tests, whatever the record says (Proposition~\ref{thm:place}).
In this place, the gain of the record over a retry is identified before attempt costs, without a control attempt.
This holds for an agent that would have retried, and with correct assessments.
When the record is read before the retry and the retry is then not made, no gain is identified at equal attempt costs (Proposition~\ref{prop:opposite}).
\item An upper bound is derived on the net gain of any selector between the retry and the record.
While the budget lasts and no issue affects another, even an oracle selector that makes only one of the same two attempts gains at most the cost of one attempt per failed issue over the last-place order, apart from errors of the verifier (Theorem~\ref{thm:nochoice}, Corollary~\ref{cor:chooser}).
A learned selector between the two can thus add little when attempts are cheap and false acceptances are rare.
\item The net loss is bounded in every run and for any record.
With the prepaid account, the net loss of the last attempts stays within the budget, also when assessments are delayed or missing (Theorem~\ref{thm:account}, Corollary~\ref{cor:references}).
This holds if the assessments that arrive are correct, cost and harm stay within set limits, and no issue affects another.
Streams with incorrect patches that pass the tests were replayed with correct and immediate assessments.
A budget of 5 held the maximum net loss relative to one retry per issue to 4.0 solved issues, compared with 30.8 without an account (Section~\ref{subsec:res-accounts}).
\item The net gain of a record in the last place is measured over a second retry, that is, over a further attempt without a record.
With a constructed record that contains the repair, the net gain of the last attempt of the larger of two LLMs over a second retry was 0.461 solved functions per failed function (95\% confidence interval 0.346 to 0.576).
For the smaller LLM, this net gain was not significant with records that only describe the fault.
With incorrect patches that the tests mostly rejected, any loss of this LLM relative to stopping was below 0.05, but relative to a second retry it was 0.082 (Section~\ref{subsec:res-confirm}).
With correct records, the last place itself gave no significant net gain over reading the same record before the retry (Section~\ref{subsec:res-last}).
\end{itemize}

The bounds on the gain of a selector and on the net loss hold for any record, but the rule is meant only for issues whose failure is detected by a test or another verifier (Section~\ref{subsec:res-public}).
Among the records tested, a significant net gain over a second retry was found with both LLMs only for one that contains the repair.
Such records were rare in the histories of real projects, so it is open whether real records help in the last place (Section~\ref{subsec:res-real}).
Within this scope, memory can add solutions under a loss limit that is set beforehand, without learning which records to trust.

The remainder of this paper is organized as follows.
In Section~\ref{sec:method}, the last-place rule, the prepaid account and their guarantees are presented.
In Section~\ref{sec:results}, the setup is described and the gain, the harm and the loss under the account are reported.
The findings are related to earlier methods and their limitations are discussed in Section~\ref{sec:discussion}, and conclusions are drawn in Section~\ref{sec:conclusion}.
Appendix~\ref{app:proofs} contains the full statements and their proofs, and formal versions of the statements were also proved in the proof assistant Lean.
A way to select a record with a bounded error rate is described in Appendix~\ref{app:gate}, and the prompts, settings and records are given in Appendix~\ref{app:details}.

\section{Method}\label{sec:method}

The last-place memory rule is an online decision procedure around an unchanged LLM-based coding agent.
It receives an issue, the code, a set of tests and a store of older records, and it returns one solution with its origin and its test status.
It differs from the methods of Section~\ref{sec:introduction} in its algorithm, its guarantees and its evaluation.
A record is retrieved only after all memory-free attempts have failed, and every extra attempt has to be admitted by a prepaid account.
For this order, the identifiable gain of a record and the upper bounds on the gain of source selection and on the net loss are derived.
In the evaluation, the gain of a record is separated from the gain of one more attempt.
No weights are trained, and no policy for the source selection is learned.

\subsection{General framework}\label{subsec:structure}

\begin{figure}[htbp]
\centering
\begin{tikzpicture}[
  x=1cm, y=1cm, >={Stealth[length=5.5pt,width=4.5pt]},
  every node/.style={font=\fontsize{9.5}{11.4}\selectfont, text=figink},
  box/.style={fill=white, draw=#1, rounded corners=3pt, align=center, minimum width=2.5cm, minimum height=1.15cm, inner sep=2pt, line width=0.7pt},
  io/.style={align=center, minimum width=2.0cm, minimum height=1.15cm, inner sep=2pt, fill=black!6, rounded corners=3pt},
  panel/.style={rounded corners=6pt, fill=#1},
  title/.style={font=\fontsize{9.5}{11.4}\selectfont\bfseries, text=#1, anchor=west, inner sep=0pt},
  tag/.style={font=\fontsize{8.5}{10}\selectfont\bfseries, text=#1, anchor=east, inner sep=0pt},
  flow/.style={->, line width=0.9pt, draw=#1, rounded corners=3pt},
  fb/.style={->, line width=0.9pt, draw=accink, densely dashed, rounded corners=3pt},
  lab/.style={font=\fontsize{8.5}{10}\selectfont, inner sep=2.5pt, align=center}
]
\definecolor{figink}{RGB}{31,35,40}\definecolor{ownink}{RGB}{89,97,107}\definecolor{memink}{RGB}{31,95,175}\definecolor{accink}{RGB}{186,84,20}
\fill[panel=black!4] (2.6,1.3) rectangle (8.7,-1.0);
\fill[panel=black!9] (9.45,1.3) rectangle (12.25,-4.5);
\fill[panel=memink!9] (2.6,-2.2) rectangle (5.45,-4.5);
\fill[panel=memink!9] (5.85,-2.2) rectangle (8.7,-4.5);
\fill[panel=accink!9] (2.6,-5.4) rectangle (12.25,-7.7);
\node[title=figink] at (2.8,0.95) {1\enspace Memory-free generation};
\node[title=figink] at (9.65,0.95) {2\enspace Verification};
\node[title=memink] at (2.8,-2.55) {3\enspace Retrieval};
\node[title=memink] at (6.05,-2.55) {4\enspace Last place};
\node[title=accink] at (2.8,-5.75) {5\enspace Prepaid loss accounting};
\node[tag=memink] at (8.55,-4.27) {P1, P2, P3};
\node[tag=accink] at (12.05,-5.75) {P4};
\node[io] (issue) at (1.0,-0.1) {Issue,\\ code, tests};
\node[box=ownink] (base) at (4.05,-0.1) {Baseline\\ procedure};
\node[box=ownink] (retry) at (7.25,-0.1) {Retry};
\node[box=ownink, minimum width=2.1cm, minimum height=3.4cm] (check) at (10.85,-1.6) {Verifier\\[5pt] \fontsize{8.5}{10}\selectfont same tests\\ \fontsize{8.5}{10}\selectfont for every\\ \fontsize{8.5}{10}\selectfont attempt};
\node[io, fill=memink!15] (store) at (1.0,-3.45) {Older\\ records};
\node[box=memink, minimum width=2.35cm] (select) at (4.025,-3.45) {One record\\ or none};
\node[box=memink, minimum width=2.35cm] (last) at (7.275,-3.45) {Last\\ attempt};
\node[io, minimum width=1.85cm] (out) at (14.27,-1.6) {One\\ solution};
\node[box=accink] (ao) at (4.05,-6.75) {Account of\\ retries, $B_{\mathsf{o}}$};
\node[box=accink] (ar) at (7.25,-6.75) {Account of\\ records, $B$};
\node[box=accink, minimum width=2.1cm] (judge) at (10.85,-6.75) {Later\\ assessment};
\node[lab, anchor=south] at (6.75,-1.6) {all memory-free attempts have failed};
\draw[flow=ownink] (issue) -- (base);
\draw[flow=ownink] (base) -- node[lab, above] {fails} (retry);
\draw[flow=ownink] (8.7,-0.1) -- (check.west |- 0,-0.1);
\draw[flow=memink] (store) -- (select);
\draw[flow=memink] (select) -- (last);
\draw[flow=memink] (8.7,-3.15) -- (check.west |- 0,-3.15);
\draw[flow=ownink] (check.west |- 0,-1.6) -- (4.025,-1.6) -- (4.025,-2.2);
\draw[flow=ownink] (check) -- (out);
\node[lab, anchor=south] at (12.78,-1.6) {passes};
\draw[fb] (7.25,-5.4) -- node[lab, right] {admits} (7.25,-4.5);
\draw[fb] (out) |- node[lab, pos=0.25, left] {accepted\\ extra\\ attempts} (judge.east);
\draw[fb] (judge) -- node[lab, above] {settles} (ar);
\end{tikzpicture}%
\caption{General framework of the last-place memory rule. P1 to P4 are the properties of Table~\ref{tab:properties}. The account of the retries admits and is settled in the same way as that of the records.}
\label{fig:framework}
\end{figure}
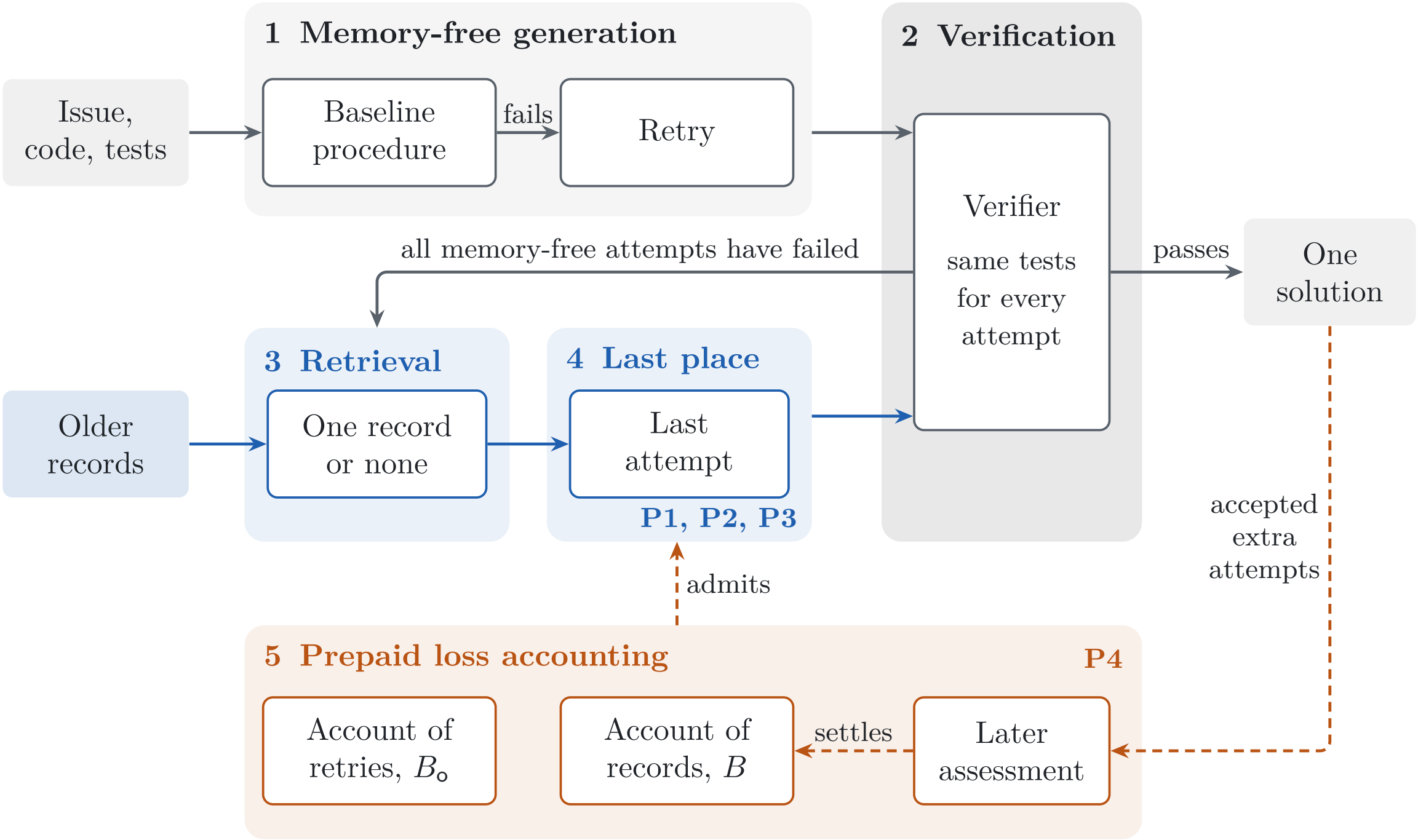

The general framework is shown in Fig.~\ref{fig:framework}.
It has five modules, namely memory-free generation, verification, retrieval, the last place and the loss accounts.
The generation module produces solutions without memory.
The existing solution process of the agent, without stored records, is termed the \emph{baseline procedure}, and it can be one attempt or a loop of attempts.
After its failure, one memory-free \emph{retry} can be added in a \emph{clean context}, that is, without the failed solution and its trajectory.
Both together form the \emph{memory-free plan}, and the solution that this plan leaves is the \emph{memory-free solution}.
The verification module applies the same fixed set of tests, termed the \emph{verifier}, to every attempt.
A solution that passes all of these tests is \emph{accepted}, and any other solution is \emph{rejected}.
No model takes part in the verifier.
The retrieval module selects at most one record that is older than the issue.
The last-place module generates the \emph{last attempt} in a clean context that contains the issue and this record.
The accounting module keeps the loss accounts.
Every attempt that is added after the baseline procedure is termed an \emph{extra attempt}, and each source of extra attempts, the retries and the records, has an account of its own.
A person or hidden tests assess later whether an accepted extra attempt and the solution that it replaced are correct.
This \emph{assessment} settles the account.

\subsection{Functional architecture}\label{subsec:function}

\begin{figure}[htbp]
\centering
\begin{tikzpicture}[
  x=1cm, y=1cm, >={Stealth[length=5.5pt,width=4.5pt]},
  every node/.style={font=\fontsize{9.5}{11.4}\selectfont, text=figink},
  box/.style={fill=white, draw=#1, rounded corners=3pt, align=center, minimum width=2.2cm, minimum height=1.15cm, inner sep=2pt, line width=0.7pt},
  end/.style={fill=#1, rounded corners=3pt, align=center, minimum width=2.3cm, minimum height=1.15cm, inner sep=2pt},
  num/.style={font=\fontsize{8.5}{10}\selectfont\bfseries, text=#1, anchor=south west, inner sep=1.5pt},
  lane/.style={rounded corners=6pt, fill=#1},
  side/.style={rotate=90, font=\fontsize{9.5}{11.4}\selectfont\bfseries, text=#1},
  flow/.style={->, line width=0.9pt, draw=ownink, rounded corners=3pt},
  fb/.style={->, line width=0.9pt, draw=accink, densely dashed, rounded corners=3pt},
  lab/.style={font=\fontsize{8.5}{10}\selectfont, inner sep=2.5pt}
]
\definecolor{figink}{RGB}{31,35,40}\definecolor{ownink}{RGB}{89,97,107}\definecolor{memink}{RGB}{31,95,175}\definecolor{accink}{RGB}{186,84,20}
\fill[lane=black!4] (0,1.15) rectangle (15.2,-3.75);
\fill[lane=memink!9] (0,-3.95) rectangle (15.2,-8.1);
\fill[lane=accink!9] (0,-8.3) rectangle (15.2,-10.0);
\node[side=ownink] at (0.33,-1.3) {Memory-free plan};
\node[side=memink] at (0.33,-6.0) {Memory};
\node[side=accink] at (0.33,-9.15) {Accounts};
\node[end=black!9, minimum width=2.0cm] (issue) at (1.85,0) {Issue};
\node[box=ownink] (base) at (4.85,0) {Baseline\\ procedure};
\node[box=ownink] (c1) at (7.75,0) {Verifier};
\node[box=accink] (ao) at (4.85,-2.3) {Account\\ admits?};
\node[box=ownink] (retry) at (7.75,-2.3) {Retry};
\node[box=ownink, minimum width=1.7cm] (c2) at (10.5,-2.3) {Verifier};
\node[end=black!14] (own) at (13.55,-1.15) {\textbf{Memory-free}\\ \textbf{solution}\\ returned};
\node[box=memink, minimum width=2.0cm] (sel) at (1.85,-5.1) {One record\\ or none};
\node[box=accink] (ar) at (4.85,-5.1) {Account\\ admits?};
\node[box=memink] (last) at (7.75,-5.1) {Last\\ attempt};
\node[box=ownink, minimum width=1.7cm] (c3) at (10.5,-5.1) {Verifier};
\node[end=memink!24] (new) at (13.55,-5.1) {\textbf{Last attempt}\\ returned};
\node[end=black!14, minimum width=3.0cm] (fail) at (7.75,-7.25) {\textbf{Failed solution}\\ returned with a flag};
\node[box=accink] (settle) at (7.75,-9.15) {Settle\\ the account};
\node[box=accink, minimum width=2.3cm] (judge) at (13.55,-9.15) {Later\\ assessment};
\foreach \n/\p/\c in {1/base/ownink, 2/c1/ownink, 3/ao/accink, 4/retry/ownink, 5/sel/memink, 6/ar/accink, 7/last/memink, 8/judge/accink, 9/settle/accink} \node[num=\c] at (\p.north west) {\n};
\draw[flow] (issue) -- (base);
\draw[flow] (base) -- (c1);
\draw[flow] (c1.east) -- node[lab, above, pos=0.4] {passes} (13.0,0) -- (13.0,-0.575);
\draw[flow] (c1.south) -- (7.75,-1.05) -- node[lab, above, pos=0.35] {fails} (4.85,-1.05) -- (ao.north);
\draw[flow] (ao) -- node[lab, above] {yes} (retry);
\draw[flow] (retry) -- (c2);
\draw[flow] (c2.east) -- node[lab, above, pos=0.42] {passes} (13.0,-2.3) -- (13.0,-1.725);
\draw[flow] (c2.south) -- (10.5,-3.4) -- node[lab, above, pos=0.16] {fails} (1.85,-3.4) -- (sel.north);
\draw[flow] (ao.west) -- node[lab, above, pos=0.45] {no} (1.85,-2.3) -- (sel.north);
\draw[flow] (sel) -- (ar);
\draw[flow] (ar) -- node[lab, above] {yes} (last);
\draw[flow] (last) -- (c3);
\draw[flow] (c3) -- node[lab, above] {passes} (new);
\draw[flow] (ar.south) -- (4.85,-7.25) -- node[lab, above, pos=0.42] {no} (fail.west);
\draw[flow] (c3.south) -- (10.5,-7.25) -- node[lab, above, pos=0.42] {fails} (fail.east);
\draw[fb] (fail) -- (settle);
\draw[fb] (new) -- (judge);
\draw[fb] (own.east) -- (14.95,-1.15) -- (14.95,-9.15) -- (judge.east);
\draw[fb] (judge) -- (settle);
\draw[fb] (settle.west) -- (3.3,-9.15) -- (3.3,-5.4) -- ([yshift=-0.3cm]ar.west);
\draw[fb] (3.3,-5.4) -- (3.3,-2.6) -- ([yshift=-0.3cm]ao.west);
\end{tikzpicture}%
\caption{Functional architecture for one issue. The numbers are the steps of the text, and the dashed lines settle the accounts. Accepted extra attempts and the solutions that they replaced are assessed. Without a record, the failed solution is returned as well.}
\label{fig:function}
\end{figure}
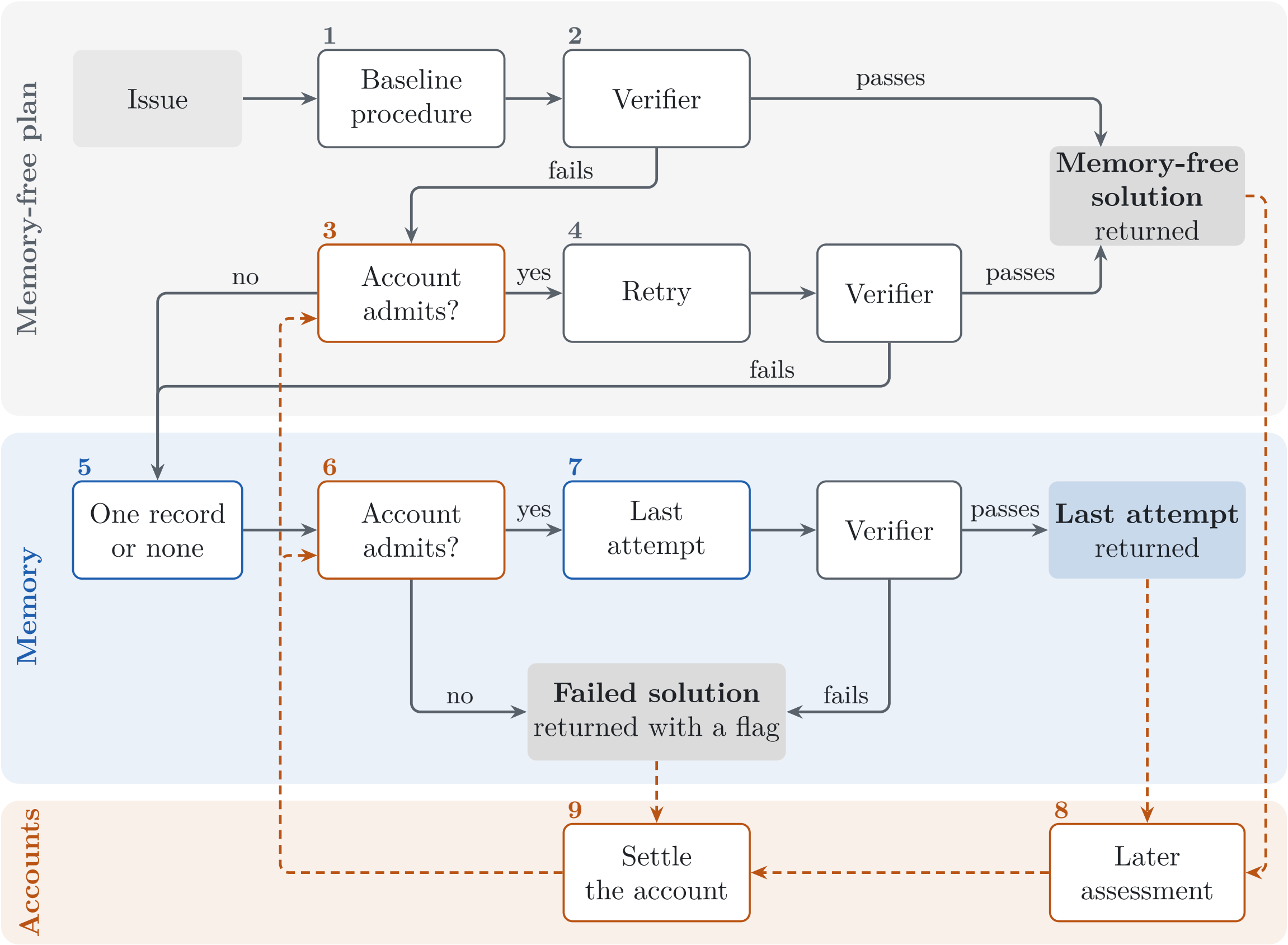

The functional architecture is shown in Fig.~\ref{fig:function} for one issue, and Algorithm~\ref{alg:extra} gives the same steps.
The baseline procedure generates a solution (step~1), and the verifier accepts or rejects it (step~2).
An accepted solution is returned unchanged, and no record is retrieved.
An issue on which the baseline procedure has failed the tests is termed a \emph{failed issue}.
After a failure, the account of the retries decides on admission (step~3).
The retry is generated (step~4) only if the available balance $U_{\mathsf{o}}$ of this account covers the cost cap $c$ of an attempt and a reserve $a$ for its worst case.
If the retry fails or is not admitted, at most one record $s_i$ is retrieved (step~5).
The last attempt is generated (step~7) only if there is such a record and the available balance $U$ of the account of the records covers $c+a$ (step~6).
It is returned when the verifier accepts it.
Otherwise the solution of the baseline procedure is returned and flagged as failed.
Accepted extra attempts are assessed later, together with the solutions that they replaced (step~8), and the accounts are settled (step~9).
The updated balance decides whether a source may be used again.
The symbols of the figure and of the algorithm are defined in the next subsections.

\begin{algorithm}[!htbp]
\caption{Last-place memory rule for one issue}
\label{alg:extra}
\begin{algorithmic}[1]
\Require issue $i$, verifier, older records $\mathcal{M}_i$, cost cap $c$, reserve $a=1+M$, available balances $U_{\mathsf{o}}$ and $U$ of the accounts of retries and of records at their latest values, with $U_{\mathsf{o}}=0$ where no retry is added
\Ensure the returned solution, with its origin and its test status
\State Fix the verifier \Comment{before any record is retrieved}
\State Run the baseline procedure and test its solution \Comment{no stored record}
\If{it is rejected and $U_{\mathsf{o}}\ge c+a$} \State deduct $c+a$ from $U_{\mathsf{o}}$ and generate the retry in a clean context, stopped so that it and its tests cost at most $c$
\State test it, refund the unspent cost, and refund $a$ if it is rejected
\EndIf
\If{one of them is accepted} \State return it and stop \Comment{P1: no record is retrieved, $S_i=1$}
\EndIf
\State Retrieve at most one record $s_i\in\mathcal{M}_i$ \Comment{P2: after a retry that was made has failed}
\If{no record is retrieved or $U<c+a$} \State return the solution of the baseline procedure, flagged as failed, and stop
\EndIf
\State Deduct $c+a$ from $U$ and generate the last attempt with $s_i$ in a clean context, with the same stop \Comment{P4}
\State Test it and refund the unspent cost
\If{$Q_i=1$} \State return it with a reference to its record
\Else \State return the solution of the baseline procedure, flagged as failed, and refund $a$
\EndIf
\State Later, at every assessment of a retry or a last attempt that was returned:
\State \hspace{1em} $d$ is its reward minus that of the solution it replaced, which counts as 1 where it is not assessed
\State \hspace{1em} at the first assessment, refund the reserve and add $d$ to the balance, at a later one add the change of $d$
\State \hspace{1em} in both cases, do not lower the balance of the account below 0
\end{algorithmic}
\end{algorithm}

Four properties follow from these steps, three of them for any record, and they carry the contributions of this study.
They are listed in Table~\ref{tab:properties} and explained in the next subsections, and Fig.~\ref{fig:framework} shows them at their modules.
Their exact statements with all conditions and the proofs are given in Appendix~\ref{app:proofs}.

\begin{table}[htbp]
\centering
\caption{Properties of the last-place memory rule, with the steps of Fig.~\ref{fig:function}.}
\label{tab:properties}
\setlength{\tabcolsep}{5pt}
\begin{tabularx}{\linewidth}{@{}l >{\raggedright\arraybackslash}p{36mm} l >{\raggedright\arraybackslash}X l@{}}
\toprule
 & \hd{Property} & \hd{Steps} & \hd{Short form} & \hd{Full statement} \\
\midrule
\hd{P1} & Preservation of accepted solutions & 1 to 5 & $x_i=o_i$ whenever $S_i=1$, for every record & Proposition~\ref{thm:place} \\
\addlinespace
\hd{P2} & Identifiable gain & 4 to 8 & gain $1-e$ over the memory-free plan when the last attempt is assessed as correct and the replaced solution as incorrect & Proposition~\ref{prop:opposite} \\
\addlinespace
\hd{P3} & Bounded gain of source selection & 3 to 7 & net gain of at most $\max(e',e)+\delta$ per failed issue over the rule & Theorem~\ref{thm:nochoice} \\
\addlinespace
\hd{P4} & Bounded net loss in every run & 3, 6, 8, 9 & $N_t\ge-B$ at every time $t$ & Theorem~\ref{thm:account} \\
\bottomrule
\end{tabularx}
\end{table}

\subsection{Memory-free generation and test-based verification}\label{subsec:issue}

A solution is \emph{correct} when it resolves the issue, whatever the result of the tests, and \emph{incorrect} otherwise.
Let $S_i=1$ when the memory-free solution of issue $i$ is accepted, and let $Q_i=1$ when the last attempt is accepted.
The \emph{reward} of a solution is counted in solved issues, and no model is trained with it.
It is 1 for a correct solution, 0 for an incorrect one that is flagged as failed, and $-L$ for an incorrect one that is accepted, where the penalty $L\ge0$ is set by the user.
The reward of the memory-free solution is $o_i$, that of the last attempt is $y_i$, and that of the solution returned at the end is
\begin{equation}\label{eq:result}
x_i=h_i\,y_i+(1-h_i)\,o_i,
\qquad
h_i=\ind\{S_i=0\}\,\ind\{s_i\neq\varnothing\}\,Q_i .
\end{equation}
The indicator $h_i$ says that the last attempt is returned.
It is 1 only when the memory-free solution has been rejected, a last attempt has been made with a record $s_i$ and this attempt has been accepted.
No last attempt is made for $s_i=\varnothing$, that is, when no record is retrieved or the account does not admit the attempt.
The records older than issue $i$ are denoted by $\mathcal{M}_i$.
An incorrect last attempt that is accepted can do more or less harm than the penalty $L$, and the \emph{worst-case harm} of an accepted solution is denoted by $M\ge L$.
A \emph{policy} is any procedure that decides which attempts are made, and its \emph{net reward} is the reward of the solutions that it returns minus the cost of its attempts.
Its \emph{net gain} over another policy is the difference between the two net rewards, and a negative net gain is a net loss.

The verifier consists of the existing tests of the code and of a test that reproduces the issue where a person has supplied one.
It is fixed before any record is retrieved, and tests written by the agent are not used.
The verifier can make two errors.
The \emph{false rejection rate} $\varphi$ is the probability that a correct memory-free solution is rejected, and the \emph{false acceptance rate} $\psi$ is the probability that an incorrect one is accepted:
\begin{equation}\label{eq:errors}
\varphi=\Prob(S=0\mid\text{solution correct}),
\qquad
\psi=\Prob(S=1\mid\text{solution incorrect}).
\end{equation}
Neither rate is assumed to be zero.
The retry and the last attempt are sampled at a temperature above 0, because greedy decoding would repeat the first solution for the same prompt.
Every extra attempt works on a fresh copy of the code, and the tests run on another copy, isolated from the agent and without network access.
As an exception, a solution that changes the tests or the build is rejected even when it passes the tests.
Two conditions are used below.
Under \emph{separation}, the memory-free solution of an issue and its test result do not depend on whether a record is read for this issue.
Under \emph{bounded harm}, a last attempt that is returned has a reward of at least $-M$.

\subsection{Last-place memory retrieval}\label{subsec:place}\label{subsec:choice}\label{subsec:credit}\label{subsec:naming}

The order of the attempts gives the first three properties.

Property P1 is the \emph{preservation of accepted solutions}.
A record is retrieved in step~5, after the memory-free solution has been rejected.
An accepted memory-free solution is therefore returned unchanged,
\begin{equation}\label{eq:keep}
S_i=1\ \Longrightarrow\ x_i=o_i ,
\end{equation}
for every store of records and every retriever.
Nothing is assumed about the records, so this also holds for incorrect, outdated and adversarial ones.
Two losses remain possible, namely a correct memory-free solution that was falsely rejected and a falsely accepted last attempt.
Both are bounded by the account of Section~\ref{subsec:account}.

Property P2 is an \emph{identifiable gain}.
An attempt with a record may succeed through repeated sampling alone, so its gain has to be measured over the memory-free plan with its retry.
An amount of gain over this plan is \emph{identified} when the gain reaches it for every outcome that a retry which was not made could have had.
In the \emph{record-first order}, the record is read before the retry, and the retry is made only when the attempt with the record fails.
If the attempt with the record passes, the retry is never made, and its outcome stays unobserved.
At equal costs no gain is then identified, however good the record is.
In the last place, every retry that is made has already failed when the record is retrieved.
After a failed retry, a last attempt that is assessed as correct and replaces a solution that is assessed as incorrect therefore has the identified gain $1-e$, where $e$ is the cost of the attempt.
No control attempt is made for the comparison, but the assessments have to be correct.
The loss through the last-place order is small, because with an error-free verifier the net gain of the record-first order over it is at most the cost of one retry per failed issue.

Property P3 is a \emph{bounded gain of source selection}, that is, of the decision between the retry and the record.
A \emph{source selector} makes only one of the two attempts on a failed issue, the retry or the attempt with the record.
Let the same two attempts be given on a failed issue, with the cost $e'$ for the retry and $e$ for the attempt with the record.
The net reward of the rule, which tries the retry first and then the record, is denoted by $A$, and that of a selector that makes only one of the same two attempts by $P$.
Whatever the selector knows,
\begin{equation}\label{eq:select}
P-A\ \le\ \max(e',e)+\delta .
\end{equation}
The term $\delta\ge0$ is the loss through false acceptances, and it is 0 when every accepted solution is correct.
An \emph{oracle selector} knows the outcomes of both attempts in advance and makes the better one.
Even this selector thus gains at most the cost of one attempt per failed issue over the rule, apart from false acceptances.
At a cost of 0.02 solved issues, this is one solved issue in fifty failed ones.
The bound holds while both accounts admit an attempt, the retrieval does not use the failed retry, and no issue affects another, that is, there is no interference between issues.
It does not cover a retriever that finds a better record.

The retriever of step~5 is not prescribed.
P1 and P4 hold whenever at most one older record is selected, so any retriever can be used.
A record is \emph{correct} for an issue when the repair or the diagnosis that it gives applies to the fault of this issue, and \emph{incorrect} when it gives a patch that does not repair this fault.
An optional gate can withhold a record whose estimated risk is too high.
Under the assumptions of Appendix~\ref{app:gate}, it bounds the expected rate of incorrect selections per issue, but not the \emph{precision}, that is, the proportion of correct selections among all selections.
Where an incorrect record makes the last attempt a net loss, the net gain is positive only above a \emph{break-even proportion} of correct records.
This proportion is derived in Proposition~\ref{prop:worth} and measured in Section~\ref{subsec:res-last}.

\subsection{Prepaid loss accounting}\label{subsec:account}

The order cannot exclude every loss, because an incorrect last attempt can be accepted and every extra attempt has a cost.
The remaining loss is bounded by an account for each source of extra attempts.
An account is opened with a budget $B$ and is never refilled from outside.
Its \emph{available balance} $U$ starts at $B$ and changes in three steps:
\begin{equation}\label{eq:steps}
\begin{aligned}
&\text{admission, only if } U\ge c+a: && U\leftarrow U-(c+a),\\
&\text{end of the attempt:} && U\leftarrow U+(c-e)+a\,\ind\{\text{not returned}\},\\
&\text{assessment:} && U\leftarrow U+a+d .
\end{aligned}
\end{equation}
The cost $e$ of an attempt is the cost of its model call and its tests, divided by the value of one solved issue, and it is held below the \emph{cost cap} $c$.
The costs of retrieval and of assessments are not included.
The reserve is $a=1+M$, where $M$ covers the worst-case harm of the attempt and the 1 stands for a correct solution that it may replace.
The \emph{reward difference} $d$ is the reward of the attempt minus the reward of the solution that it replaced.
An accepted attempt without an assessment thus stays charged at its worst case.
While $U<c+a$, the source is \emph{suspended}, and no attempt is made from it.

As an example, let $B=5$, $c=0.05$, $a=2$ and $e=0.02$.
After a rejected attempt, the available balance is 4.98.
After a further attempt that is accepted, it is 2.96 until the assessment.
The assessment raises it to 5.96 when the attempt has replaced an incorrect solution by a correct one, and to 3.96 when the attempt is incorrect as well.
Without this assessment, a further accepted attempt leaves 0.94, and the source is suspended.

Property P4 bounds the net loss in every run.
Let $N_t$ be the cumulative net gain at time $t$ of all attempts that an account has paid for, measured relative to the solutions that they replaced and net of attempt costs.
Since every attempt is charged at its worst case before it starts,
\begin{equation}\label{eq:loss}
N_t\ \ge\ -B\qquad\text{at every time }t .
\end{equation}
The bound is \emph{pathwise}, that is, it holds in every run and not only in expectation, for every record and every selection rule, and also when assessments are delayed or missing.
The conditions are that costs stay within the cap, that harm stays within the reserve and does not occur outside the solution, that the assessments that arrive are correct, and that a replaced solution without an assessment is counted as correct.
Each violation adds its amount to the possible loss (Theorem~\ref{thm:account}).
The verifier itself cannot serve as the assessment as long as it makes errors, because an incorrect solution that it accepts would then be credited as correct.

The loss is measured relative to the existing agent without the stored records, in the same states of the code and of the agent.
It is at most $B$ where only the records are added.
Where a retry with a budget $B_{\mathsf{o}}$ is added as well, it is at most $B_{\mathsf{o}}+B$ (Corollary~\ref{cor:references}).
Relative to an agent that works without the records from the start, both bounds also need that no issue affects another.
The account also suspends a source whose losses have used up its budget, without any learning.
A useful source should not be suspended by chance, and Proposition~\ref{prop:budget} gives a budget for which this happens with at most a chosen probability.

\FloatBarrier
\section{Results}\label{sec:results}

\subsection{Experimental setup}\label{subsec:setup}

The rule, its scope and the optional gate were examined in seven experiments (Table~\ref{tab:experiments}).
Two open-weight LLMs, the larger Qwen3.5-4B and the smaller Qwen2.5-1.5B, were run on one laptop, without tools and without a thinking mode.
The functions were taken from HumanEvalFix \cite{muennighoff2023octopack} and MBPP+ \cite{austin2021program, liu2023evalplus}.
Each function represents one issue, and unless stated otherwise the baseline procedure was one attempt, termed the first attempt.
The visible tests of a function form the verifier, and a function is solved when the returned solution also passes the hidden tests.
A function whose first attempt has failed the visible tests is termed a \emph{failed function}.
First attempts were generated at temperature 0.
Extra attempts were generated at temperature 0.8 with three seeds and in a clean context, unless stated otherwise.
In the function study they were generated with the larger LLM only, and the smaller one generated single attempts at temperature 0.
An attempt \emph{with feedback} also saw the failed solution and the output of the verifier.

\begin{figure}[htbp]
\centering
\begin{tikzpicture}[
  x=1cm, y=1cm, >={Stealth[length=5.5pt,width=4.5pt]},
  every node/.style={font=\fontsize{9.5}{11.4}\selectfont, text=figink},
  box/.style={fill=white, draw=#1, rounded corners=3pt, align=center, minimum width=2.95cm, minimum height=0.85cm, inner sep=2pt, line width=0.7pt},
  src/.style={fill=#1, rounded corners=3pt, align=center, minimum width=2.7cm, minimum height=0.85cm, inner sep=2pt},
  goal/.style={fill=black!14, rounded corners=3pt, align=center, minimum width=2.7cm, minimum height=0.85cm, inner sep=2pt},
  lane/.style={rounded corners=6pt, fill=#1},
  side/.style={rotate=90, font=\fontsize{9.5}{11.4}\selectfont\bfseries, text=#1},
  col/.style={font=\fontsize{9.5}{11.4}\selectfont\bfseries, text=ownink},
  tag/.style={font=\fontsize{8.5}{10}\selectfont\bfseries, text=#1, anchor=north east, inner sep=0pt},
  flow/.style={->, line width=0.9pt, draw=ownink, rounded corners=3pt},
  lab/.style={font=\fontsize{8.5}{10}\selectfont, inner sep=2.5pt}
]
\definecolor{figink}{RGB}{31,35,40}\definecolor{ownink}{RGB}{89,97,107}\definecolor{memink}{RGB}{31,95,175}\definecolor{accink}{RGB}{186,84,20}
\fill[lane=memink!9] (0,-0.35) rectangle (15.2,-4.75);
\fill[lane=accink!9] (0,-5.15) rectangle (15.2,-7.25);
\fill[lane=black!4] (0,-7.45) rectangle (15.2,-10.55);
\node[side=memink] at (0.33,-2.55) {New attempts};
\node[side=accink] at (0.33,-6.2) {Streams};
\node[side=ownink] at (0.33,-9.0) {Public data};
\foreach \x/\t in {2.25/Data, 5.95/Procedure, 9.75/Comparison, 13.45/Measure} \node[col] at (\x,0) {\t};
\node[tag=memink] at (15.0,-0.52) {P1, P2, P3};
\node[tag=accink] at (15.0,-5.32) {P2, P3, P4};
\node[src=memink!20] (fun) at (2.25,-1.15) {\FNv{q4.tasks} and \FNv{counts.tasks}\\ faulty functions};
\node[box=ownink, minimum width=2.5cm] (first) at (5.95,-1.15) {First attempt};
\node[box=ownink, minimum width=2.5cm] (retry) at (5.95,-2.65) {Retry};
\node[src=memink!20] (rec) at (2.25,-4.1) {Correct and\\ incorrect records};
\node[box=ownink] (stop) at (9.75,-1.6) {Stop};
\node[box=ownink] (second) at (9.75,-2.65) {Second retry};
\node[box=memink] (last) at (9.75,-4.0) {\textbf{Last attempt}\\ with a record};
\node[goal] (hidden) at (13.45,-2.65) {Hidden tests,\\ net reward};
\draw[flow] (fun) -- (first);
\draw[flow] (first) -- node[lab, right] {fails} (retry);
\draw[flow] (retry.east) -- (second.west);
\node[lab, anchor=south] at (7.62,-2.65) {fails};
\draw[flow] (8.06,-2.65) |- (stop.west);
\draw[flow] (8.06,-2.65) |- ([yshift=0.12cm]last.west);
\draw[flow, draw=memink] (rec.east |- 0,-4.18) -- ([yshift=-0.18cm]last.west);
\draw[flow] (second) -- (hidden);
\draw[flow] (stop.east) -- (11.6,-1.6) -- (11.6,-2.5) -- (hidden.west |- 0,-2.5);
\draw[flow] (last.east) -- (11.6,-4.0) -- (11.6,-2.8) -- (hidden.west |- 0,-2.8);
\node[src=accink!20] (stored) at (2.25,-6.3) {Logged attempts\\ or assumed rates};
\node[box=ownink] (draw) at (5.95,-6.3) {Random streams of\\ \FNv{replay.settings.starts} failed issues};
\node[box=accink, minimum width=3.95cm] (rules) at (9.75,-6.3) {Rule with account,\\ retries, learned policies};
\node[goal] (loss) at (13.45,-6.3) {Net reward,\\ maximum net loss};
\draw[flow, densely dashed] (hidden.south) -- (13.45,-4.95) -- node[lab, above, pos=0.5, yshift=-1pt] {} (2.25,-4.95) -- (stored.north);
\draw[flow] (stored) -- (draw);
\draw[flow] (draw) -- (rules);
\draw[flow] (rules) -- (loss);
\node[src=black!11] (rep) at (2.25,-8.0) {Repairs of\\ \FNv{public.records.repositories} projects};
\node[src=black!11] (runs) at (2.25,-9.0) {Published runs};
\node[src=black!11] (forum) at (2.25,-10.0) {Forum questions};
\node[box=ownink, minimum width=6.5cm] (search) at (7.85,-8.0) {Retrieval of an earlier change};
\node[box=ownink, minimum width=6.5cm] (further) at (7.85,-9.0) {Test results of first runs, one further run};
\node[box=ownink, minimum width=6.5cm] (gate) at (7.85,-10.0) {Selection by the optional gate};
\node[goal] (m1) at (13.45,-8.0) {Proportion with\\ the repair};
\node[goal] (m2) at (13.45,-9.0) {Detected failures,\\ added gain};
\node[goal] (m3) at (13.45,-10.0) {Incorrect\\ selections};
\foreach \a/\b/\c in {rep/search/m1, runs/further/m2, forum/gate/m3} {\draw[flow] (\a) -- (\b); \draw[flow] (\b) -- (\c);}
\end{tikzpicture}%
\caption{Experimental procedure.}
\label{fig:tests}
\end{figure}
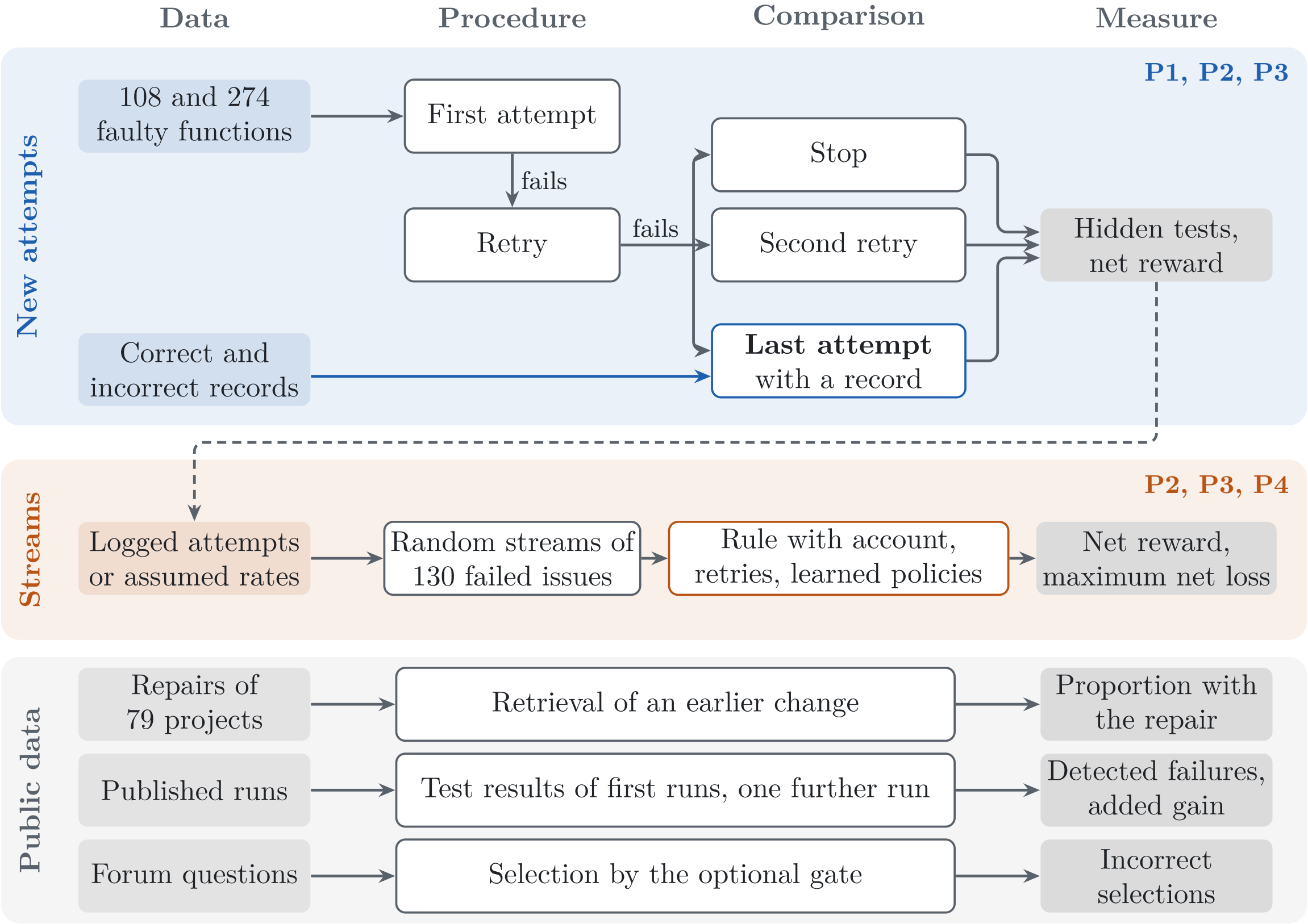

The experimental procedure is shown in Fig.~\ref{fig:tests}.
The two LLMs generated new attempts for faulty functions.
After a failed first attempt, retries and attempts with each kind of record were generated.
When the retry had failed as well, three continuations were compared, namely stopping, a \emph{second retry} without a record and a last attempt with a record.
The hidden tests then assessed the solutions, and the costs of the attempts were subtracted.
A record was also read before the first attempt or before the retry, to compare the last place with earlier places.
For the streams, no new attempts were generated.
Failed first attempts and their extra attempts were sampled at random from the \emph{logged attempts}, that is, from those that had been generated before, or their outcomes were sampled at assumed rates.
The rule, the retries and the \emph{learned policies}, which are competing methods that select the attempts by earlier outcomes (Appendix~\ref{app:details}), were evaluated on the same streams.
The streams show the net reward and the \emph{maximum net loss} over many issues.
The maximum net loss is the largest amount by which the cumulative net reward falls below that of a named reference, counted from the start of a stream, at any time and in any stream.
Public data were used to count how often earlier changes contain a repair, how often failures are detected in published runs, and how often the optional gate selects an incorrect record.

\begin{table}[htbp]
\centering
\caption{Overview of the experiments.}
\label{tab:experiments}
\begin{tabularx}{\linewidth}{@{}l >{\raggedright\arraybackslash}X l l@{}}
\toprule
\hd{Experiment} & \hd{Data} & \hd{Attempts} & \hd{Purpose} \\
\midrule
Function study & \FNv{q4.tasks} functions of HumanEvalFix & both LLMs & P1, P2, P3 \\
Confirmatory experiment & \FNv{counts.tasks} functions of MBPP+ with one injected fault & both LLMs & P2 \\
Replay of the accounts & \FNv{replay.settings.streams} streams of \FNv{replay.settings.starts} failed first attempts & logged & P3, P4 \\
Simulated streams & seven settings with assumed rates & simulated & P2, P3, P4 \\
Real repairs & \FNv{public.records.candidates} repairs in \FNv{public.records.repositories} Python projects & none & scope of the rule \\
Published runs & five public sets of runs of larger LLMs & published & scope of the rule \\
Duplicate questions & \FNv{forum.first.events} and \FNv{forum.second.events} questions of twelve forums & none & optional gate \\
\bottomrule
\end{tabularx}
\end{table}

A \emph{repair record}, which contains the repair of the present fault as a patch, and a \emph{diagnosis record}, which states only the type and the line of this fault, are correct records.
An \emph{incorrect-patch record} contains another patch of the same function that does not repair it.
An \emph{overfitting-patch record} contains an incorrect patch that passes the visible tests, for example because it combines the repair with a harmful change.
A \emph{symptom-only record} contains only the symptom and the failing test.
A record \emph{of another function} contains the repair of the most similar other function or, in Section~\ref{subsec:res-price} alone, of a random one.

The \emph{success rate}, that is, the percentage of solved functions, and the net reward are reported.
In the net reward, a correct attempt counts 1, an incorrect attempt that is accepted $-1$ (so $L=1$), and every extra attempt costs 0.02 solved functions.
A \emph{stream} is a sequence of \FNv{replay.settings.starts} failed first attempts.
The ten settings of the replay combine five proportions of correct records with incorrect-patch or with overfitting-patch records as the others.
Unless stated otherwise, they are based on the \FNv{q4.last_place.failed_functions} failed functions of the larger LLM in the function study, and those with overfitting-patch records on the \FNv{q4.last_place.with_a_deceiving_record} of them that have such a record.
The cost cap is 0.05, the budget of the records is 5 and that of the retries is 3.

Brackets give 95\% confidence intervals (CIs) over functions, and in Section~\ref{subsec:res-real} over projects, issues, tasks, bugs or random splits.
A difference is called \emph{significant} when its interval excludes zero, or the margin of a non-inferiority comparison.
Where several comparisons are adjusted together, it must also pass Holm's correction.
The comparisons of orders in the function study are exploratory, because the last place was chosen on these data.
The confirmatory experiment was made on other functions, and its functions, its records and three comparisons were \emph{prespecified}, that is, fixed before any attempt was generated.
All other comparisons on these functions are descriptive.
The tables show their main results in bold.
The prompts, settings and records are given in Appendix~\ref{app:details}.

\subsection{Preservation of accepted solutions}\label{subsec:res-price}

By P1, an accepted memory-free solution is returned unchanged.
The harm that a record can do when it is read before the first attempt, and no verifier follows, was measured first (Table~\ref{tab:kappa}).
An incorrect-patch record lowered the number of solved functions by \FNv{less.q4.no_check.solved.wrong-same|q4.no_check.solved_alone}\% for the larger LLM and by \FNv{less.q1.no_check.solved.wrong-same|q1.no_check.solved_alone}\% for the smaller one.
The repair of the most similar other function lowered it by \FNv{less.q4.no_check.solved.wrong-near|q4.no_check.solved_alone}\% and \FNv{less.q1.no_check.solved.wrong-near|q1.no_check.solved_alone}\%.
The repair of a random function lowered it by \FNv{less.q1.no_check.solved.wrong-far|q1.no_check.solved_alone}\% for the smaller LLM, and for the larger one the loss was not significant.
When a further attempt followed a rejection on both sides and the record stayed in its context, the incorrect-patch record still lowered the success rate of the larger LLM by \FN{down.plans_per_100.wrong-same.old} percentage points.
A repair record raised the number of solved functions by \FNv{more.q4.no_check.solved.right-patch|q4.no_check.solved_alone}\% and \FNv{more.q1.no_check.solved.right-patch|q1.no_check.solved_alone}\%, and the gain from a diagnosis record was not significant.
In the last place, every function that the first attempt had solved stayed solved with each of these records.

\begin{table}[htbp]
\centering
\caption{Success rate when a record is read before the first attempt without a verifier (\% of \FNv{q4.tasks} functions, change in percentage points).}
\label{tab:kappa}
\begin{tabular}{@{}l r r@{\hspace{4pt}}l @{\hspace{18pt}} r r@{\hspace{4pt}}l@{}}
\toprule
 & \multicolumn{3}{c}{\hd{Qwen3.5-4B}} & \multicolumn{3}{c}{\hd{Qwen2.5-1.5B}} \\
\cmidrule(lr){2-4}\cmidrule(l){5-7}
\hd{Record} & \hd{Solved} & \multicolumn{2}{c}{\hd{Change}} & \hd{Solved} & \multicolumn{2}{c}{\hd{Change}} \\
\midrule
None & \FNv{pct.q4.no_check.solved_alone} &  &  & \FNv{pct.q1.no_check.solved_alone} &  &  \\
Repair & \FNv{pct.q4.no_check.solved.right-patch} & \FNv{pct.q4.no_check.gain.right-patch} & \intv{\FN{pct.q4.no_check.gain.right-patch}} & \FNv{pct.q1.no_check.solved.right-patch} & \FNv{pct.q1.no_check.gain.right-patch} & \intv{\FN{pct.q1.no_check.gain.right-patch}} \\
Diagnosis & \FNv{pct.q4.no_check.solved.right-hint} & \FNv{pct.q4.no_check.gain.right-hint} & \intv{\FN{pct.q4.no_check.gain.right-hint}} & \FNv{pct.q1.no_check.solved.right-hint} & \FNv{pct.q1.no_check.gain.right-hint} & \intv{\FN{pct.q1.no_check.gain.right-hint}} \\
Incorrect patch & \focus{\FNv{pct.q4.no_check.solved.wrong-same}} & \focus{\FNv{pct.neg.q4.no_check.cost.wrong-same}} & \intv{\FN{pct.neg.q4.no_check.cost.wrong-same}} & \focus{\FNv{pct.q1.no_check.solved.wrong-same}} & \focus{\FNv{pct.neg.q1.no_check.cost.wrong-same}} & \intv{\FN{pct.neg.q1.no_check.cost.wrong-same}} \\
Most similar other function & \FNv{pct.q4.no_check.solved.wrong-near} & \FNv{pct.neg.q4.no_check.cost.wrong-near} & \intv{\FN{pct.neg.q4.no_check.cost.wrong-near}} & \FNv{pct.q1.no_check.solved.wrong-near} & \FNv{pct.neg.q1.no_check.cost.wrong-near} & \intv{\FN{pct.neg.q1.no_check.cost.wrong-near}} \\
Random other function & \FNv{pct.q4.no_check.solved.wrong-far} & \FNv{pct.neg.q4.no_check.cost.wrong-far} & \intv{\FN{pct.neg.q4.no_check.cost.wrong-far}} & \FNv{pct.q1.no_check.solved.wrong-far} & \FNv{pct.neg.q1.no_check.cost.wrong-far} & \intv{\FN{pct.neg.q1.no_check.cost.wrong-far}} \\
\bottomrule
\end{tabular}
\end{table}

Reading a record first without a verifier increases the success rate only above a break-even proportion of repair records.
With incorrect-patch records as the others, this proportion was \FNv{pct.q4.weaker_checks.none.wrong-same.order_changes_at.formula}\% for the larger and \FNv{pct.q1.weaker_checks.none.wrong-same.order_changes_at.formula}\% for the smaller LLM, as point estimates.

The order with the memory-free attempt first was then compared with the order with the record first under verifiers of different strength, where the second attempt follows only after a rejection (Table~\ref{tab:weak}).
With all visible tests as the verifier, both orders solved the same functions with these records.
With one test, the success rate of the smaller LLM was \FN{up.q1.weaker_checks.shown.wrong-same.own_first_minus_record_first_per_100} percentage points higher when its memory-free attempt came before an incorrect-patch record, and for the larger LLM this difference was not significant.
With a repair record, the success rate of the larger LLM was \FN{down.q4.weaker_checks.shown.right-patch.own_first_minus_record_first_per_100} percentage points lower when its memory-free attempt came first.
For records of other functions, the difference between the orders was not significant under this verifier.
An incorrect-patch record did not significantly raise the false acceptance rate of the verifier of one test, although this had been predicted.

\begin{table}[htbp]
\centering
\caption{Success rate with the memory-free attempt first minus that with the record first, under verifiers of different strength (percentage points).}
\label{tab:weak}
\begin{tabular}{@{}l r@{\hspace{4pt}}l r@{\hspace{4pt}}l r@{\hspace{4pt}}l r@{\hspace{4pt}}l@{}}
\toprule
 & \multicolumn{4}{c}{\hd{Incorrect-patch record}} & \multicolumn{4}{c}{\hd{Repair record}} \\
\cmidrule(lr){2-5}\cmidrule(l){6-9}
\hd{Verifier} & \multicolumn{2}{c}{Qwen3.5-4B} & \multicolumn{2}{c}{Qwen2.5-1.5B} & \multicolumn{2}{c}{Qwen3.5-4B} & \multicolumn{2}{c}{Qwen2.5-1.5B} \\
\midrule
One visible test & \FNv{q4.weaker_checks.shown.wrong-same.own_first_minus_record_first_per_100} & \intv{\FN{q4.weaker_checks.shown.wrong-same.own_first_minus_record_first_per_100}} & \focus{\FNv{q1.weaker_checks.shown.wrong-same.own_first_minus_record_first_per_100}} & \intv{\FN{q1.weaker_checks.shown.wrong-same.own_first_minus_record_first_per_100}} & \focus{\FNv{q4.weaker_checks.shown.right-patch.own_first_minus_record_first_per_100}} & \intv{\FN{q4.weaker_checks.shown.right-patch.own_first_minus_record_first_per_100}} & \FNv{q1.weaker_checks.shown.right-patch.own_first_minus_record_first_per_100} & \intv{\FN{q1.weaker_checks.shown.right-patch.own_first_minus_record_first_per_100}} \\
Half of the visible tests & \FNv{q4.weaker_checks.half.wrong-same.own_first_minus_record_first_per_100} & \intv{\FN{q4.weaker_checks.half.wrong-same.own_first_minus_record_first_per_100}} & \FNv{q1.weaker_checks.half.wrong-same.own_first_minus_record_first_per_100} & \intv{\FN{q1.weaker_checks.half.wrong-same.own_first_minus_record_first_per_100}} & \FNv{q4.weaker_checks.half.right-patch.own_first_minus_record_first_per_100} & \intv{\FN{q4.weaker_checks.half.right-patch.own_first_minus_record_first_per_100}} & \FNv{q1.weaker_checks.half.right-patch.own_first_minus_record_first_per_100} & \intv{\FN{q1.weaker_checks.half.right-patch.own_first_minus_record_first_per_100}} \\
All visible tests & \FNv{q4.weaker_checks.all.wrong-same.own_first_minus_record_first_per_100} & \intv{\FN{q4.weaker_checks.all.wrong-same.own_first_minus_record_first_per_100}} & \FNv{q1.weaker_checks.all.wrong-same.own_first_minus_record_first_per_100} & \intv{\FN{q1.weaker_checks.all.wrong-same.own_first_minus_record_first_per_100}} & \FNv{q4.weaker_checks.all.right-patch.own_first_minus_record_first_per_100} & \intv{\FN{q4.weaker_checks.all.right-patch.own_first_minus_record_first_per_100}} & \FNv{q1.weaker_checks.all.right-patch.own_first_minus_record_first_per_100} & \intv{\FN{q1.weaker_checks.all.right-patch.own_first_minus_record_first_per_100}} \\
\bottomrule
\end{tabular}
\begin{tablenotes}
\item Bold: the interval excludes zero.
\end{tablenotes}
\end{table}

An overfitting-patch record exists for \FNv{q4.misleading_record.tasks} functions.
When the larger LLM read it first, \FNv{q4.misleading_record.first_drafts.with_record.false_pass} of \FNv{q4.misleading_record.first_drafts.with_record.wrong} incorrect attempts were accepted, compared with \FNv{q4.misleading_record.first_drafts.alone.false_pass} of \FNv{q4.misleading_record.first_drafts.alone.wrong} without a record.
The success rate fell by \FN{down.q4.misleading_record.first_without_check_per_100} percentage points without the verifier, and with the verifier the decrease was not significant (\FN{q4.misleading_record.first_with_check_per_100}).
When the same record was read in the last place, no solved function was lost.
On the \FNv{q4.misleading_record.extra_drafts.failed_tasks} failed functions with such a record, however, \FNv{pct.q4.misleading_record.extra_drafts.with_record.false_pass}\% of the last attempts were falsely accepted, compared with \FNv{pct.q4.misleading_record.extra_drafts.own_fresh.false_pass}\% of the retries.
This raised the proportion of falsely accepted solutions by \FN{up.q4.misleading_record.false_pass_minus_own_fresh_per_100} percentage points over all \FNv{q4.misleading_record.tasks} functions, and the loss under the account is given in Section~\ref{subsec:res-accounts}.

\subsection{Gain in the last place}\label{subsec:res-last}\label{subsec:res-confirm}

By P2, the gain of a last attempt is measured relative to the memory-free plan, that is, to stopping after the retry.
The comparison with a second retry is stricter, because both sides then make the same number of attempts.
Both were measured on the failed functions of each LLM (Table~\ref{tab:last}).
These are \FNv{q4.last_place.failed_functions} functions of the function study for the larger LLM, and \FNv{c4.failed_starts} and \FNv{c1.failed_starts} functions of the confirmatory experiment for the larger and the smaller one.
In the confirmatory experiment, the net reward with a repair record was \FNv{times.c4.beside.right.loss1_price02.order|c4.beside.right.loss1_price02.retry} and \FNv{times.c1.beside.right.loss1_price02.order|c1.beside.right.loss1_price02.retry} times that of the memory-free plan for the larger and the smaller LLM.

Three comparisons of this experiment were prespecified, and two of them were significant.
For the larger LLM, a last attempt with a repair record had a net gain of \FN{up.confirm.named.F1} solved functions per failed function over a second retry, where the record contained the repair of the present fault with renamed identifiers.
For the smaller LLM, a diagnosis record, which states only the type and the line of the present fault, had no significant net gain over a second retry (\FN{confirm.named.F3}).
For the smaller LLM, an incorrect-patch record in the last place was \emph{non-inferior} to stopping after the retry at a margin of 0.05 solved functions per failed function (\FN{confirm.named.F2}).
The visible tests reject the patch of this record on \FNv{confirm.named.F2.wrong_repairs_rejected} of the \FNv{confirm.named.F2.failed_starts} functions.
The net reward with this record was \FN{down.confirm.named.F2.then.0} lower than that of a second retry.
With an overfitting-patch record, the net loss relative to stopping was not significant (\FN{confirm.named.F2.then.1}), but it was significant on the \FNv{confirm.named.F2.then.2.failed_starts} functions whose record does not also contain the repair (\FN{confirm.named.F2.then.2}).

\begin{table}[htbp]
\centering
\caption{Net gain of the last attempt over three alternatives (solved functions per failed function).}
\label{tab:last}\label{tab:confirm}\label{tab:confirm-order}
\setlength{\tabcolsep}{8pt}
\begin{tabular}{@{}l r@{\hspace{4pt}}l r@{\hspace{4pt}}l r@{\hspace{4pt}}l@{}}
\toprule
 & \multicolumn{2}{c}{\hd{HumanEvalFix}} & \multicolumn{4}{c}{\hd{MBPP+}} \\
\cmidrule(lr){2-3}\cmidrule(l){4-7}
\hd{Record} & \multicolumn{2}{c}{Qwen3.5-4B} & \multicolumn{2}{c}{Qwen3.5-4B} & \multicolumn{2}{c}{Qwen2.5-1.5B} \\
\midrule
\multicolumn{7}{@{}l}{\itshape Over a second retry} \\
Repair & \focus{\FNv{q4.last_place.loss1_price02.right-renamed-clean.minus_two_retries}} & \intv{\FN{q4.last_place.loss1_price02.right-renamed-clean.minus_two_retries}} & \focus{\FNv{c4.beside.right.loss1_price02.minus_second_retry}} & \intv{\FN{c4.beside.right.loss1_price02.minus_second_retry}}$^\dagger$ & \focus{\FNv{c1.beside.right.loss1_price02.minus_second_retry}} & \intv{\FN{c1.beside.right.loss1_price02.minus_second_retry}} \\
Diagnosis & \focus{\FNv{words.after_retry.in_words.minus_second_retry}} & \intv{\FN{words.after_retry.in_words.minus_second_retry}}$^{\mathrm{a}}$ & \focus{\FNv{c4.beside.words.loss1_price02.minus_second_retry}} & \intv{\FN{c4.beside.words.loss1_price02.minus_second_retry}} & \FNv{c1.beside.words.loss1_price02.minus_second_retry} & \intv{\FN{c1.beside.words.loss1_price02.minus_second_retry}}$^\dagger$ \\
Symptom only & -- &  & \FNv{c4.beside.open.loss1_price02.minus_second_retry} & \intv{\FN{c4.beside.open.loss1_price02.minus_second_retry}} & \FNv{c1.beside.open.loss1_price02.minus_second_retry} & \intv{\FN{c1.beside.open.loss1_price02.minus_second_retry}} \\
Incorrect patch & \FNv{q4.last_place.loss1_price02.wrong-renamed-clean.minus_two_retries} & \intv{\FN{q4.last_place.loss1_price02.wrong-renamed-clean.minus_two_retries}} & \FNv{c4.beside.wrong.loss1_price02.minus_second_retry} & \intv{\FN{c4.beside.wrong.loss1_price02.minus_second_retry}} & \focus{\FNv{c1.beside.wrong.loss1_price02.minus_second_retry}} & \intv{\FN{c1.beside.wrong.loss1_price02.minus_second_retry}} \\
Of another function & \FNv{words.after_retry.wrong_most_similar.minus_second_retry} & \intv{\FN{words.after_retry.wrong_most_similar.minus_second_retry}}$^{\mathrm{a}}$ & \FNv{cn4.minus_second_retry} & \intv{\FN{cn4.minus_second_retry}} & \FNv{cn1.minus_second_retry} & \intv{\FN{cn1.minus_second_retry}} \\
Overfitting patch & \FNv{q4.last_place.loss1_price02.deceiving.minus_two_retries} & \intv{\FN{q4.last_place.loss1_price02.deceiving.minus_two_retries}} & \FNv{c4.beside.deceiving.loss1_price02.minus_second_retry} & \intv{\FN{c4.beside.deceiving.loss1_price02.minus_second_retry}} & \focus{\FNv{c1.beside.deceiving.loss1_price02.minus_second_retry}} & \intv{\FN{c1.beside.deceiving.loss1_price02.minus_second_retry}} \\
\addlinespace[3pt]
\multicolumn{7}{@{}l}{\itshape Over stopping after the retry} \\
Repair & \FNv{q4.last_place.loss1_price02.right-renamed-clean.minus_retry} & \intv{\FN{q4.last_place.loss1_price02.right-renamed-clean.minus_retry}} & \FNv{c4.beside.right.loss1_price02.minus_stop} & \intv{\FN{c4.beside.right.loss1_price02.minus_stop}} & \FNv{c1.beside.right.loss1_price02.minus_stop} & \intv{\FN{c1.beside.right.loss1_price02.minus_stop}} \\
Diagnosis & \FNv{words.after_retry.in_words.minus_one_retry} & \intv{\FN{words.after_retry.in_words.minus_one_retry}}$^{\mathrm{a}}$ & \FNv{c4.beside.words.loss1_price02.minus_stop} & \intv{\FN{c4.beside.words.loss1_price02.minus_stop}} & \FNv{c1.beside.words.loss1_price02.minus_stop} & \intv{\FN{c1.beside.words.loss1_price02.minus_stop}} \\
Symptom only & -- &  & \FNv{c4.beside.open.loss1_price02.minus_stop} & \intv{\FN{c4.beside.open.loss1_price02.minus_stop}} & \FNv{c1.beside.open.loss1_price02.minus_stop} & \intv{\FN{c1.beside.open.loss1_price02.minus_stop}} \\
Incorrect patch & \FNv{q4.last_place.loss1_price02.wrong-renamed-clean.minus_retry} & \intv{\FN{q4.last_place.loss1_price02.wrong-renamed-clean.minus_retry}} & \FNv{c4.beside.wrong.loss1_price02.minus_stop} & \intv{\FN{c4.beside.wrong.loss1_price02.minus_stop}} & \FNv{c1.beside.wrong.loss1_price02.minus_stop} & \intv{\FN{c1.beside.wrong.loss1_price02.minus_stop}}$^\dagger$ \\
Of another function & \FNv{words.after_retry.wrong_most_similar.minus_one_retry} & \intv{\FN{words.after_retry.wrong_most_similar.minus_one_retry}}$^{\mathrm{a}}$ & \FNv{cn4.minus_stop} & \intv{\FN{cn4.minus_stop}} & \FNv{cn1.minus_stop} & \intv{\FN{cn1.minus_stop}} \\
Overfitting patch & \FNv{q4.last_place.loss1_price02.deceiving.minus_retry} & \intv{\FN{q4.last_place.loss1_price02.deceiving.minus_retry}} & \FNv{c4.beside.deceiving.loss1_price02.minus_stop} & \intv{\FN{c4.beside.deceiving.loss1_price02.minus_stop}} & \FNv{c1.beside.deceiving.loss1_price02.minus_stop} & \intv{\FN{c1.beside.deceiving.loss1_price02.minus_stop}} \\
\addlinespace[3pt]
\multicolumn{7}{@{}l}{\itshape Over the record-first order with the same record} \\
Repair & \FNv{q4.last_place.loss1_price02.right-renamed-clean.minus_record_first} & \intv{\FN{q4.last_place.loss1_price02.right-renamed-clean.minus_record_first}} & \FNv{c4.beside.right.loss1_price02.minus_record_first} & \intv{\FN{c4.beside.right.loss1_price02.minus_record_first}} & \FNv{c1.beside.right.loss1_price02.minus_record_first} & \intv{\FN{c1.beside.right.loss1_price02.minus_record_first}} \\
Diagnosis & -- &  & \FNv{c4.beside.words.loss1_price02.minus_record_first} & \intv{\FN{c4.beside.words.loss1_price02.minus_record_first}} & \FNv{c1.beside.words.loss1_price02.minus_record_first} & \intv{\FN{c1.beside.words.loss1_price02.minus_record_first}} \\
Symptom only & -- &  & \FNv{c4.beside.open.loss1_price02.minus_record_first} & \intv{\FN{c4.beside.open.loss1_price02.minus_record_first}} & \FNv{c1.beside.open.loss1_price02.minus_record_first} & \intv{\FN{c1.beside.open.loss1_price02.minus_record_first}} \\
Incorrect patch & \FNv{q4.last_place.loss1_price02.wrong-renamed-clean.minus_record_first} & \intv{\FN{q4.last_place.loss1_price02.wrong-renamed-clean.minus_record_first}} & \FNv{c4.beside.wrong.loss1_price02.minus_record_first} & \intv{\FN{c4.beside.wrong.loss1_price02.minus_record_first}} & \FNv{c1.beside.wrong.loss1_price02.minus_record_first} & \intv{\FN{c1.beside.wrong.loss1_price02.minus_record_first}} \\
Overfitting patch & \FNv{q4.last_place.loss1_price02.deceiving.minus_record_first} & \intv{\FN{q4.last_place.loss1_price02.deceiving.minus_record_first}} & \FNv{c4.beside.deceiving.loss1_price02.minus_record_first} & \intv{\FN{c4.beside.deceiving.loss1_price02.minus_record_first}} & \FNv{c1.beside.deceiving.loss1_price02.minus_record_first} & \intv{\FN{c1.beside.deceiving.loss1_price02.minus_record_first}} \\
\bottomrule
\end{tabular}
\begin{tablenotes}
\item Bold: the interval of the net gain over a second retry excludes zero. $^\dagger$ Prespecified, the first two tested against 0 and the third for non-inferiority at a margin of 0.05. $^{\mathrm{a}}$ One attempt per function at temperature 0. The rows of the overfitting-patch record are based on the \FNv{q4.last_place.with_a_deceiving_record}, \FNv{c4.beside.deceiving.failed_starts} and \FNv{c1.beside.deceiving.failed_starts} functions that have one. For the net gain of the incorrect-patch record over stopping on MBPP+, the lower confidence limit counts one additional function with the worst possible value.
\end{tablenotes}
\end{table}

In the function study, the retry followed by a repair record reached \FNv{times.q4.last_place.loss1_price02.right-renamed-clean.order|q4.last_place.loss1_price02.right-renamed-clean.two_retries} times the net reward of two retries.
For the larger LLM, the interval of the net gain of a diagnosis record over a second retry lay above zero on both sets of functions.
In the function study, this net gain did not pass Holm's correction for the five kinds of record ($p=\FNv{second.words_test.p_holm_over_five_records}$), and the solutions left the named line unchanged about as often as those of the retries (\FNv{pct.words.repeats_the_named_line.in_words}\% and \FNv{pct.words.repeats_the_named_line.own_retry}\%).
The net gain of the diagnosis record over the plan of a retry and then a memory-free attempt with feedback was not significant either (\FN{words.own_plans.clean_then_beside_at_0.in_words_minus_this}).
For an incorrect-patch record, the difference from a second retry was not significant for the larger LLM.
For a record of another function, this difference was not significant with either LLM.
With an overfitting-patch record, the net reward was \FNv{less.q4.last_place.loss1_price02.deceiving.order|q4.last_place.loss1_price02.deceiving.two_retries}\% below that of two retries in the function study.
This loss was not significant at $L=1$, but it was significant at $L=2$ (\FN{same.with_a_deceiving_record.loss_2.minus_two_retries.deceiving}).
For the smaller LLM in the confirmatory experiment, the interval of this difference lay below zero at $L=1$.

One attempt with a repair record solved \FNv{pct.q4.extra_draft.added_arms.arms.right-renamed-clean.rescued}\%, \FNv{pct.c4.beside.right.rescued}\% and \FNv{pct.c1.beside.right.rescued}\% of the failed functions (Table~\ref{tab:extra}).
This is \FNv{times.q4.extra_draft.added_arms.arms.right-renamed-clean.rescued|q4.extra_draft.arms.fresh.rescued}, \FNv{times.c4.beside.right.rescued|c4.own_retry.rescued} and \FNv{times.c1.beside.right.rescued|c1.own_retry.rescued} times the success rate of a retry.
Of the \FNv{q4.extra_draft.copying.clean_page_rescued_drafts} correct attempts with this record in the function study, \FNv{q4.extra_draft.copying.clean_page_equal_to_the_translated_patch} were equal to the repair in the record.
With feedback, the record solved \FNv{pct.q4.extra_draft.arms.right-renamed.rescued}\% of the failed functions there, compared with \FNv{pct.q4.extra_draft.arms.again.rescued}\% for a memory-free attempt with feedback.
As point estimates, a diagnosis record solved \FNv{more.c4.beside.words.rescued|c4.own_retry.rescued}\% and \FNv{more.c1.beside.words.rescued|c1.own_retry.rescued}\% more functions than a retry in the confirmatory experiment, and an incorrect-patch record \FNv{less.c4.beside.wrong.rescued|c4.own_retry.rescued}\% and \FNv{less.c1.beside.wrong.rescued|c1.own_retry.rescued}\% fewer.
With an overfitting-patch record, about one attempt in three was falsely accepted, and with every other kind of record in Table~\ref{tab:extra} at most \FNv{pct.c1.beside.open.passes_and_is_wrong}\% were.

\begin{table}[htbp]
\centering
\caption{Outcome of one extra attempt after a failure (\% of the attempts, false acc.: falsely accepted).}
\label{tab:extra}
\begin{tabular}{@{}l r r @{\hspace{16pt}} r r @{\hspace{16pt}} r r@{}}
\toprule
 & \multicolumn{2}{c}{\hd{HumanEvalFix, 4B}} & \multicolumn{2}{c}{\hd{MBPP+, 4B}} & \multicolumn{2}{c}{\hd{MBPP+, 1.5B}} \\
\cmidrule(lr){2-3}\cmidrule(lr){4-5}\cmidrule(l){6-7}
\hd{Extra attempt} & Solved & False acc. & Solved & False acc. & Solved & False acc. \\
\midrule
Retry & \FNv{pct.q4.extra_draft.arms.fresh.rescued} & \FNv{pct.q4.extra_draft.arms.fresh.false_pass} & \FNv{pct.c4.own_retry.rescued} & \FNv{pct.c4.own_retry.passes_and_is_wrong} & \FNv{pct.c1.own_retry.rescued} & \FNv{pct.c1.own_retry.passes_and_is_wrong} \\
Repair & \focus{\FNv{pct.q4.extra_draft.added_arms.arms.right-renamed-clean.rescued}} & \FNv{pct.q4.extra_draft.added_arms.arms.right-renamed-clean.false_pass} & \focus{\FNv{pct.c4.beside.right.rescued}} & \FNv{pct.c4.beside.right.passes_and_is_wrong} & \focus{\FNv{pct.c1.beside.right.rescued}} & \FNv{pct.c1.beside.right.passes_and_is_wrong} \\
Diagnosis & \FNv{pct.words.after_retry.in_words.draft_right}$^{\mathrm{a}}$ & \FNv{pct.words.after_retry.in_words.draft_wrong_and_passes} & \FNv{pct.c4.beside.words.rescued} & \FNv{pct.c4.beside.words.passes_and_is_wrong} & \FNv{pct.c1.beside.words.rescued} & \FNv{pct.c1.beside.words.passes_and_is_wrong} \\
Symptom only & -- & -- & \FNv{pct.c4.beside.open.rescued} & \FNv{pct.c4.beside.open.passes_and_is_wrong} & \FNv{pct.c1.beside.open.rescued} & \FNv{pct.c1.beside.open.passes_and_is_wrong} \\
Incorrect patch & \FNv{pct.q4.extra_draft.added_arms.arms.wrong-renamed-clean.rescued} & \FNv{pct.q4.extra_draft.added_arms.arms.wrong-renamed-clean.false_pass} & \FNv{pct.c4.beside.wrong.rescued} & \FNv{pct.c4.beside.wrong.passes_and_is_wrong} & \FNv{pct.c1.beside.wrong.rescued} & \FNv{pct.c1.beside.wrong.passes_and_is_wrong} \\
Overfitting patch$^{\mathrm{b}}$ & \FNv{pct.q4.misleading_record.extra_drafts.with_record.rescued} & \focus{\FNv{pct.q4.misleading_record.extra_drafts.with_record.false_pass}} & \FNv{pct.c4.beside.deceiving.rescued} & \focus{\FNv{pct.c4.beside.deceiving.passes_and_is_wrong}} & \FNv{pct.c1.beside.deceiving.rescued} & \focus{\FNv{pct.c1.beside.deceiving.passes_and_is_wrong}} \\
\bottomrule
\end{tabular}
\begin{tablenotes}
\item $^{\mathrm{a}}$ One attempt per function at temperature 0. $^{\mathrm{b}}$ On the \FNv{q4.last_place.with_a_deceiving_record}, \FNv{c4.beside.deceiving.failed_starts} and \FNv{c1.beside.deceiving.failed_starts} functions with such a record. On the first \FNv{q4.last_place.with_a_deceiving_record}, a retry solved \FNv{pct.q4.misleading_record.extra_drafts.own_fresh.rescued}\%.
\end{tablenotes}
\end{table}

The last-place order was also compared with the record-first order.
At a cost of 0.02, the difference between the two orders was not significant in the function study for any of the three kinds of record compared (lower part of Table~\ref{tab:last}).
At costs of 0.05 and 0.10, the net reward with a repair record was higher in the record-first order, by \FN{down.q4.last_place.loss1_price05.right-renamed-clean.minus_record_first} and \FN{down.q4.last_place.loss1_price10.right-renamed-clean.minus_record_first}.
For the smaller LLM in the confirmatory experiment, the interval of the net gain of the last place over the record-first order lay below zero with both kinds of correct record and above zero with an overfitting-patch record.
Relative to a single attempt with the record, the preceding retry had a significant net gain with an incorrect-patch record (\FN{q4.last_place.loss1_price02.wrong-renamed-clean.minus_record_alone}), but not with a repair record (\FN{q4.last_place.loss1_price02.right-renamed-clean.minus_record_alone}).

\begin{figure}[htbp]
\centering
\includegraphics[width=\linewidth]{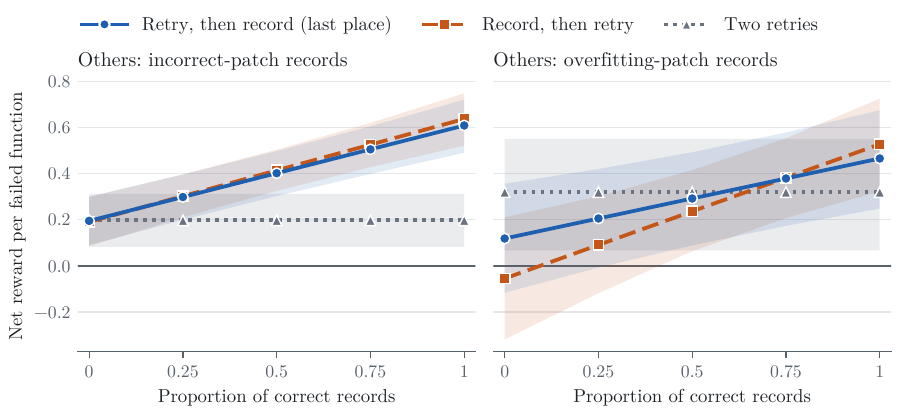}
\caption{Net reward of three orders by the proportion of correct records, with 95\% confidence intervals (CIs).}
\label{fig:last}
\end{figure}

In the function study, the net gain depended on the proportion of correct records (Fig.~\ref{fig:last}).
With incorrect-patch records as the others, the difference from a second retry was not significant when no record was correct, and the net gain grew with the proportion of correct records.
With overfitting-patch records as the others, the break-even proportion of correct records was \FNv{pct.q4.last_place.loss1_price02.deceiving.share_needed}\% relative to stopping after the retry and \FNv{pct.q4.last_place.share_of_right.deceiving.crossing}\% relative to a second retry, as point estimates on \FNv{q4.last_place.with_a_deceiving_record} functions.

The identification of the gain was examined in simulated streams.
In the last place, every correct attempt could be credited.
When the record was read first and the replaced retry was not made, a correct attempt could only be credited with 0, and 27 to 53\% of the gain of the last place was retained in the settings where a record raises the mean reward of an attempt by 0.10 or more or where half of the records contain the repair.
When the replaced retry was also made, as a control attempt, the net reward of this order was higher than that of the last place by at most \FNv{up.fair.rate_05.half_hold_repair.retry_made_minus_last_place.value} solved issues at a false acceptance rate of 5\%, and by at most \FNv{up.fair.rate_12.half_hold_repair.retry_made_minus_last_place.value} at a rate of 12\%, with assessments free of cost.

The main comparisons were repeated with other penalties, costs and hidden tests.
The net gain of the repair record over a second retry was also significant without a penalty for falsely accepted attempts ($L=0$, \FN{up.q4.last_place.loss0_price02.right-renamed-clean.minus_two_retries}).
The net gain of an incorrect-patch record over stopping was not significant at costs of 0.05 and 0.10.
With the hidden tests of a larger test set \cite{liu2023evalplus}, \FNv{larger.programs_that_fail} of \FNv{larger.programs_run} logged solutions that had been assessed as correct failed, and 6 of 238 intervals of the function study changed in whether they exclude zero, none of them at $L=1$ and a cost of 0.02.
On the \FNv{same.with_a_deceiving_record.functions} functions with an overfitting-patch record, the net gain of the repair record over a second retry was not significant (\FN{same.with_a_deceiving_record.loss_1.minus_two_retries.right}), and the net reward with the incorrect-patch record was lower than that of a second retry (\FN{same.with_a_deceiving_record.loss_1.minus_two_retries.ordinary_wrong}).
With the repair record, the success rate on the failed functions was \FNv{up.pct.q4.extra_draft.added_arms.right_clean_minus_after} percentage points higher for an attempt in a clean context than for an attempt with feedback, but this difference was not significant on the \FNv{interim.rest_tasks} functions that were run after the clean context had been chosen.

\subsection{Comparison with learned policies}\label{subsec:res-choice}

By P3, the net gain over the last-place rule is at most the cost of an attempt plus the loss $\delta$ through false acceptances, for any selector that makes only one of the same two attempts.
The largest possible net gain was computed from the logged attempts of the function study with an oracle selector, which knows both outcomes in advance (Table~\ref{tab:choice}).
It was \FNv{up.oracle.clean_page.right-renamed-clean.price02.one_draft_minus_order} solved functions per failed function with repair records and \FNv{up.oracle.clean_page.wrong-renamed-clean.price02.one_draft_minus_order} with incorrect-patch records.
With overfitting-patch records it was \FNv{up.oracle.clean_page.deceiving.price02.one_draft_minus_order}, because incorrect attempts had been falsely accepted.
At a cost of 0.10, the net gain was \FNv{up.oracle.clean_page.right-renamed-clean.price10.one_draft_minus_order} and \FNv{up.oracle.clean_page.wrong-renamed-clean.price10.one_draft_minus_order} with the first two kinds.
No pair of attempts exceeded the bound.

\begin{table}[htbp]
\centering
\caption{Net gain of an oracle selector over the last-place rule (solved functions per failed function).}
\label{tab:choice}
\setlength{\tabcolsep}{10pt}
\begin{tabular}{@{}l r r@{\hspace{4pt}}l r@{\hspace{4pt}}l@{}}
\toprule
 & \multicolumn{3}{c}{\hd{Terms of the bound}} & & \\
\cmidrule(lr){2-4}
\hd{Record} & Cost & \multicolumn{2}{c}{Loss $\delta$} & \multicolumn{2}{c}{\hd{Net gain}} \\
\midrule
Repair & 0.02 & \FNv{oracle.clean_page.right-renamed-clean.price02.errors_of_the_check} & \intv{\FN{oracle.clean_page.right-renamed-clean.price02.errors_of_the_check}} & \focus{\FNv{oracle.clean_page.right-renamed-clean.price02.one_draft_minus_order}} & \intv{\FN{oracle.clean_page.right-renamed-clean.price02.one_draft_minus_order}} \\
Incorrect patch & 0.02 & \FNv{oracle.clean_page.wrong-renamed-clean.price02.errors_of_the_check} & \intv{\FN{oracle.clean_page.wrong-renamed-clean.price02.errors_of_the_check}} & \focus{\FNv{oracle.clean_page.wrong-renamed-clean.price02.one_draft_minus_order}} & \intv{\FN{oracle.clean_page.wrong-renamed-clean.price02.one_draft_minus_order}} \\
Overfitting patch & 0.02 & \FNv{oracle.clean_page.deceiving.price02.errors_of_the_check} & \intv{\FN{oracle.clean_page.deceiving.price02.errors_of_the_check}} & \FNv{oracle.clean_page.deceiving.price02.one_draft_minus_order} & \intv{\FN{oracle.clean_page.deceiving.price02.one_draft_minus_order}} \\
\bottomrule
\end{tabular}
\end{table}

The last-place rule with one account (Section~\ref{subsec:res-accounts}) was then compared with learned policies on the streams of the replay (Table~\ref{tab:choosers-all}).
The learned policies used the outcomes of their own attempts, received every assessment immediately and used no account, except for the learned selector, which had an account with a budget of 5 for each source.
All learned policies with one attempt per issue had a lower net reward than the last-place rule in all ten settings, by \FNv{down.choosers.deceiving.share_100.thompson.minus_order_one_account} to \FNv{down.choosers.ordinary.share_050.first_form.minus_order_one_account} solved issues.
With half of the records correct and incorrect-patch records as the others, Thompson sampling with one attempt per issue had a net reward \FNv{less.choosers.ordinary.share_050.thompson.net|choosers.ordinary.share_050.order_one_account.net}\% below that of the last-place rule, and with up to two attempts \FNv{less.choosers.ordinary.share_050.plan_thompson.net|choosers.ordinary.share_050.order_one_account.net}\% below it.
The last-place rule made \FNv{choosers.deceiving.share_000.order_one_account.drafts.value} to \FNv{choosers.ordinary.share_000.order_one_account.drafts.value} attempts per stream, and the policies with one attempt per issue at most \FNv{replay.settings.starts}.
When the learned selector received the outcomes of both attempts on every issue, its net reward with overfitting-patch records only was higher than that of the rule, by \FNv{up.choosers.deceiving.share_000.first_form_every_draft_teaches.minus_order_one_account}.

Learned policies with up to two attempts had a higher net reward than the rule in up to three settings, all of them on the functions with an overfitting-patch record, by at most \FNv{up.second.shared_belief.deceiving.share_000.value}.
Under a bootstrap over the functions, the two policies of this kind that use Thompson sampling had no significant net gain over the rule.
The net gain of the rule over both was significant when one quarter or one half of the records were correct and the others were incorrect-patch records.
With overfitting-patch records only, the maximum net loss relative to one retry per issue was more than 18 solved issues for the learned policies with up to two attempts and \FNv{down.wide.deceiving.share_000.one_account.lowest} for the last-place rule.
The best fixed plan in hindsight had a higher net reward than the rule in every setting, by \FNv{up.choosers.ordinary.share_000.best_plan.minus_order_one_account} to \FNv{up.choosers.deceiving.share_000.best_plan.minus_order_one_account}.
As point estimates, this plan read the record before the retry in five settings, made two retries in four and had the order of the last-place rule in one.
The net reward of an order that was computed from the success rates of single attempts did not stay within two solved functions per 100 functions of that of the best fixed order, although this had been predicted.

\begin{table}[htbp]
\centering
\caption{Last-place rule and learned policies by the proportion of correct records (solved issues per stream).}
\label{tab:choosers-all}
\footnotesize
\setlength{\tabcolsep}{3.1pt}
\begin{tabular}{l r r r r r r r r r r}
\toprule
 & \multicolumn{5}{c}{\hd{Others: incorrect patch}} & \multicolumn{5}{c}{\hd{Others: overfitting patch}} \\
\cmidrule(lr){2-6}\cmidrule(l){7-11}
\hd{Proportion correct} & 0 & 1/4 & 1/2 & 3/4 & 1 & 0 & 1/4 & 1/2 & 3/4 & 1 \\
\midrule
\rowcolor{tabblue}\hd{Last-place rule}, net reward & \focus{\FNv{choosers.ordinary.share_000.order_one_account.net}} & \focus{\FNv{choosers.ordinary.share_025.order_one_account.net}} & \focus{\FNv{choosers.ordinary.share_050.order_one_account.net}} & \focus{\FNv{choosers.ordinary.share_075.order_one_account.net}} & \focus{\FNv{choosers.ordinary.share_100.order_one_account.net}} & \FNv{choosers.deceiving.share_000.order_one_account.net} & \FNv{choosers.deceiving.share_025.order_one_account.net} & \focus{\FNv{choosers.deceiving.share_050.order_one_account.net}} & \focus{\FNv{choosers.deceiving.share_075.order_one_account.net}} & \FNv{choosers.deceiving.share_100.order_one_account.net} \\
\addlinespace[3pt]
\multicolumn{11}{l}{\itshape One attempt per issue, net gain over the rule} \\
Thompson sampling & \FNv{choosers.ordinary.share_000.thompson.minus_order_one_account} & \FNv{choosers.ordinary.share_025.thompson.minus_order_one_account} & \FNv{choosers.ordinary.share_050.thompson.minus_order_one_account} & \FNv{choosers.ordinary.share_075.thompson.minus_order_one_account} & \FNv{choosers.ordinary.share_100.thompson.minus_order_one_account} & \FNv{choosers.deceiving.share_000.thompson.minus_order_one_account} & \FNv{choosers.deceiving.share_025.thompson.minus_order_one_account} & \FNv{choosers.deceiving.share_050.thompson.minus_order_one_account} & \FNv{choosers.deceiving.share_075.thompson.minus_order_one_account} & \FNv{choosers.deceiving.share_100.thompson.minus_order_one_account} \\
Upper confidence bound & \FNv{choosers.ordinary.share_000.ucb1.minus_order_one_account} & \FNv{choosers.ordinary.share_025.ucb1.minus_order_one_account} & \FNv{choosers.ordinary.share_050.ucb1.minus_order_one_account} & \FNv{choosers.ordinary.share_075.ucb1.minus_order_one_account} & \FNv{choosers.ordinary.share_100.ucb1.minus_order_one_account} & \FNv{choosers.deceiving.share_000.ucb1.minus_order_one_account} & \FNv{choosers.deceiving.share_025.ucb1.minus_order_one_account} & \FNv{choosers.deceiving.share_050.ucb1.minus_order_one_account} & \FNv{choosers.deceiving.share_075.ucb1.minus_order_one_account} & \FNv{choosers.deceiving.share_100.ucb1.minus_order_one_account} \\
Explore-first & \FNv{choosers.ordinary.share_000.explore_10.minus_order_one_account} & \FNv{choosers.ordinary.share_025.explore_10.minus_order_one_account} & \FNv{choosers.ordinary.share_050.explore_10.minus_order_one_account} & \FNv{choosers.ordinary.share_075.explore_10.minus_order_one_account} & \FNv{choosers.ordinary.share_100.explore_10.minus_order_one_account} & \FNv{choosers.deceiving.share_000.explore_10.minus_order_one_account} & \FNv{choosers.deceiving.share_025.explore_10.minus_order_one_account} & \FNv{choosers.deceiving.share_050.explore_10.minus_order_one_account} & \FNv{choosers.deceiving.share_075.explore_10.minus_order_one_account} & \FNv{choosers.deceiving.share_100.explore_10.minus_order_one_account} \\
$\varepsilon$-greedy & \FNv{choosers.ordinary.share_000.epsilon_greedy.minus_order_one_account} & \FNv{choosers.ordinary.share_025.epsilon_greedy.minus_order_one_account} & \FNv{choosers.ordinary.share_050.epsilon_greedy.minus_order_one_account} & \FNv{choosers.ordinary.share_075.epsilon_greedy.minus_order_one_account} & \FNv{choosers.ordinary.share_100.epsilon_greedy.minus_order_one_account} & \FNv{choosers.deceiving.share_000.epsilon_greedy.minus_order_one_account} & \FNv{choosers.deceiving.share_025.epsilon_greedy.minus_order_one_account} & \FNv{choosers.deceiving.share_050.epsilon_greedy.minus_order_one_account} & \FNv{choosers.deceiving.share_075.epsilon_greedy.minus_order_one_account} & \FNv{choosers.deceiving.share_100.epsilon_greedy.minus_order_one_account} \\
Learned selector & \FNv{choosers.ordinary.share_000.first_form.minus_order_one_account} & \FNv{choosers.ordinary.share_025.first_form.minus_order_one_account} & \FNv{choosers.ordinary.share_050.first_form.minus_order_one_account} & \FNv{choosers.ordinary.share_075.first_form.minus_order_one_account} & \FNv{choosers.ordinary.share_100.first_form.minus_order_one_account} & \FNv{choosers.deceiving.share_000.first_form.minus_order_one_account} & \FNv{choosers.deceiving.share_025.first_form.minus_order_one_account} & \FNv{choosers.deceiving.share_050.first_form.minus_order_one_account} & \FNv{choosers.deceiving.share_075.first_form.minus_order_one_account} & \FNv{choosers.deceiving.share_100.first_form.minus_order_one_account} \\
Best fixed attempt & \FNv{choosers.ordinary.share_000.best_single_arm.minus_order_one_account} & \FNv{choosers.ordinary.share_025.best_single_arm.minus_order_one_account} & \FNv{choosers.ordinary.share_050.best_single_arm.minus_order_one_account} & \FNv{choosers.ordinary.share_075.best_single_arm.minus_order_one_account} & \FNv{choosers.ordinary.share_100.best_single_arm.minus_order_one_account} & \FNv{choosers.deceiving.share_000.best_single_arm.minus_order_one_account} & \FNv{choosers.deceiving.share_025.best_single_arm.minus_order_one_account} & \FNv{choosers.deceiving.share_050.best_single_arm.minus_order_one_account} & \FNv{choosers.deceiving.share_075.best_single_arm.minus_order_one_account} & \FNv{choosers.deceiving.share_100.best_single_arm.minus_order_one_account} \\
\addlinespace[3pt]
\multicolumn{11}{l}{\itshape Up to two attempts per issue, net gain over the rule} \\
Thompson sampling & \FNv{choosers.ordinary.share_000.plan_thompson.minus_order_one_account} & \FNv{choosers.ordinary.share_025.plan_thompson.minus_order_one_account} & \FNv{choosers.ordinary.share_050.plan_thompson.minus_order_one_account} & \FNv{choosers.ordinary.share_075.plan_thompson.minus_order_one_account} & \FNv{choosers.ordinary.share_100.plan_thompson.minus_order_one_account} & \FNv{choosers.deceiving.share_000.plan_thompson.minus_order_one_account} & \FNv{choosers.deceiving.share_025.plan_thompson.minus_order_one_account} & \FNv{choosers.deceiving.share_050.plan_thompson.minus_order_one_account} & \FNv{choosers.deceiving.share_075.plan_thompson.minus_order_one_account} & \FNv{choosers.deceiving.share_100.plan_thompson.minus_order_one_account} \\
Upper confidence bound & \FNv{choosers.ordinary.share_000.plan_ucb1.minus_order_one_account} & \FNv{choosers.ordinary.share_025.plan_ucb1.minus_order_one_account} & \FNv{choosers.ordinary.share_050.plan_ucb1.minus_order_one_account} & \FNv{choosers.ordinary.share_075.plan_ucb1.minus_order_one_account} & \FNv{choosers.ordinary.share_100.plan_ucb1.minus_order_one_account} & \FNv{choosers.deceiving.share_000.plan_ucb1.minus_order_one_account} & \FNv{choosers.deceiving.share_025.plan_ucb1.minus_order_one_account} & \FNv{choosers.deceiving.share_050.plan_ucb1.minus_order_one_account} & \FNv{choosers.deceiving.share_075.plan_ucb1.minus_order_one_account} & \FNv{choosers.deceiving.share_100.plan_ucb1.minus_order_one_account} \\
Explore-first & \FNv{choosers.ordinary.share_000.plan_explore_10.minus_order_one_account} & \FNv{choosers.ordinary.share_025.plan_explore_10.minus_order_one_account} & \FNv{choosers.ordinary.share_050.plan_explore_10.minus_order_one_account} & \FNv{choosers.ordinary.share_075.plan_explore_10.minus_order_one_account} & \FNv{choosers.ordinary.share_100.plan_explore_10.minus_order_one_account} & \FNv{choosers.deceiving.share_000.plan_explore_10.minus_order_one_account} & \FNv{choosers.deceiving.share_025.plan_explore_10.minus_order_one_account} & \FNv{choosers.deceiving.share_050.plan_explore_10.minus_order_one_account} & \FNv{choosers.deceiving.share_075.plan_explore_10.minus_order_one_account} & \FNv{choosers.deceiving.share_100.plan_explore_10.minus_order_one_account} \\
Thompson, shared posteriors & \FNv{second.shared_belief.ordinary.share_000.value} & \FNv{second.shared_belief.ordinary.share_025.value} & \FNv{second.shared_belief.ordinary.share_050.value} & \FNv{second.shared_belief.ordinary.share_075.value} & \FNv{second.shared_belief.ordinary.share_100.value} & \focus{\FNv{second.shared_belief.deceiving.share_000.value}} & \focus{\FNv{second.shared_belief.deceiving.share_025.value}} & \FNv{second.shared_belief.deceiving.share_050.value} & \FNv{second.shared_belief.deceiving.share_075.value} & \focus{\FNv{second.shared_belief.deceiving.share_100.value}} \\
Best fixed plan & \FNv{choosers.ordinary.share_000.best_plan.minus_order_one_account} & \FNv{choosers.ordinary.share_025.best_plan.minus_order_one_account} & \FNv{choosers.ordinary.share_050.best_plan.minus_order_one_account} & \FNv{choosers.ordinary.share_075.best_plan.minus_order_one_account} & \FNv{choosers.ordinary.share_100.best_plan.minus_order_one_account} & \FNv{choosers.deceiving.share_000.best_plan.minus_order_one_account} & \FNv{choosers.deceiving.share_025.best_plan.minus_order_one_account} & \FNv{choosers.deceiving.share_050.best_plan.minus_order_one_account} & \FNv{choosers.deceiving.share_075.best_plan.minus_order_one_account} & \FNv{choosers.deceiving.share_100.best_plan.minus_order_one_account} \\
\bottomrule
\end{tabular}
\begin{tablenotes}
\item Bold: best policy for each proportion, apart from the best fixed attempt and plan, which are chosen in hindsight. The policy with shared posteriors was run on 4,000 streams and the others on 400.
\end{tablenotes}
\end{table}

Thompson sampling was also used inside the last place, where it chose among the record, a second retry and no attempt under one account with a budget of 5.
Its net gain over the rule was positive in three settings with overfitting-patch records, by up to \FN{up.passing.deceiving.share_000.learner_of_the_last_draft.minus_present_order}, and it was not significant in any of them.
In the other seven settings its net reward was lower than that of the rule, by up to \FNv{down.passing.deceiving.share_100.learner_of_the_last_draft.minus_present_order}, and this difference was significant in five of them.

\subsection{Net loss under the accounts}\label{subsec:res-accounts}

By P4, the net loss stays within the budget when the assessments that arrive are correct and cost and harm stay within their limits.
The effect of the accounts was measured in a replay of the logged attempts.
With one account, the retry after every failure belongs to the baseline procedure, and only the attempts with records are charged to an account.
With two accounts, the baseline procedure stops after the first attempt, and the retry has an account too.
Assessments were correct, immediate and free of cost unless stated otherwise.

\begin{figure}[htbp]
\centering
\includegraphics[width=\linewidth]{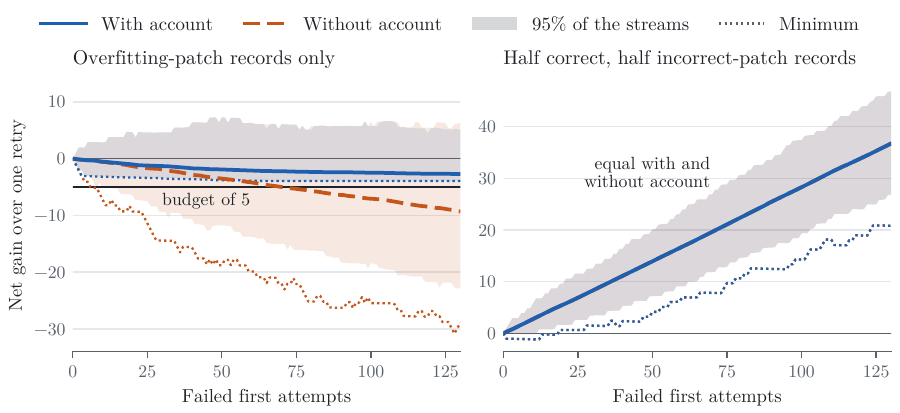}
\caption{Net gain over one retry per issue with and without the account of the records (means and central 95\% of \FNv{replay.settings.streams} streams).}
\label{fig:accounts}
\end{figure}

With overfitting-patch records only, the lowest cumulative net gain of any stream over one retry per issue was \FNv{wide.deceiving.share_000.one_account.lowest} solved issues with the account and \FNv{replay.deceiving.share_000.lowest_no_account} without it (Fig.~\ref{fig:accounts}).
The maximum net loss was thus \FNv{less.neg.wide.deceiving.share_000.one_account.lowest|neg.replay.deceiving.share_000.lowest_no_account}\% smaller and within the budget of 5.
Without an account, the lowest cumulative net gain of the record-first order was \FNv{choosers.deceiving.share_000.fixed_record_then_retry.lowest_against_one_retry}.
Relative to stopping, the mean net gain was \FNv{more.replay.retry_always.deceiving.share_000.program|replay.deceiving.share_000.retry_record_no_account}\% higher with the account than without it (\FNv{replay.retry_always.deceiving.share_000.program} compared with \FNv{replay.deceiving.share_000.retry_record_no_account}).
One retry per issue without any record reached \FNv{wide.deceiving.share_000.one_retry}, so both were below it.
In the other nine settings the account did not raise this mean, and it reduced it by at most \FNv{less.replay.retry_always.deceiving.share_050.program|replay.deceiving.share_050.retry_record_no_account}\%.
With half of the records correct and incorrect-patch records as the others, the means with and without the account were equal (\FNv{replay.retry_always.ordinary.share_050.program}).

The rule was also compared with one and with two retries per issue (Table~\ref{tab:accounts}).
With incorrect-patch records as the others, its net reward was higher than that of two retries at one quarter of correct records and above in the function study, and with half of the records correct it was \FNv{times.replay.retry_always.ordinary.share_050.program|replay.ordinary.share_050.two_retries_no_account} times as high.
On the functions of the confirmatory experiment, this net gain was significant at one quarter of correct records and above for the larger LLM and at one half and above for the smaller one.
With incorrect-patch records only, the net reward of the rule was significantly lower than that of two retries for the smaller LLM in this experiment.
With overfitting-patch records as the others, the rule had a lower net reward than two retries in the function study while at most half of the records were correct.
With overfitting-patch records only, its net reward was \FNv{less.replay.retry_always.deceiving.share_000.program|replay.deceiving.share_000.two_retries_no_account}\% lower.
The interval of this net loss contains zero in Table~\ref{tab:accounts}, and it excludes zero when the expectation over all possible streams is used (\FN{second.one_account_without_stream_luck.deceiving.share_000.minus_two_retries}).
In the confirmatory experiment, this net loss was significant for the smaller LLM (\FN{cp1.deceiving.share_000.one_account.present_order.minus_two_retries}).
On the functions of the confirmatory experiment, the interval of the net gain over one retry per issue lay above zero for both LLMs at every proportion of correct records with incorrect-patch records as the others, and at one half and above with overfitting-patch records as the others.
The lowest cumulative net gain over one retry per issue was \FNv{cp1.deceiving.share_000.one_account.present_order.lowest} there.
In the function study with diagnosis records as the correct ones and incorrect-patch records as the others, the net gain over one retry was significant at every proportion, and the net gain over two retries at three quarters and above (\FN{inwords.share_075.one_account.present_order.minus_two_retries}).

\begin{table}[htbp]
\centering
\caption{Net gain of the last-place rule with one account over one and two retries (solved issues per stream).}
\label{tab:accounts}\label{tab:replay}\label{tab:accounts-all}\label{tab:confirm-replay}
\setlength{\tabcolsep}{2.7pt}
\begin{tabular}{@{}l r@{\hspace{4pt}}l r@{\hspace{4pt}}l r@{\hspace{4pt}}l r@{\hspace{4pt}}l r r@{}}
\toprule
\hd{Proportion} & \multicolumn{2}{c}{\hd{One retry}} & \multicolumn{6}{c}{\hd{Two retries}} & \multicolumn{2}{c}{\hd{Min. net gain}} \\
\cmidrule(lr){2-3}\cmidrule(lr){4-9}\cmidrule(l){10-11}
\hd{of correct} & \multicolumn{2}{c}{HumanEvalFix} & \multicolumn{2}{c}{HumanEvalFix} & \multicolumn{2}{c}{MBPP+} & \multicolumn{2}{c}{MBPP+} & no & with \\
\hd{records} & \multicolumn{2}{c}{4B} & \multicolumn{2}{c}{4B} & \multicolumn{2}{c}{4B} & \multicolumn{2}{c}{1.5B} & account & account \\
\midrule
\multicolumn{11}{@{}l}{\itshape Others: incorrect patch} \\
0 & \FNv{wide.ordinary.share_000.one_account.minus_one_retry} & \intv{\FN{wide.ordinary.share_000.one_account.minus_one_retry}} & \FNv{wide.ordinary.share_000.one_account.minus_two_retries} & \intv{\FN{wide.ordinary.share_000.one_account.minus_two_retries}} & \FNv{cp4.ordinary.share_000.one_account.present_order.minus_two_retries} & \intv{\FN{cp4.ordinary.share_000.one_account.present_order.minus_two_retries}} & \FNv{cp1.ordinary.share_000.one_account.present_order.minus_two_retries} & \intv{\FN{cp1.ordinary.share_000.one_account.present_order.minus_two_retries}} & \FNv{replay.ordinary.share_000.lowest_no_account} & \FNv{wide.ordinary.share_000.one_account.lowest} \\
1/4 & \FNv{wide.ordinary.share_025.one_account.minus_one_retry} & \intv{\FN{wide.ordinary.share_025.one_account.minus_one_retry}} & \FNv{wide.ordinary.share_025.one_account.minus_two_retries} & \intv{\FN{wide.ordinary.share_025.one_account.minus_two_retries}} & \FNv{cp4.ordinary.share_025.one_account.present_order.minus_two_retries} & \intv{\FN{cp4.ordinary.share_025.one_account.present_order.minus_two_retries}} & \FNv{cp1.ordinary.share_025.one_account.present_order.minus_two_retries} & \intv{\FN{cp1.ordinary.share_025.one_account.present_order.minus_two_retries}} & \FNv{replay.ordinary.share_025.lowest_no_account} & \FNv{wide.ordinary.share_025.one_account.lowest} \\
1/2 & \FNv{wide.ordinary.share_050.one_account.minus_one_retry} & \intv{\FN{wide.ordinary.share_050.one_account.minus_one_retry}} & \FNv{wide.ordinary.share_050.one_account.minus_two_retries} & \intv{\FN{wide.ordinary.share_050.one_account.minus_two_retries}} & \FNv{cp4.ordinary.share_050.one_account.present_order.minus_two_retries} & \intv{\FN{cp4.ordinary.share_050.one_account.present_order.minus_two_retries}} & \FNv{cp1.ordinary.share_050.one_account.present_order.minus_two_retries} & \intv{\FN{cp1.ordinary.share_050.one_account.present_order.minus_two_retries}} & \FNv{replay.ordinary.share_050.lowest_no_account} & \FNv{wide.ordinary.share_050.one_account.lowest} \\
3/4 & \FNv{wide.ordinary.share_075.one_account.minus_one_retry} & \intv{\FN{wide.ordinary.share_075.one_account.minus_one_retry}} & \FNv{wide.ordinary.share_075.one_account.minus_two_retries} & \intv{\FN{wide.ordinary.share_075.one_account.minus_two_retries}} & \FNv{cp4.ordinary.share_075.one_account.present_order.minus_two_retries} & \intv{\FN{cp4.ordinary.share_075.one_account.present_order.minus_two_retries}} & \FNv{cp1.ordinary.share_075.one_account.present_order.minus_two_retries} & \intv{\FN{cp1.ordinary.share_075.one_account.present_order.minus_two_retries}} & \FNv{replay.ordinary.share_075.lowest_no_account} & \FNv{wide.ordinary.share_075.one_account.lowest} \\
1 & \FNv{wide.ordinary.share_100.one_account.minus_one_retry} & \intv{\FN{wide.ordinary.share_100.one_account.minus_one_retry}} & \FNv{wide.ordinary.share_100.one_account.minus_two_retries} & \intv{\FN{wide.ordinary.share_100.one_account.minus_two_retries}} & \FNv{cp4.ordinary.share_100.one_account.present_order.minus_two_retries} & \intv{\FN{cp4.ordinary.share_100.one_account.present_order.minus_two_retries}} & \FNv{cp1.ordinary.share_100.one_account.present_order.minus_two_retries} & \intv{\FN{cp1.ordinary.share_100.one_account.present_order.minus_two_retries}} & \FNv{replay.ordinary.share_100.lowest_no_account} & \FNv{wide.ordinary.share_100.one_account.lowest} \\
\addlinespace[3pt]
\multicolumn{11}{@{}l}{\itshape Others: overfitting patch} \\
0 & \FNv{wide.deceiving.share_000.one_account.minus_one_retry} & \intv{\FN{wide.deceiving.share_000.one_account.minus_one_retry}} & \FNv{wide.deceiving.share_000.one_account.minus_two_retries} & \intv{\FN{wide.deceiving.share_000.one_account.minus_two_retries}} & \FNv{cp4.deceiving.share_000.one_account.present_order.minus_two_retries} & \intv{\FN{cp4.deceiving.share_000.one_account.present_order.minus_two_retries}} & \FNv{cp1.deceiving.share_000.one_account.present_order.minus_two_retries} & \intv{\FN{cp1.deceiving.share_000.one_account.present_order.minus_two_retries}} & \focus{\FNv{replay.deceiving.share_000.lowest_no_account}} & \focus{\FNv{wide.deceiving.share_000.one_account.lowest}} \\
1/4 & \FNv{wide.deceiving.share_025.one_account.minus_one_retry} & \intv{\FN{wide.deceiving.share_025.one_account.minus_one_retry}} & \FNv{wide.deceiving.share_025.one_account.minus_two_retries} & \intv{\FN{wide.deceiving.share_025.one_account.minus_two_retries}} & \FNv{cp4.deceiving.share_025.one_account.present_order.minus_two_retries} & \intv{\FN{cp4.deceiving.share_025.one_account.present_order.minus_two_retries}} & \FNv{cp1.deceiving.share_025.one_account.present_order.minus_two_retries} & \intv{\FN{cp1.deceiving.share_025.one_account.present_order.minus_two_retries}} & \FNv{replay.deceiving.share_025.lowest_no_account} & \FNv{wide.deceiving.share_025.one_account.lowest} \\
1/2 & \FNv{wide.deceiving.share_050.one_account.minus_one_retry} & \intv{\FN{wide.deceiving.share_050.one_account.minus_one_retry}} & \FNv{wide.deceiving.share_050.one_account.minus_two_retries} & \intv{\FN{wide.deceiving.share_050.one_account.minus_two_retries}} & \FNv{cp4.deceiving.share_050.one_account.present_order.minus_two_retries} & \intv{\FN{cp4.deceiving.share_050.one_account.present_order.minus_two_retries}} & \FNv{cp1.deceiving.share_050.one_account.present_order.minus_two_retries} & \intv{\FN{cp1.deceiving.share_050.one_account.present_order.minus_two_retries}} & \FNv{replay.deceiving.share_050.lowest_no_account} & \FNv{wide.deceiving.share_050.one_account.lowest} \\
3/4 & \FNv{wide.deceiving.share_075.one_account.minus_one_retry} & \intv{\FN{wide.deceiving.share_075.one_account.minus_one_retry}} & \FNv{wide.deceiving.share_075.one_account.minus_two_retries} & \intv{\FN{wide.deceiving.share_075.one_account.minus_two_retries}} & \FNv{cp4.deceiving.share_075.one_account.present_order.minus_two_retries} & \intv{\FN{cp4.deceiving.share_075.one_account.present_order.minus_two_retries}} & \FNv{cp1.deceiving.share_075.one_account.present_order.minus_two_retries} & \intv{\FN{cp1.deceiving.share_075.one_account.present_order.minus_two_retries}} & \FNv{replay.deceiving.share_075.lowest_no_account} & \FNv{wide.deceiving.share_075.one_account.lowest} \\
1 & \FNv{wide.deceiving.share_100.one_account.minus_one_retry} & \intv{\FN{wide.deceiving.share_100.one_account.minus_one_retry}} & \FNv{wide.deceiving.share_100.one_account.minus_two_retries} & \intv{\FN{wide.deceiving.share_100.one_account.minus_two_retries}} & \FNv{cp4.deceiving.share_100.one_account.present_order.minus_two_retries} & \intv{\FN{cp4.deceiving.share_100.one_account.present_order.minus_two_retries}} & \FNv{cp1.deceiving.share_100.one_account.present_order.minus_two_retries} & \intv{\FN{cp1.deceiving.share_100.one_account.present_order.minus_two_retries}} & \FNv{replay.deceiving.share_100.lowest_no_account} & \FNv{wide.deceiving.share_100.one_account.lowest} \\
\bottomrule
\end{tabular}
\begin{tablenotes}
\item Min. net gain: lowest cumulative net gain over one retry per issue in any stream, on HumanEvalFix with the larger LLM. Its magnitude is the maximum net loss.
\end{tablenotes}
\end{table}

With two accounts, the net gain over stopping after the first attempt was significant in nine of ten settings, from \FN{up.wide.deceiving.share_025.two_accounts_own_3.net} to \FN{up.wide.ordinary.share_100.two_accounts_own_3.net} solved issues.
The lowest cumulative net gain over stopping was \FNv{replay.deceiving.share_000.lowest_program_against_stopping}, so the maximum net loss was within the sum of 8 of both budgets.
These budgets do not bound the loss relative to an agent that always retries, and the lowest cumulative net gain over that agent was \FNv{wide.deceiving.share_025.two_accounts_own_3.lowest}.
With one more memory-free attempt where the records are suspended (Appendix~\ref{app:account-details}), the net reward of the rule with one account was \FN{up.passing.deceiving.share_000.one_account.fallback_3.minus_present_order} higher with overfitting-patch records only, and up to \FNv{down.passing.second_computation.invented_12_deceiving.one_account.minus_present_order} lower in simulated streams with a false acceptance rate of 12\%.

The rule with one account needed \FNv{wide.ordinary.share_000.one_account.verdicts.handed_in} to \FNv{wide.ordinary.share_100.one_account.verdicts.handed_in} assessments per stream with incorrect-patch records as the others, and twice as many where the replaced solution has to be assessed too.
With half of the records correct, its net gain over two retries vanished when one assessment cost \FNv{wide.ordinary.share_050.one_account.price_of_a_verdict.handed_in} solved issues, or \FNv{wide.ordinary.share_050.one_account.price_of_a_verdict.with_replaced} when the replaced solution was assessed too.
With assessments delayed by ten issues, no budget was exceeded.
With half overfitting-patch records and one account, the delay reduced the net reward by \FNv{less.replay.retry_always.late_10.deceiving.share_050.program|replay.retry_always.deceiving.share_050.program}\%, and with two accounts by between 14 and 39\% over the six settings computed, namely proportions of 0, 1/2 and 1 of correct records with both kinds of incorrect records.
When the visible tests replaced the assessment, the condition of P4 was violated.
No attempt with an overfitting-patch record was refused then, and the lowest cumulative net gain over one retry per issue was \FNv{replay.visible_check.deceiving.share_000.lowest_program}, as without an account.
When the replaced solutions were not assessed, the net reward of the rule with two accounts was \FNv{replay.replaced_draft_unjudged.deceiving.share_050.program} instead of \FNv{replay.deceiving.share_050.program} with half overfitting-patch records and \FNv{replay.replaced_draft_unjudged.ordinary.share_050.program} instead of \FNv{replay.ordinary.share_050.program} with half incorrect-patch records.

In simulated streams, the mean reward of an attempt with a record was assumed, and the false acceptance rate was 5\% or 12\% (Table~\ref{tab:streams}).
The rule with two accounts had a higher net reward than two retries in four of seven settings at 5\% and in all seven at 12\%.
At 5\%, two retries had the higher net reward wherever records did not help.
With the same two accounts, the net reward of the record-first order was up to \FNv{up.streams.record_first_account_minus_program.05.half_hold_repair} solved issues higher than that of the rule where records helped.
Where half of the attempts with a record were falsely accepted, this order lost \FNv{down.streams.rates.05.deceiving.record_first} and \FNv{down.streams.rates.12.deceiving.record_first} solved issues in the mean without an account, and the rule \FNv{down.streams.rates.05.deceiving.program} and \FNv{down.streams.rates.12.deceiving.program}.
The lowest cumulative net gain over the same rule without records was \FNv{streams.lowest.05.program_against_twin} for the rule and \FNv{streams.lowest.05.record_first_account_against_twin} for the record-first order with the same accounts.
The learned selector had a higher net reward than the rule in two settings at 5\% and in three at 12\%, where records did not help.

\begin{table}[htbp]
\centering
\caption{Net gain over stopping after the first attempt in simulated streams (solved issues per stream).}
\label{tab:streams}
\footnotesize
\setlength{\tabcolsep}{3.2pt}
\begin{tabular}{@{}l >{\columncolor{tabblue}}r r r r r @{\hspace{6pt}} >{\columncolor{tabblue}}r r r r r@{}}
\toprule
 & \multicolumn{5}{c}{\hd{False acceptance rate 5\%}} & \multicolumn{5}{c}{\hd{False acceptance rate 12\%}} \\
\cmidrule(lr){2-6}\cmidrule(l){7-11}
\hd{Attempts with a record,} & & Two & \multicolumn{2}{c}{Record first} & & & Two & \multicolumn{2}{c}{Record first} & \\
\hd{relative to retries} & \hd{Rule} & retries & acc. & none & Learned & \hd{Rule} & retries & acc. & none & Learned \\
\midrule
Mean reward +0.27 & \FNv{streams.rates.05.gain_27.program} & \FNv{streams.rates.05.gain_27.two_retries} & \FNv{streams.rates.05.gain_27.record_first_account} & \FNv{streams.rates.05.gain_27.record_first} & \FNv{streams.rates.05.gain_27.chooser} & \FNv{streams.rates.12.gain_27.program} & \FNv{streams.rates.12.gain_27.two_retries} & \FNv{streams.rates.12.gain_27.record_first_account} & \FNv{streams.rates.12.gain_27.record_first} & \FNv{streams.rates.12.gain_27.chooser} \\
Mean reward +0.10 & \FNv{streams.rates.05.gain_10.program} & \FNv{streams.rates.05.gain_10.two_retries} & \FNv{streams.rates.05.gain_10.record_first_account} & \FNv{streams.rates.05.gain_10.record_first} & \FNv{streams.rates.05.gain_10.chooser} & \FNv{streams.rates.12.gain_10.program} & \FNv{streams.rates.12.gain_10.two_retries} & \FNv{streams.rates.12.gain_10.record_first_account} & \FNv{streams.rates.12.gain_10.record_first} & \FNv{streams.rates.12.gain_10.chooser} \\
Mean reward +0.05 & \FNv{streams.rates.05.gain_05.program} & \FNv{streams.rates.05.gain_05.two_retries} & \FNv{streams.rates.05.gain_05.record_first_account} & \FNv{streams.rates.05.gain_05.record_first} & \FNv{streams.rates.05.gain_05.chooser} & \FNv{streams.rates.12.gain_05.program} & \FNv{streams.rates.12.gain_05.two_retries} & \FNv{streams.rates.12.gain_05.record_first_account} & \FNv{streams.rates.12.gain_05.record_first} & \FNv{streams.rates.12.gain_05.chooser} \\
Equal mean reward & \FNv{streams.rates.05.gain_00.program} & \FNv{streams.rates.05.gain_00.two_retries} & \FNv{streams.rates.05.gain_00.record_first_account} & \FNv{streams.rates.05.gain_00.record_first} & \FNv{streams.rates.05.gain_00.chooser} & \FNv{streams.rates.12.gain_00.program} & \FNv{streams.rates.12.gain_00.two_retries} & \FNv{streams.rates.12.gain_00.record_first_account} & \FNv{streams.rates.12.gain_00.record_first} & \FNv{streams.rates.12.gain_00.chooser} \\
Half with the repair & \FNv{streams.rates.05.half_hold_repair.program} & \FNv{streams.rates.05.half_hold_repair.two_retries} & \FNv{streams.rates.05.half_hold_repair.record_first_account} & \FNv{streams.rates.05.half_hold_repair.record_first} & \FNv{streams.rates.05.half_hold_repair.chooser} & \FNv{streams.rates.12.half_hold_repair.program} & \FNv{streams.rates.12.half_hold_repair.two_retries} & \FNv{streams.rates.12.half_hold_repair.record_first_account} & \FNv{streams.rates.12.half_hold_repair.record_first} & \FNv{streams.rates.12.half_hold_repair.chooser} \\
Never accepted & \FNv{streams.rates.05.useless.program} & \FNv{streams.rates.05.useless.two_retries} & \FNv{streams.rates.05.useless.record_first_account} & \FNv{streams.rates.05.useless.record_first} & \FNv{streams.rates.05.useless.chooser} & \FNv{streams.rates.12.useless.program} & \FNv{streams.rates.12.useless.two_retries} & \FNv{streams.rates.12.useless.record_first_account} & \FNv{streams.rates.12.useless.record_first} & \FNv{streams.rates.12.useless.chooser} \\
Half falsely accepted & \focus{\FNv{streams.rates.05.deceiving.program}} & \FNv{streams.rates.05.deceiving.two_retries} & \FNv{streams.rates.05.deceiving.record_first_account} & \focus{\FNv{streams.rates.05.deceiving.record_first}} & \FNv{streams.rates.05.deceiving.chooser} & \focus{\FNv{streams.rates.12.deceiving.program}} & \FNv{streams.rates.12.deceiving.two_retries} & \FNv{streams.rates.12.deceiving.record_first_account} & \focus{\FNv{streams.rates.12.deceiving.record_first}} & \FNv{streams.rates.12.deceiving.chooser} \\
\bottomrule
\end{tabular}
\begin{tablenotes}
\item Bold: mean net loss with and without accounts where half of the attempts with a record are falsely accepted. acc.: with the two accounts of the rule. none: without an account. Learned: learned selector.
\end{tablenotes}
\end{table}

In further simulated streams of 150 issues, with a retry on every failed issue and one account for the records, assessments delayed by ten issues reduced the gain by 9 to 19\% in the settings with a gain, and with 30\% of the assessments missing 32 to 55\% of it was retained.

\subsection{Evidence from public data}\label{subsec:res-real}\label{subsec:res-public}\label{subsec:res-naming}

The experiments above used constructed records and failing tests.
How often real projects provide a useful record and a detected failure was therefore counted on public data, without new attempts of the two LLMs.

Of the \FNv{public.records.candidates} repairs, \FNv{public.records.with_new_lines} add lines that can be compared.
For each of them, retrieval by term frequency and inverse document frequency (TF-IDF) selected one earlier change of the same project as the record.
This change contained the whole repair in \FNv{public.records.named.lines.whole}\% of the cases and a part of it in \FNv{public.records.named.lines.some}\% (Table~\ref{tab:records}).
The best change of the whole history, chosen with knowledge of the repair, contained all of it in \FNv{public.records.best.lines.whole}\% and a part in \FNv{public.records.best.lines.some}\%, about as often as the code of the project just before the repair.
Of the added lines that did not occur in the project before, the selected change contained a part in \FNv{public.records.named.beyond.some}\% of the cases and the best change in \FNv{public.records.best.beyond.some}\%.
For 49 repairs, earlier changes that contain or undo the whole repair had been excluded.
If one of these had been retrieved each time, the retrieved change would have contained the whole repair in 2.1\% of the cases.
Lines were matched as exact strings, so a repair with renamed identifiers is not counted.

\begin{table}[htbp]
\centering
\caption{Repair content of earlier changes (\% of the repairs).}
\label{tab:records}
\setlength{\tabcolsep}{10pt}
\begin{tabular}{@{}l r@{\hspace{4pt}}l r@{\hspace{4pt}}l@{}}
\toprule
\hd{Record} & \multicolumn{2}{c}{\hd{Whole repair}} & \multicolumn{2}{c}{\hd{Part of the repair}} \\
\midrule
Retrieved by TF-IDF & \focus{\FNv{public.records.named.lines.whole}} & \intv{\FN{public.records.named.lines.whole}} & \focus{\FNv{public.records.named.lines.some}} & \intv{\FN{public.records.named.lines.some}} \\
Last change of the function & \FNv{public.records.last_change.lines.whole} & \intv{\FN{public.records.last_change.lines.whole}} & \FNv{public.records.last_change.lines.some} & \intv{\FN{public.records.last_change.lines.some}} \\
Random change & \FNv{public.records.random.lines.whole} & \intv{\FN{public.records.random.lines.whole}} & \FNv{public.records.random.lines.some} & \intv{\FN{public.records.random.lines.some}} \\
Best change of the history & \FNv{public.records.best.lines.whole} & \intv{\FN{public.records.best.lines.whole}} & \FNv{public.records.best.lines.some} & \intv{\FN{public.records.best.lines.some}} \\
Best change of another project & \FNv{public.records.other_repository.lines.whole} & \intv{\FN{public.records.other_repository.lines.whole}} & \FNv{public.records.other_repository.lines.some} & \intv{\FN{public.records.other_repository.lines.some}} \\
Code before the repair & \FNv{public.records.code_base.lines.whole} & \intv{\FN{public.records.code_base.lines.whole}} & \FNv{public.records.code_base.lines.some} & \intv{\FN{public.records.code_base.lines.some}} \\
\bottomrule
\end{tabular}
\begin{tablenotes}
\item The retrieved, the last and the random change were truncated to 60 lines, as in the context of an agent, and the best changes were used in full.
\end{tablenotes}
\end{table}

Published runs of larger LLMs show how often a failure is detected and how much a further attempt adds (Table~\ref{tab:published}).
They cover the issues of SWE-bench Verified \cite{jimenez2024swebench, silva2026latent}, runs with tests written by the agent \cite{badertdinov2025rebench}, recent issues \cite{badertdinov2026interpreting}, tasks with agent skills \cite{li2026skillsbench} and bugs with added context \cite{ehsani2025hierarchical}.
An \emph{agent skill} is a document with expert instructions for a type of task, and it is no record of an earlier issue.
A run is one attempt of a published agent.
None of these agents followed the rule, and text from past issues was read only as one part of the added context.
On 500 issues, the verifier consisted of the existing tests that had passed before the first change, and a run was correct when the tests of the repair passed as well.
This verifier rejected \FNv{public.check.wrong_first_fails}\% of the incorrect first runs.
A run without any change of the code counts as rejected, and more than half of the rejected runs were of this kind.
Tests written by an agent itself rejected \FNv{public.check.own_tests_fail}\% of its incorrect runs and \FNv{public.check.own_tests_fail_right}\% of its correct ones, over 31,312 runs on 5,866 issues.
After two detected failures, a third run solved \FNv{public.check.third_right}\% of the issues and was falsely accepted on \FNv{public.check.third_passes_wrong}\%.
The 22 agents on recent issues were configurations of 15 LLMs, and the lowest value belonged to one whose runs mostly ended with an error.

A run with an agent skill in the last place had a success rate \FN{up.public.documents.gain} and \FN{up.public.documents.m3.gain} percentage points higher than that of a third run without the skill for GLM 5.1 and MiniMax M3, and for DeepSeek V4 Pro the gain was not significant.
These gains can be higher than over all tasks, because the benchmark had excluded tasks on which its skills made no difference.
With GLM 5.1, the gain was significant on the \FNv{public.documents.answer_given.n} tasks whose skill contains the solution (\FN{public.documents.answer_given}) and neither on the \FNv{public.documents.rule_given.n} whose skill states a requirement of the hidden tests nor on the other \FNv{public.documents.nothing_given_away.n}.
The further gain from reading the skill in all three runs instead of the last one was significant with one of the three LLMs.
This comparison used the 48, 42 and 16 tasks with at least three such runs, compared with 51, 54 and 18 tasks for the skill in the last run, and a partial reward counted as failed.

An attempt that read added context from the start failed on more of the bugs that an attempt without it had solved than a second attempt without it did, by \FNv{public.context.loss_read_first} percentage points of all bugs in a public set \cite{widyasari2020bugsinpy}.
For the agent skills, this difference had the opposite sign (\FN{public.documents.loss_read_first} percentage points for GLM 5.1 and \FN{public.documents.m3.loss_read_first} for MiniMax M3).
Two attempts without the context followed by one with it had a success rate \FNv{up.public.context.last_minus_always} percentage points higher than that of three attempts with it.
For 103 bugs, it could not be checked whether the context contained their own repair.
The gain over a third attempt without the context was not significant once the eight most favourable of these bugs were excluded.

\begin{table}[htbp]
\centering
\caption{Results from published runs of larger LLMs.}
\label{tab:published}
\renewcommand{\arraystretch}{1.0}
\begin{tabularx}{\linewidth}{@{}>{\raggedright\arraybackslash}X l r@{\hspace{4pt}}l@{}}
\toprule
\hd{Quantity} & \hd{LLM} & \multicolumn{2}{c}{\hd{Result}} \\
\midrule
\multicolumn{4}{@{}l}{\itshape Issues of SWE-bench Verified (\%)} \\
Incorrect first runs rejected by the tests & Qwen3.6-35B-A3B & \focus{\FNv{public.check.wrong_first_fails}} & \intv{\FN{public.check.wrong_first_fails}} \\
Issues with two detected failures in two runs & Qwen3.6-35B-A3B & \FNv{public.check.reached} & \intv{\FN{public.check.reached}} \\
Third run after two detected failures, solved & Qwen3.6-35B-A3B & \FNv{public.check.third_right} & \intv{\FN{public.check.third_right}} \\
Third run after two detected failures, falsely accepted & Qwen3.6-35B-A3B & \FNv{public.check.third_passes_wrong} & \intv{\FN{public.check.third_passes_wrong}} \\
\addlinespace[3pt]
\multicolumn{4}{@{}l}{\itshape Tests written by the agent (\%)} \\
Incorrect runs rejected by these tests & Qwen3-Coder-480B & \FNv{public.check.own_tests_fail} & \intv{\FN{public.check.own_tests_fail}} \\
Correct runs rejected by these tests & Qwen3-Coder-480B & \FNv{public.check.own_tests_fail_right} & \intv{\FN{public.check.own_tests_fail_right}} \\
\addlinespace[3pt]
\multicolumn{4}{@{}l}{\itshape Recent issues (\%, median and range)} \\
Third run after two failures, solved & 22 agents & \FNv{public.issues.third_own.median} & {\fontsize{7.6}{9}\selectfont\color{tabgrey}(\FNv{public.issues.third_own.lowest} to \FNv{public.issues.third_own.highest})} \\
\addlinespace[3pt]
\multicolumn{4}{@{}l}{\itshape Agent skills (percentage points)} \\
Skill in the last run minus a third run without it & GLM 5.1 & \focus{\FNv{public.documents.gain}} & \intv{\FN{public.documents.gain}} \\
 & MiniMax M3 & \focus{\FNv{public.documents.m3.gain}} & \intv{\FN{public.documents.m3.gain}} \\
 & DeepSeek V4 Pro & \FNv{public.documents.v4pro.gain} & \intv{\FN{public.documents.v4pro.gain}} \\
Skill in every run minus in the last run only & GLM 5.1 & \FNv{public.documents.always_minus_last} & \intv{\FN{public.documents.always_minus_last}} \\
 & MiniMax M3 & \FNv{public.documents.m3.always_minus_last} & \intv{\FN{public.documents.m3.always_minus_last}} \\
 & DeepSeek V4 Pro & \FNv{public.documents.v4pro.always_minus_last} & \intv{\FN{public.documents.v4pro.always_minus_last}} \\
\addlinespace[3pt]
\multicolumn{4}{@{}l}{\itshape Added context for 307 Python bugs (percentage points)} \\
Lost with the context minus lost in a second attempt without it & Llama 3.3 70B & \focus{\FNv{public.context.loss_read_first}} & \intv{\FN{public.context.loss_read_first}} \\
Context in the last attempt only minus in all three attempts & Llama 3.3 70B & \FNv{public.context.last_minus_always} & \intv{\FN{public.context.last_minus_always}} \\
Context minus a third attempt without it & Llama 3.3 70B & \FNv{public.context.gain} & \intv{\FN{public.context.gain}} \\
The same without eight unchecked bugs & Llama 3.3 70B & \FNv{public.context.gain_after_cut} & \intv{\FN{public.context.gain_after_cut}} \\
\bottomrule
\end{tabularx}
\end{table}

The optional gate of Appendix~\ref{app:gate} was tested on duplicate questions of twelve public forums, where users have marked the correct record \cite{hoogeveen2015cqadupstack}.
At the level of 5\%, it selected an incorrect record for \FNv{pct.forum.first.level05.gate.false_names}\% and \FNv{pct.forum.second.level05.gate.false_names}\% of the questions in the mean over \FNv{forum.first.splits} random splits (Table~\ref{tab:naming}, with the selection rules explained in Appendix~\ref{subsec:learner}), and for at most \FNv{pct.forum.first.level05.gate.largest_false_names}\% in a single split.
The learned score gave \FNv{times.forum.first.level05.gate.right_names|forum.first.level05.gate_hand.right_names} and \FNv{times.forum.second.level05.gate.right_names|forum.second.level05.gate_hand.right_names} times as many correct selections as the similarity score.
With a reward of 2 for a correct and a penalty of 4 for an incorrect selection, the mean net reward of the gate alone was below that of no selection (\FN{forum.first.level05.gate.reward} and \FN{forum.second.level05.gate.reward} per question), and that of the cost-aware selector, which also weighs this penalty, was above it (\FN{forum.first.level05.cost_aware.reward} and \FN{forum.second.level05.cost_aware.reward}).
When the proportion of answerable questions was halved in the test set of the software forums alone, the rate of incorrect selections rose to 5.3\% with the learned score, above the level, and was 5.0\% with the similarity score.

\begin{table}[!htbp]
\centering
\caption{Selection of a record on public forums at the level of 5\% (\% of the questions, precision: \% of the selections).}
\label{tab:naming}
\footnotesize
\renewcommand{\arraystretch}{1.05}
\begin{tabular}{@{}l r r r @{\hspace{18pt}} r r r@{}}
\toprule
 & \multicolumn{3}{c}{\hd{Seven software forums}} & \multicolumn{3}{c}{\hd{Five other forums}} \\
\cmidrule(lr){2-4}\cmidrule(l){5-7}
\hd{Selection rule} & Incorrect & Correct & Precision & Incorrect & Correct & Precision \\
\midrule
Gate with the similarity score & \focus{\FNv{pct.forum.first.level05.gate_hand.false_names}} & \FNv{pct.forum.first.level05.gate_hand.right_names} & \FNv{pct.forum.first.level05.gate_hand.precision} & \focus{\FNv{pct.forum.second.level05.gate_hand.false_names}} & \FNv{pct.forum.second.level05.gate_hand.right_names} & \FNv{pct.forum.second.level05.gate_hand.precision} \\
Gate with the learned score & \focus{\FNv{pct.forum.first.level05.gate.false_names}} & \FNv{pct.forum.first.level05.gate.right_names} & \FNv{pct.forum.first.level05.gate.precision} & \focus{\FNv{pct.forum.second.level05.gate.false_names}} & \FNv{pct.forum.second.level05.gate.right_names} & \FNv{pct.forum.second.level05.gate.precision} \\
LinUCB in the gate & \FNv{pct.forum.first.level05.learner.false_names} & \FNv{pct.forum.first.level05.learner.right_names} & \FNv{pct.forum.first.level05.learner.precision} & \FNv{pct.forum.second.level05.learner.false_names} & \FNv{pct.forum.second.level05.learner.right_names} & \FNv{pct.forum.second.level05.learner.precision} \\
Cost-aware selector & \FNv{pct.forum.first.level05.cost_aware.false_names} & \FNv{pct.forum.first.level05.cost_aware.right_names} & \FNv{pct.forum.first.level05.cost_aware.precision} & \FNv{pct.forum.second.level05.cost_aware.false_names} & \FNv{pct.forum.second.level05.cost_aware.right_names} & \FNv{pct.forum.second.level05.cost_aware.precision} \\
\bottomrule
\end{tabular}
\end{table}

\FloatBarrier
\section{Discussion}\label{sec:discussion}

A last-place memory rule with a prepaid loss account is developed in this study for coding agents that work with records of uncertain quality.
The rule separates the solutions that an agent finds without memory from those that a record adds.
The agent first works as it does without memory, and a record is read only after its memory-free attempts have failed the tests (Fig.~\ref{fig:framework}).
Every extra attempt is paid for in advance from an account, so its possible harm is covered before its outcome is known.
Under the conditions of Section~\ref{sec:method}, a record can therefore add solutions, but it can neither replace an accepted solution nor cause a net loss beyond a budget that was set beforehand.
In the experiments, the accepted solutions were preserved, and with correct assessments the net loss stayed within the budget.
Only repair records had a significant net gain over a second retry with both LLMs.
The four contributions of Section~\ref{sec:introduction} are discussed along the properties P1 to P4 of Table~\ref{tab:properties}, and each property answers a question that the one before it leaves open.
The rule is compared with related groups of methods in Table~\ref{tab:positioning}, and in each of these groups at least two of the five features were not found.

\begin{table}[htbp]
\centering
\caption{Features of the last-place rule and of related groups of methods.}
\label{tab:positioning}
\setlength{\tabcolsep}{3.5pt}
\begin{tabularx}{\linewidth}{>{\raggedright\arraybackslash}X c c c c c}
\toprule
 & \hd{Memory-free} & \hd{Retrieval} & \hd{Second retry} & \hd{Bound on} & \hd{Bound on} \\
\hd{Group of methods} & \hd{attempt first} & \hd{on failure} & \hd{compared} & \hd{selection} & \hd{net loss} \\
\midrule
Retrieval from the start & \no & \no & \partly & \no & \no \\
Learned use of memory & \partly & \no & \partly & \no & high probability \\
Outcome-based curation & \partly & \no & \partly & \no & in expectation \\
Retrieval after a failure & \partly & \yes & \partly & \no & \no \\
Candidates, then memory & \yes & \yes & \partly & \no & \no \\
Learned retry policies & \yes & \no & \partly & \partly & \no \\
Reserves in other fields & \no & \no & \no & \no & every run \\
\midrule
\rowcolor{tabblue}
\hd{Last-place rule} & \yes & \yes & \yes & \yes & \hd{every run} \\
\bottomrule
\end{tabularx}
\begin{tablenotes}
\item In part: in some of the studies or in a weaker form. A bound on the net loss is named when one study of the group has it. A dash means that the feature was not found in the parts read. No ranking is implied, because tasks and measures differ.
\end{tablenotes}
\end{table}

The first contribution is a last place for memory that preserves accepted solutions (P1), and this follows from the order of the rule.
When a record is read first, every issue that the agent would have solved without memory is exposed to it.
Without a verifier, an incorrect-patch record then lowered the number of solved functions by \FNv{less.q4.no_check.solved.wrong-same|q4.no_check.solved_alone}\% and \FNv{less.q1.no_check.solved.wrong-same|q1.no_check.solved_alone}\% for the two LLMs (Table~\ref{tab:kappa}).
In the last place, an accepted solution is returned and no record is read, so on this issue the loss of accepted solutions is zero by construction (Proposition~\ref{thm:place}).
Methods that show memory before the first attempt gain on some tasks, but tasks that are solved without memory are also lost with it \cite{chen2026memdev, fan2026vibemembench}.
On 133 repository tasks that had failed in at least two of three runs without memory, 4.8 to 9.9\% of the pairs of runs turned from success to failure in this way \cite{chen2026memdev}.
These methods have to weigh this loss against their gain, whereas the last-place rule removes it on the issue itself.
The preservation of solutions does not yet say, however, whether an attempt with a record brings a net gain.

The last place also makes this gain identifiable (P2), and its measurement over a second retry is a contribution of its own.
Before attempt costs and with correct assessments, a correct attempt in this place that replaces an incorrect solution is an identified gain over the memory-free plan, because the retry of this plan has already failed (Proposition~\ref{prop:opposite}).
The size of the gain can be explained by the information that the record adds.
A retry is a further sample from the same LLM on the same task, and the first failure has already revealed that this task is difficult for it.
A retry solved only \FNv{pct.q4.extra_draft.arms.fresh.rescued} to \FNv{pct.c1.own_retry.rescued}\% of the failed functions (Table~\ref{tab:extra}).
A repair record changes the input of the LLM, and with it \FNv{pct.q4.extra_draft.added_arms.arms.right-renamed-clean.rescued} to \FNv{pct.c4.beside.right.rescued}\% were solved, which is \FNv{times.c1.beside.right.rescued|c1.own_retry.rescued} to \FNv{times.q4.extra_draft.added_arms.arms.right-renamed-clean.rescued|q4.extra_draft.arms.fresh.rescued} times as many.
In the confirmatory experiment, the net gain of such a record over a second retry was \FN{up.confirm.named.F1} solved functions per failed function for the larger LLM (Table~\ref{tab:last}).
Records that are retrieved after a failure have also helped in some other studies, for example by 14.5 percentage points on repository tasks \cite{liu2026memrepair} and by a rise from 27.7 to 31.0 solved designs of 33 on average in hardware code \cite{wang2026chiparc}.
There, the comparison was made with repair loops without such records, and on the repository tasks this loop also lacked the analysis of the failed patch.
Here, the record was compared with a second retry, and neither attempt saw the failed solution.
At an equal number of attempts, this separates the effect of the record from the gain of an extra attempt, which is not small, since 13.7\% of the failed first attempts at repository tasks were solved in another study by a second attempt without new information \cite{liufu2026fcswe}.
Both sources can thus solve a failed issue, and the question arises which of them should be tried.

A further contribution answers it with an upper bound on the gain of source selection (P3), which explains why a fixed order was hard to surpass.
The retry and the attempt with the record are made in turn, so without errors of the verifier a failed issue is solved whenever one of them is correct.
A selector between them can then save only the cost of the other attempt and avoid false acceptances (Theorem~\ref{thm:nochoice}).
Without overfitting-patch records, the net gain of an oracle selector over the last-place rule was only \FNv{up.oracle.clean_page.wrong-renamed-clean.price02.one_draft_minus_order} to \FNv{up.oracle.clean_page.right-renamed-clean.price02.one_draft_minus_order} solved functions per failed function at an attempt cost of 0.02 (Table~\ref{tab:choice}).
The learned policies with one attempt per issue had a lower net reward than the last-place rule in all ten settings, by up to \FNv{down.choosers.ordinary.share_050.first_form.minus_order_one_account} solved issues per stream (Table~\ref{tab:choosers-all}).
They have only one attempt for each issue, and they need outcomes before they can tell which source is better.
Learned policies with up to two attempts had a higher net reward than the rule in at most three settings, by up to \FNv{up.second.shared_belief.deceiving.share_000.value} solved issues, and for the two policies of this kind that use Thompson sampling, no net gain was significant in the bootstrap over the functions.
Other methods learn related decisions, namely the next step after a failure without a stored record \cite{mishra2026retrybench, bonagiri2026trace}, or the use of memory at every attempt of a repair loop \cite{iscan2026pythalab} or for single actions \cite{huang2026verge}.
A bound on the gain of such a selection was known in expectation, for two models, an error-free verifier and a fallback that always succeeds \cite{zhou2026routeanything}.
The present bound also covers a verifier that makes errors and a memory as one of the sources.
It shows where a learned selector can be worthwhile, namely where attempts are expensive or where false acceptances are frequent or costly.
Where attempts are cheap and the expected loss through false acceptances is small, such a selector can add little to the same two attempts.
False acceptances also remain possible without any selector, so the loss through them has to be bounded.

The prepaid account contributes a bound on this loss that holds in every run (P4), and it follows from the reserve of the account.
An attempt is started only when the account covers its cost cap and its worst-case harm, so no loss that is assessed later can exceed the deducted amount (Theorem~\ref{thm:account}).
With overfitting-patch records only, the maximum net loss relative to one retry per issue fell from \FNv{down.replay.deceiving.share_000.lowest_no_account} to \FNv{down.wide.deceiving.share_000.one_account.lowest} solved issues, which is \FNv{less.neg.wide.deceiving.share_000.one_account.lowest|neg.replay.deceiving.share_000.lowest_no_account}\% less and within the budget of 5 (Fig.~\ref{fig:accounts}).
In the other nine settings, this protection reduced the mean net reward by at most \FNv{less.replay.retry_always.deceiving.share_050.program|replay.deceiving.share_050.retry_record_no_account}\%.
For agents with memory, earlier guarantees hold in expectation \cite{li2026counterfactual, zhang2026ratchet} or with high probability \cite{zhao2026evolving, wang2026certified}, so a single run can still end in a large loss.
Guarantees in every run are known for portfolios \cite{mohammadpourazari2026safe} and for raters in recommender systems \cite{resnick2007influence}.
They need a reference for the loss, and the last place supplies it, because the memory-free solution is finished before the record is read.

The experiments also had negative results, and they mark where these contributions end.
With correct records, the last place itself did not significantly raise the number of solved functions over the record-first order.
Of the two LLMs, a gain of the last place over the record-first order was significant only for the smaller one, in the success rate with an incorrect-patch record under a verifier of one test (Table~\ref{tab:weak}) and in the net reward with an overfitting-patch record (Table~\ref{tab:last}).
With repair records, the record-first order even had a higher net reward in the function study, by \FNv{down.q4.last_place.loss1_price05.right-renamed-clean.minus_record_first} and \FNv{down.q4.last_place.loss1_price10.right-renamed-clean.minus_record_first} solved functions per failed function at attempt costs of 0.05 and 0.10, and for the smaller LLM in the confirmatory experiment already at a cost of 0.02 (Section~\ref{subsec:res-last}).
An attempt with such a record solves a failed function more often than a retry, so the second attempt is needed less often when the record comes first.
The last place thus needs more memory-free attempts to identify the gain, and their total cost grows with the cost of an attempt.
Reading early was also beneficial in another method, which shows earlier repairs in every attempt and gained 6.0 and 6.8 percentage points over the same loop without memory on two sets of repository tasks \cite{mu2025experepair}.
When records are known to give correct solutions more often per unit of cost than a retry, reading them early is the better choice, and the last place is meant for records whose quality is not known.

For the smaller LLM, a diagnosis record had no significant net gain over a second retry.
It solved \FNv{pct.c1.beside.words.rescued}\% of the failed functions, compared with \FNv{pct.c1.own_retry.rescued}\% for a retry (Table~\ref{tab:extra}), and its net gain over a second retry was \FN{confirm.named.F3} (Table~\ref{tab:last}).
Such a record states the fault but leaves the change of the code to the LLM.
For the larger LLM, the net gain of the same kind of record over a second retry was \FN{c4.beside.words.loss1_price02.minus_second_retry}, so one possible reason is that the smaller LLM is less able to turn a diagnosis into a repair.
The two LLMs failed on different functions, so the experiments do not isolate this reason.
In an earlier study with models of similar size, retrieved solutions of other tasks that were shown before the first attempt did not help either \cite{verma2026try}.
Where a second attempt with memory solved 22 to 40\% of the failed web tasks and one without memory 2 to 3\%, the notes had been written by hand or drafted from the task itself \cite{chen2026compliance}.
Memory thus seems to help where its content is close to the present task, which agrees with the results of this study.

An incorrect record in the last place is not neutral.
For the smaller LLM, the net reward with an incorrect-patch record was \FNv{down.confirm.named.F2.then.0} lower than that with a second retry (Table~\ref{tab:last}), because it solved \FNv{pct.c1.beside.wrong.rescued}\% of the failed functions and a retry \FNv{pct.c1.own_retry.rescued}\%.
The visible tests rejected the patch of this record on \FNv{confirm.named.F2.wrong_repairs_rejected} of \FNv{confirm.named.F2.failed_starts} functions, so an attempt that follows the record is lost.
That agents follow an unsuitable record and do not reassess it is also known from repository tasks \cite{chen2026memdev}.
With overfitting-patch records only, the rule kept its budget, but its net reward was \FNv{less.replay.retry_always.deceiving.share_000.program|replay.deceiving.share_000.two_retries_no_account}\% lower than that of two retries, as a point estimate (Table~\ref{tab:accounts}).
About one attempt in three was falsely accepted there, the account then refused further attempts, and no last attempt was made while a second retry would still have solved some functions.
A similar imitation of solutions that exploit the tests has been reported for other LLMs \cite{vaid2026causal, hu2026reward}.
The rule also does not recognize records that never help.
In simulated streams with such records and a false acceptance rate of 5\%, its net reward was \FNv{streams.rates.05.useless.program} solved issues, and that of two retries was \FNv{streams.rates.05.useless.two_retries} (Table~\ref{tab:streams}), because the attempts with a record had a cost and never solved an issue.
A learned policy inside the last place could stop earlier, and the bound on the net loss would still hold (Theorem~\ref{thm:account}), but no net gain of such a policy was significant (Section~\ref{subsec:res-choice}).

The largest difference lies between the constructed and the real records.
In \FNv{public.records.repositories} public projects, the change selected by TF-IDF retrieval contained the whole repair in \FNv{public.records.named.lines.whole}\% of the cases, and even the best change of the history contained it in \FNv{public.records.best.lines.whole}\% (Table~\ref{tab:records}).
The added lines of most repairs are therefore not contained in one earlier change, and the gain that was measured with repair records cannot be expected from real histories.
Earlier counts are mostly higher, but their criterion is weaker, namely lines from anywhere in the project \cite{martinez2014fix, barr2014plastic}.
Methods that gained on repository tasks did not rely on the whole repair in a record.
They used earlier repairs as examples \cite{mu2025experepair} or repair trajectories of other tasks together with an analysis of the failed patch \cite{liu2026memrepair}.
Whether such help also has a net gain over a second retry is the main open question.
For agent skills, which are no records of earlier issues, a significant gain over a third run without the skill was found with two of three larger LLMs, and it can be higher than over all tasks (Table~\ref{tab:published}).
A second obstacle is the verifier.
On published runs of real issues with the existing tests, both of two runs were rejected on only \FNv{public.check.reached}\% of the issues, and a third run was then falsely accepted more often than it solved the issue, as point estimates (Table~\ref{tab:published}).
When the penalty for a false acceptance is at least one solved issue, such a third run loses on average.
The rule therefore needs a test that reproduces the issue.

\phantomsection\label{sec:limits}
The scope of these findings is limited by the design of the experiments.
The tasks are single functions with a failing test, and the records were constructed with knowledge of the fault.
Both LLMs have open weights, belong to one family and have a few billion parameters.
The functions and their repairs may have been part of the training data, which would affect both sides of a comparison.
The correctness of a solution is defined by hidden tests, and \FNv{larger.programs_that_fail} of \FNv{larger.programs_run} logged solutions that had passed them failed on a larger test set.
The accounts were evaluated in a replay of the logged attempts and in simulated streams, so no agent has yet worked under them.
The last place was selected after the attempts of the function study had been seen, and none of the three prespecified comparisons of the confirmatory experiment concerns the place itself.
The function study contains extra attempts of one LLM on \FNv{q4.last_place.failed_functions} functions, and \FNv{q4.last_place.with_a_deceiving_record} of them have an overfitting-patch record, so a difference that was not significant is weak evidence of equality.
Apart from the three prespecified comparisons and the five kinds of record of the function study, the intervals are not adjusted for the number of comparisons.
Some values of the published runs had been seen before the rules for their analysis were written.

The proved properties have conditions as well.
Harm that a returned attempt does to later issues is not covered by P1, and its amount adds to the possible loss (Theorem~\ref{thm:account}).
The same holds for a false positive assessment, a cost above the cap and harm beyond the reserve.
Two accounts do not bound the net loss relative to an agent that always retries, because they can refuse retries, and the maximum net loss relative to it was \FNv{down.wide.deceiving.share_025.two_accounts_own_3.lowest} solved issues (Section~\ref{subsec:res-accounts}).
An accepted attempt without an assessment keeps its reserve blocked, so a few missing assessments can suspend the records.
The assessments also have a cost, and with half of the records correct and incorrect-patch records as the others, the net gain over two retries vanished at a cost of \FNv{wide.ordinary.share_050.one_account.price_of_a_verdict.handed_in} solved issues per assessment (Section~\ref{subsec:res-accounts}).
P2 holds for an agent that would have retried, and only when the assessments are correct.
P3 assumes that both accounts admit an attempt, that the record is selected without the help of the failed retry and that no issue affects another.

In general terms, the study replaces a question that is hard to answer with one that can be answered beforehand.
Many earlier methods try to determine which record can be trusted.
They show earlier records from the start \cite{mu2025experepair, chen2026memdev, fan2026vibemembench}, learn the use of memory from outcomes \cite{huang2026verge, liu2026memevo, zhao2026evolving} or keep only the records that have helped before \cite{lu2026control, zhang2026ratchet, zhou2026many}.
Others retrieve records after a failure \cite{chen2026rem, chen2026compliance, liu2026memrepair, vo2026causal}, some of them after several memory-free candidates \cite{ehsani2025hierarchical, wang2026chiparc}, or learn the next step without memory \cite{mishra2026retrybench, bonagiri2026trace, schuler2026tracegate}.
These are the first six groups of Table~\ref{tab:positioning}.
In most of them, misplaced trust in a record affects the solution of the agent, and the loss through it is bounded in expectation, with high probability or not at all.

The rule of Section~\ref{sec:method} leaves the trust in a record open and bounds the loss through an error instead.
Three mathematical steps make this possible.
The order of the attempts turns the memory-free solution into a known reference, the bound on source selection makes a learned selector dispensable where attempts are cheap and the expected loss through false acceptances is small, and the account turns the remaining uncertainty into a budget.

Each step has a precedent in another field.
In medicine, the gain of a second test can be counted on the patients in whom the first one was negative \cite{bossuyt2006comparative}.
In solver portfolios, fixed pre-solvers run before a learned selector \cite{xu2008satzilla}.
Reserves for the worst-case loss protect portfolios \cite{mohammadpourazari2026safe}, and learning-augmented online algorithms are kept close to an expert algorithm whose result is computed in parallel \cite{li2023learning, li2023robust}.
For a coding agent, this result is not computed but assessed, and the assessment can be delayed, incorrect or missing.
By Theorem~\ref{thm:account}, a delayed or missing assessment adds nothing to the possible loss, and an incorrect one adds at most the amount by which it is too high.
For an agent with memory, neither this combination nor the properties P2 to P4 were found in the search described in Section~\ref{sec:introduction}.

The measurements add an empirical result to this framework.
They separate three effects that are often reported as one, namely the content of a record, the gain of an extra attempt and the harm of an incorrect record.
The content determined the gain, since only repair records had a significant net gain over a second retry with both LLMs.
The order and the account determined the loss, and this held for every kind of record.
A memory should therefore be compared with a second retry and not only with stopping, because otherwise the gain of the extra attempt is attributed to the memory.
For practice, a memory of unknown quality can be tried under a loss limit that is set beforehand, if the conditions of Section~\ref{sec:method} hold.
Its records are read only where the verifier detects a failure, and they are suspended when too many accepted attempts remain without an assessment.

\FloatBarrier
\section{Conclusion}\label{sec:conclusion}

In this study, a last-place memory rule with a prepaid loss account is developed for LLM-based coding agents.
The LLM first works without memory, and a record of an earlier issue is read in a clean context only after all memory-free attempts have failed the tests.
Every extra attempt is paid from an account that covers its cost cap and its worst-case harm until a person or hidden tests have assessed it.
Four properties of the rule are proved, three of them for any record.
A solution that has passed the tests is never replaced by a record.
For an agent that would have retried, a gain of the record over a retry can be identified, before attempt costs and with correct assessments, without a control attempt.
While the budget lasts and no issue affects another, an oracle selector that makes only one of the same two attempts gains at most the cost of one attempt per failed issue over making both, apart from errors of the verifier.
The net loss of the last attempts stays within the budget in every run and for any record, as long as the assessments that arrive are correct, cost and harm stay within their limits and no issue affects another.

In the experiments on logged attempts, even an oracle selector stayed within its bound, and with correct assessments the net loss stayed within the budget.
With both LLMs, the rule brought a net gain over a second retry where the record contained the repair.
Read before the first attempt and without a verifier, an incorrect-patch record lowered the number of solved functions by \FNv{less.q4.no_check.solved.wrong-same|q4.no_check.solved_alone}\% and \FNv{less.q1.no_check.solved.wrong-same|q1.no_check.solved_alone}\%, whereas no solved function was lost in the last place.
On MBPP+, the last attempt of the larger LLM with a record that contains the repair solved \FNv{times.c4.beside.right.rescued|c4.own_retry.rescued} times as many failed functions as a retry, and its net gain over a second retry was \FN{up.confirm.named.F1} solved functions per failed function.
The rule had a higher net reward than all learned policies with one attempt per issue in all ten settings, by up to \FNv{down.choosers.ordinary.share_050.first_form.minus_order_one_account} solved issues per stream, without any training.
Learned policies with up to two attempts had a higher net reward than the rule in at most three settings.
When all records contained incorrect patches that pass the tests, the account lowered the maximum net loss relative to one retry per issue by \FNv{less.neg.wide.deceiving.share_000.one_account.lowest|neg.replay.deceiving.share_000.lowest_no_account}\%, from \FNv{down.replay.deceiving.share_000.lowest_no_account} to \FNv{down.wide.deceiving.share_000.one_account.lowest} solved issues with a budget of 5.
The gain is limited as well.
For the smaller LLM, a record that only describes the fault had no significant net gain over a second retry, and the net reward with an incorrect-patch record was \FNv{down.confirm.named.F2.then.0} lower than with this retry.
With correct records, the last place itself gave no significant net gain over reading the same record before the retry.
The study thus solves the problem of an unbounded loss through memory, under the conditions above, and it leaves open how much real records add.

Future work will focus on this open question.
In \FNv{public.records.repositories} public projects, an earlier change rarely contained the repair, so records of real projects, with their discussions and reviews, have to be tested in the last place.
Agents should then work under the accounts while they run, with assessments that are delayed or missing.
Larger LLMs of other families and issues without a failing test should be included, together with tests that reproduce the issue.
Where attempts are expensive, a learned policy inside the last place should also be studied, since the bound on the loss holds for every selection rule.
In this way, memory can add solutions within a preset loss limit, without learning beforehand which records to trust.

\section*{Declarations}

\subsection*{Conflict of Interest}

The author declares that there is no conflict of interest.

\subsection*{Ethics and Generative-AI Use Disclosure}

The study evaluates publicly released open-weight language models on public benchmarks, with faults and records constructed for this study.
No human subjects are involved, and the forum questions and project histories are public.
The ideas, the method and the experiments of this study were designed by the author and continue the author's earlier work, and all decisions belong to the author.
Large language models were used in two declared roles: as the \emph{objects} of the study, and as assistants in carrying out the research and in preparing the manuscript, under the author's direction and review.
All reported results were produced by executable programs.

\subsection*{Data Availability}

The functions were taken from the public sets HumanEvalFix \cite{muennighoff2023octopack} and MBPP+ \cite{austin2021program, liu2023evalplus}, and the larger set of hidden tests from EvalPlus \cite{liu2023evalplus}.
The published runs belong to SWE-bench Verified \cite{jimenez2024swebench, silva2026latent}, to the collections of SWE-rebench \cite{badertdinov2025rebench, badertdinov2026interpreting}, to SkillsBench \cite{li2026skillsbench} and to a study on added context \cite{ehsani2025hierarchical} with bugs of BugsInPy \cite{widyasari2020bugsinpy}.
The duplicate questions were taken from twelve forums of the public collection CQADupStack \cite{hoogeveen2015cqadupstack}, in the layout of the retrieval benchmark BEIR \cite{thakur2021beir}.
The repairs and their earlier changes were read from the public histories of \FNv{public.records.repositories} Python projects.
The replay data of an earlier preprint of the author \cite{iscan2026remember}, available at \url{https://github.com/PhiniteLab/codex-issue-memory}, were examined, but no result of this paper is computed from them.
The injected faults, the constructed records and the attempts of the two LLMs were generated for this study.

\subsection*{Code Availability}

The code, the formal proofs and the data behind the tables are kept in the author's project repository, which was not public when this paper was prepared.

\subsection*{Relation to Earlier Preprints}

This study addresses the same question as three earlier preprints of the author \cite{iscan2026feedback, iscan2026remember, iscan2026pythalab}, with a different method and a different evaluation.
The differences are described in Section~\ref{sec:introduction}.
\FloatBarrier
\printbibliography[title={References}]

\appendix
\setcounter{table}{0}
\setcounter{figure}{0}
\renewcommand{\thetable}{A\arabic{table}}
\renewcommand{\thefigure}{A\arabic{figure}}
\renewcommand{\theHtable}{A\arabic{table}}
\renewcommand{\theHfigure}{A\arabic{figure}}

\part*{APPENDICES}

\section{Full statements and proofs}\label{app:proofs}

This appendix gives the exact statements behind the properties P1 to P4 of Table~\ref{tab:properties}, the further statements that the paper uses, and all proofs.
The statements were also proved in the programming language Lean, with the differences named in Appendix~\ref{app:lean}.

\subsection{Accepted solutions and identifiable gain}\label{app:proof-issue}

Two assumptions are made.

\begin{assumption}[Separation]\label{ass:separation}
On every issue, the memory-free solution and the result of its tests are the same whether or not a record is read for that issue, and whichever record it is.
\end{assumption}

\begin{assumption}[Bounded harm]\label{ass:harm}
A last attempt that is returned has a reward of at least $-M$.
\end{assumption}

The memory-free solution may depend on everything that was returned on earlier issues.
The comparison is therefore made in the same state of the code, of the agent and of the account of the retries.

\begin{proposition}[Preservation of accepted solutions]\label{thm:place}
Let Assumptions~\ref{ass:separation} and~\ref{ass:harm} hold.
Then $x_i=o_i$ on every issue with $S_i=1$.
For every collection of records, every rule that selects $s_i$ from everything that is settled before issue $i$, from issue $i$ and its failed memory-free solution, and from random draws of its own, and every $n\ge1$,
\begin{equation}\label{eq:floor-place}
\sum_{i=1}^{n}x_i\ \ge\ \sum_{i=1}^{n}o_i-G_n-M\,H_n,
\qquad
G_n=\sum_{i=1}^{n}h_i\,\ind\{\text{memory-free solution correct}\},
\quad
H_n=\sum_{i=1}^{n}h_i .
\end{equation}
The bound is attained for every memory-free plan and every rule, because equality holds for every $n$ when every last attempt is accepted and has the reward $-M$.
\end{proposition}

The number of last attempts that are returned is denoted by $H_n$, and the number of those that replace a correct memory-free solution by $G_n$.

\begin{proof}
If $h_i=0$, then $x_i=o_i$ by Equation~\eqref{eq:result}.
This is the case whenever $S_i=1$, which proves the first claim.
Let $g_i=1$ if the memory-free solution of issue $i$ is correct, and $g_i=0$ otherwise.
If $h_i=1$, the memory-free solution has been rejected, so it has the reward $o_i=g_i$, and $x_i=y_i$.
Both cases are contained in
\begin{equation}\label{eq:app-effect}
x_i-o_i=h_i\,(y_i-g_i).
\end{equation}
Assumption~\ref{ass:harm} gives $y_i\ge-M$ whenever $h_i=1$, so every term is at least $-h_i\,(M+g_i)$.
A sum over the issues gives Equation~\eqref{eq:floor-place}.
The records, the rule and $Q_i$ enter only through $h_i$, and none of their properties is used.
Assumption~\ref{ass:separation} makes $o_i$ the reward that the memory-free plan alone obtains on issue $i$.
If every last attempt is accepted and has the reward $-M$, each term equals $-h_i\,(M+g_i)$, and equality holds for every $n$.
\end{proof}

For property P2, a gain over the memory-free plan is termed \emph{identified} when it holds for every test result and every reward that a retry which was not made could have had.

\begin{proposition}[Identifiable gain]\label{prop:opposite}
Let Assumption~\ref{ass:separation} hold on issues on which the solution of the baseline procedure has been rejected.
Let the memory-free plan make one retry on each of them, at a cost $e'\ge0$ that does not depend on who makes it, and let the assessments be correct.
\begin{enumerate}
\item[(a)] Let this retry have been made and have failed.
A last attempt at the cost $e$ that is assessed as correct and replaces a solution that is assessed as incorrect then has the identified gain $1-e$.
\item[(b)] If a policy has paid $\bar e\ge0$ on an issue for attempts with records and has not made the retry, at most $e'-\bar e$ of gain is identified on this issue.
\item[(c)] Let a policy read the record first, return the attempt with the record when it is accepted, and make the retry when, and only when, that attempt fails.
Let every attempt, the retry included, have the same cost $e\ge0$, and let every accepted attempt with a record be assessed and have a reward of 1 when correct and of $-L$ when incorrect.
Let $n_{\mathrm{w}}$ of them be incorrect, and let $n_{\mathrm{f}}$ attempts with records have failed.
For a budget $B\ge0$, the net loss relative to the memory-free plan is then at most $B$ for all test results and rewards that the retries which were not made could have had if and only if
\begin{equation}\label{eq:opposite}
(1+L)\,n_{\mathrm{w}}+e\,n_{\mathrm{f}}\le B .
\end{equation}
\end{enumerate}
\end{proposition}

At equal costs, part~(b) leaves no identified gain to a record that is read instead of the retry.
A correct attempt with the record does not occur in Condition~\eqref{eq:opposite}, because the retry that it replaced may have been correct as well.
An account that has to keep its budget can therefore credit nothing for it in this record-first order, whereas part~(a) allows the credit in the last place.
If the replaced retry is made and assessed as well, the reward difference of the attempt with the record is known, and an account can keep its budget in the record-first order too (Theorem~\ref{thm:account}).
This difference between the orders exists only when assessments are correct, and only for an agent that would have retried.
The identified part of a gain is the smallest advantage over a baseline that the data leave open \cite{petrik2016safe}.

\begin{proof}
For part~(a), the failed retry is paid on both sides.
The memory-free plan leaves the replaced solution, which is incorrect and flagged as failed, so its reward is 0.
With the last attempt, a solution with a reward of 1 is left, and $e$ more is paid.
The difference $1-e$ contains nothing that was not observed.

For part~(b), the retry that was not made may have been accepted and correct.
This changes neither the solution that the policy has nor the costs that it has paid.
The memory-free plan then has a net reward of $1-e'$ and the policy one of at most $1-\bar e$, so the gain is at most $e'-\bar e$.

For part~(c), the policy does not see the retries that were not made, so it acts in the same way whatever they would have been.
If the attempt with the record fails, both sides make the same retry, and the policy has paid $e$ more.
If it is accepted and has the reward $y$, the net reward of the policy is $y-e$ and that of the memory-free plan $r-e$, where $r\le1$ is the reward that the retry would have left.
The loss on this issue is $r-y\le1-y$, with equality when the retry would have been accepted and correct.
This can hold on all these issues at once, so the largest loss is the sum of $1-y$ over the accepted attempts and of $e$ over the failed ones.
A correct attempt adds 0 to it and an incorrect one $1+L$.
\end{proof}

\subsection{Source selection and net gain}\label{app:proof-choice}

For property P3, one issue is considered on which the solution of the baseline procedure has been rejected.
The reward of this solution is denoted by $b\in\{0,1\}$, with $b=1$ for a correct solution that was rejected.
For the retry, the result of the tests is denoted by $Q'$, the reward by $y'$ and the cost by $e'\ge0$.
The same quantities of the attempt with the record are denoted by $Q$, $y$ and $e\ge0$.
After the attempt with the record alone, the solution that is left has the reward $k=Q\,y+(1-Q)\,b$.
The net rewards of three policies are
\begin{equation}\label{eq:three}
\begin{aligned}
O&=Q'y'+(1-Q')\,b-e' && \text{retry only},\\
R&=k-e && \text{record only},\\
A&=Q'y'+(1-Q')\,k-e'-(1-Q')\,e && \text{retry, then record}.
\end{aligned}
\end{equation}

\begin{theorem}[Bounded gain of source selection]\label{thm:nochoice}
Let the retry be the same attempt in $O$ and $A$, and let the attempt with the record be the same in $R$ and $A$.
Then $A-O=(1-Q')(k-b-e)$ and $A-R=Q'(y'-k+e)-e'$, and
\begin{equation}\label{eq:nochoice}
A\ \ge\ \max(O,R)-\max(e',e)-\delta,
\qquad
\delta=Q'\max(k-y',0)+(1-Q')\,Q\max(b-y,0).
\end{equation}
The bound is attained for all values of the costs.
If every accepted attempt is correct, then $\delta=0$.
\end{theorem}

A selector that makes only one of the two attempts obtains $O$ or $R$, so Equation~\eqref{eq:select} follows.
The two terms of $\delta$ are losses through false acceptances.
In the first, an incorrect retry is accepted and takes the place of a better solution, and in the second, an incorrect attempt with the record is accepted after the retry has failed.
The two attempts may depend on each other in any way.
A record that is selected with the help of the failed retry is not covered, because the attempt with it is then not the same in $R$ and $A$.

\begin{proof}
If the retry is accepted, $O$ and $A$ both equal $y'-e'$.
If it fails, $O=b-e'$ and $A=k-e'-e$.
This gives the first identity.
If the retry fails, $A-R=(k-e'-e)-(k-e)=-e'$.
If it is accepted, $A-R=y'-e'-k+e$.
This gives the second identity.

By definition, $k-b=Q\,(y-b)\ge-Q\max(b-y,0)$.
Since $e\ge0$, the two identities give
\[
A-O\ \ge\ -e-(1-Q')\,Q\max(b-y,0),
\qquad
A-R\ \ge\ -e'-Q'\max(k-y',0).
\]
Neither right-hand side is below $-\max(e',e)-\delta$, which proves Equation~\eqref{eq:nochoice}.
If every accepted attempt is correct, then $y'=1\ge k$ whenever $Q'=1$, and $y=1\ge b$ whenever $Q=1$, so $\delta=0$.
If both attempts fail, then $O=b-e'$, $R=b-e$, $A=b-e'-e$ and $\delta=0$, so equality holds.
\end{proof}

\begin{corollary}[Cumulative bound on source selection]\label{cor:chooser}
On each of $n$ failed issues, let a record be selected and let both accounts cover an attempt.
Let a selector make one of the two attempts, the retry or the one with the record, with any knowledge, including the outcomes of both.
Let the solution of the baseline procedure, the two attempts of an issue, and their test results, rewards and costs not depend on earlier choices, and let neither attempt depend on whether the other one is made.
Then the total net reward of the selector exceeds that of Algorithm~\ref{alg:extra} by at most $\sum_{i\le n}\bigl(\max(e'_i,e_i)+\delta_i\bigr)$.
\end{corollary}

\begin{proof}
On issue $i$ the selector obtains $O_i$ or $R_i$, and hence at most $\max(O_i,R_i)$.
The algorithm obtains $A_i$, because both accounts cover an attempt and a record is selected.
By the last condition, the failed solution and the two attempts are the same on both sides.
Theorem~\ref{thm:nochoice} therefore applies to every issue, and a sum gives the claim.
\end{proof}

The condition on earlier choices is needed.
A record may exist only because an attempt with a record was made on an earlier issue.
A selector that made this attempt can later have a net gain of a whole solved issue over the algorithm.

\begin{corollary}[Bound for arbitrary policies]\label{cor:any}
Let $m$ attempts be given for a failed issue, each the same in every policy and with a cost of at least 0, and let a fixed order make them one after another until one is accepted.
Let a policy make any of them, in any order, stop at any time, with any knowledge, and end with the failed solution or with an attempt that it made and that was accepted.
Then its net reward exceeds that of the fixed order by at most the sum of the costs of the attempts that it did not make, plus the amount, if any, by which the reward of the final solution of the fixed order is below that of the final solution of the policy.
If every accepted attempt is correct, this amount is 0.
Whichever attempts the policy makes, the bound is attained when all $m$ attempts fail.
\end{corollary}
For $m=2$, it also covers a policy that makes neither attempt, whose net gain over the fixed order is at most $e'+e$ when every accepted attempt is correct.

\begin{proof}
Let $r$ be the reward of the first attempt of the fixed order that is accepted, or $b$ if none is.
The cost of attempt $j$ is denoted by $e_j$.
The fixed order has the reward $r$ and pays at most the sum of all costs.
A policy that makes the attempts in a set $\mathcal{K}$ pays their costs and has some reward $w$ at the end.
Its net gain over the fixed order is therefore at most $w-r+\sum_{j\notin\mathcal{K}}e_j$, and $w-r\le\max(w-r,0)$.
If every accepted attempt is correct and one is accepted, then $r=1\ge w$.
If none is accepted, the policy can only end with the failed solution, so $w=b=r$.
When all attempts fail, the fixed order pays all costs and the policy only those of $\mathcal{K}$, so the bound is attained.
\end{proof}

To compare the two orders, let $F$ be the net reward of the \emph{record-first order}, in which the record is read first and the retry is made only when that attempt fails.
For the same two attempts,
\begin{equation}\label{eq:order}
F-A=Q\,e'-Q'\,e+Q\,Q'\,(y-y').
\end{equation}
The record-first order has the reward $Qy+(1-Q)\,(Q'y'+(1-Q')\,b)$ and the cost $e+(1-Q)\,e'$.
The last-place order has the reward $Q'y'+(1-Q')\,(Qy+(1-Q)\,b)$ and the cost $e'+(1-Q')\,e$.
The rewards differ only when both attempts are accepted, and then by $y-y'$, and the costs differ by $Q'e-Qe'$.
Without false acceptances, two accepted attempts have the same reward, so the net gain of the record-first order over the last-place order is at most the cost $e'$ of one retry per failed issue.
The mean of this net gain is $e'\,\Prob(Q=1)-e\,\Prob(Q'=1)$.
When both probabilities are positive, it is positive exactly when the attempt with the record has the lower cost per probability of acceptance.
This is the known rule for a series of tests that ends at the first success \cite{unluyurt2025sequential}.

\begin{proposition}[Net gain of the last attempt]\label{prop:worth}
On issues whose memory-free plan has failed and on which a last attempt is made, let this attempt be correct and accepted with probability $q$, and incorrect and accepted with probability $u$.
Let $f$ be the probability that the rejected memory-free solution was correct, given that the last attempt is accepted, with $f=0$ for $q+u=0$, and let an incorrect attempt that is accepted have a mean reward of $-L$.
Then the mean of $x-o$ minus the cost $e$ of the last attempt, termed its \emph{net gain} over the memory-free plan, is
\begin{equation}\label{eq:worth}
V=q-L\,u-f\,(q+u)-e .
\end{equation}
Let $V_1$ and $V_0$ be this net gain for a correct and for an incorrect record, and let the record be correct with probability $p$.
For $V_0<0<V_1$, the last attempt has a positive net gain if and only if $p>\dfrac{-V_0}{V_1-V_0}$.
\end{proposition}
For $V_0\ge0$ and $V_1\ge0$, the net gain is never negative, whatever $p$ is.

\begin{proof}
All probabilities and means are conditional on the failure of the memory-free plan and on a last attempt being made.
The attempt is returned exactly when it is accepted, so $x-o=Q\,(y-g)$ by Equation~\eqref{eq:app-effect}, where $g=1$ if the rejected memory-free solution was correct and $g=0$ otherwise.
The mean of $Q\,y$ is $q-L\,u$, and the mean of $Q\,g$ is $f\,(q+u)$.
Subtracting the cost gives Equation~\eqref{eq:worth}.
A record that is correct with probability $p$ gives the mean $V_0+p\,(V_1-V_0)$, which is positive exactly for $p>-V_0/(V_1-V_0)$.
\end{proof}

\subsection{Prepaid account}\label{app:proof-account}\label{app:account-details}

The account of a source is described by its available balance $U_t$, by the cumulative net gain $N_t$ of the attempts that it has paid for, and by the uncovered loss $Z_t$.
In $N_t$ every attempt is measured relative to the solution that it replaced and net of attempt costs.
At the start, $U_0=B\ge0$ and $N_0=Z_0=0$.
The attempts that are being made are collected in $\mathcal{O}_t$, each with its cost cap $c$ and its reserve $a$.
Those that were returned are collected in $\mathcal{P}_t$, each with its true reward difference $d$ and the amount $\ell$ that is credited at present.
Both collections are empty at the start.
The positive part of a number is denoted by $(r)^{+}=\max(r,0)$.

The steps that can change the account are listed in Table~\ref{tab:steps}, with the cost $e$ of an attempt and harm $z$ outside its solution.
They occur in any order and for any number of concurrent attempts.
An attempt enters $\mathcal{O}$ as $(c,a)$ and leaves it when it ends.
If it is returned, it enters $\mathcal{P}$ as $(d,-a)$.
An assessment replaces the credit $\ell$ by a new credit $\ell'$, downwards only as far as the available balance allows.
The new credit need not be the true reward difference $d$, so assessments that are incorrect, repeated or withdrawn are included.

\begin{table}[!htbp]
\caption{Steps of the account.}\label{tab:steps}
\centering
\setlength{\tabcolsep}{4pt}
\footnotesize
\begin{tabular}{@{}l l l l l@{}}
\toprule
\hd{Step} & \hd{Condition} & \hd{Added to} $U$ & \hd{Added to} $N$ & \hd{Added to} $Z$ \\
\midrule
Start of an attempt & $c,a\ge0$, $c+a\le U$ & $-(c+a)$ & 0 & 0 \\
Attempt not returned & attempt in $\mathcal{O}$ & $(c-e)^{+}+a$ & $-e$ & $(e-c)^{+}$ \\
Attempt returned & attempt in $\mathcal{O}$ & $(c-e)^{+}$ & $d-e$ & $(e-c)^{+}+(-a-d)^{+}$ \\
Assessment & attempt in $\mathcal{P}$, $\ell-\ell'\le U$ & $\ell'-\ell$ & 0 & $(\ell'-d)^{+}-(\ell-d)^{+}$ \\
Harm outside the solution & $z\ge0$ & 0 & $-z$ & $z$ \\
\bottomrule
\end{tabular}
\end{table}

\begin{theorem}[Bounded net loss in every run]\label{thm:account}
Let an account be opened with a budget $B\ge0$ and change only by the steps of Table~\ref{tab:steps}.
Then for every record, every selection rule, any number of concurrent attempts, and assessments that are delayed, missing or incorrect,
\begin{equation}\label{eq:account}
N_t\ \ge\ -B-Z_t\qquad\text{at every time }t .
\end{equation}
For every cap $c\ge0$, every reserve $a\ge0$ and every $n$, an account opened with $B=n(c+a)$ attains this bound with $n$ attempts that are returned and $Z_t=0$.
\end{theorem}

The uncovered loss $Z_t$ consists of cost above the cap, harm beyond the reserve, harm outside the solution, and credit above the true reward difference.
Property P4 is the case $Z_t=0$.
In the last place with $a=1+M$, it holds under Assumptions~\ref{ass:separation} and~\ref{ass:harm} and three conditions.
Costs stay within the cap, no attempt does harm outside its solution, and every assessment that arrives is correct.
A replaced solution that is not assessed is counted as correct.
The reward difference of a last attempt that is returned is $d=y-g$ by Equation~\eqref{eq:app-effect}, so $d\ge-(1+M)=-a$, and counting a replaced solution as correct can only lower the credit.
For a retry that is returned, $d\ge-(1+L)\ge-a$ holds as well.

\begin{lemma}[Balance of the account]\label{lem:level}
Let the amount on hold be $T_t=\sum_{(c,a)\in\mathcal{O}_t}(c+a)+\sum_{(d,\ell)\in\mathcal{P}_t}(d-\ell)^{+}$.
At every time $t$, $U_t\ge0$, $T_t\ge0$ and
\begin{equation}\label{eq:app-level}
U_t+T_t=B+N_t+Z_t .
\end{equation}
\end{lemma}

\begin{proof}
At the start both sides of Equation~\eqref{eq:app-level} equal $B$.
It remains to show that every step adds the same amount to both sides, by the identity $(r)^{+}-(-r)^{+}=r$.
The start of an attempt moves $c+a$ from $U$ to $T$.
When an attempt ends without being returned, $c+a$ leaves $T$, and the identity with $r=c-e$ gives
\[
(c-e)^{+}+a-(c+a)=-e+(e-c)^{+}.
\]
When an attempt is returned, $c+a$ leaves $T$ and $(d+a)^{+}$ enters it, and the identity with $r=c-e$ and with $r=d+a$ gives
\[
(c-e)^{+}-(c+a)+(d+a)^{+}=(d-e)+(e-c)^{+}+(-a-d)^{+}.
\]
An assessment changes one term of $T$ from $(d-\ell)^{+}$ to $(d-\ell')^{+}$, and the identity with $r=d-\ell$ and with $r=d-\ell'$ gives
\[
(\ell'-\ell)+(d-\ell')^{+}-(d-\ell)^{+}=(\ell'-d)^{+}-(\ell-d)^{+}.
\]
In all three cases, the left-hand side is added to $U+T$ and the right-hand side to $N+Z$.
Harm outside the solution adds $-z+z=0$ to the right-hand side.
The available balance is lowered only by a start and by an assessment, and the condition of each keeps it at or above 0.
Caps, reserves and positive parts are at least 0, and hence $T_t\ge0$.
\end{proof}

\begin{proof}[Proof of Theorem~\ref{thm:account}]
The left-hand side of Equation~\eqref{eq:app-level} is at least 0, which gives Equation~\eqref{eq:account}.
For the second claim, let $n$ attempts be made one after another, each with the cost $e=c$, returned, and with the reward difference $d=-a$.
Each of them lowers $U$ and $N$ by $c+a$ and adds nothing to $Z$.
The available balance before the $j$th attempt is $(n-j+1)(c+a)\ge c+a$, so every start is allowed.
After $n$ attempts, $N=-n(c+a)=-B$ and $Z=0$.
\end{proof}

Every step belongs to one account, and no amount is moved between accounts.
Equation~\eqref{eq:account} therefore holds for each account, and a sum gives the bound for several accounts together, with the sums of their budgets and of their uncovered losses $Z_t$.

A \emph{memory-free step} is the end of the baseline procedure on an issue, the request for a retry, the end of this retry, or an assessment of it.
The \emph{memory-free side} consists of the solution of the baseline procedure and the retry that would be added to it on every issue, with their test results, rewards, costs and harm outside the solution.
The assessments of the retries and the order of the memory-free steps belong to it as well.
The net reward of the last-place rule, a plan or a procedure is the reward of the solutions that it has left so far, minus the costs of its finished attempts and the harm outside its solutions.

\begin{corollary}[Two reference agents]\label{cor:references}
Let Assumption~\ref{ass:separation} hold.
Let $B$ and $Z_t$ belong to the account of the records, and $B_{\mathsf{o}}$ and $Z^{\mathsf{o}}_t$ to that of the retries, with $B_{\mathsf{o}}=Z^{\mathsf{o}}_t=0$ where no retry is added.
\begin{enumerate}
\item[(a)] At every time, the net reward of the last-place rule is at least that of its memory-free plans minus $B+Z_t$, and at least that of its baseline procedure minus $B_{\mathsf{o}}+B+Z^{\mathsf{o}}_t+Z_t$.
Both references are taken in the states of the code, of the agent and of the account of the retries that the last-place rule has reached.
\item[(b)] If nothing that is made or returned with a record, on this issue or on any other, changes the memory-free side, the first reference in (a) is the same rule with an empty store, compared after the same memory-free steps.
\item[(c)] If, in addition, no retry and no new flag on a rejected solution changes the solution of the baseline procedure on any other issue, or its reward, cost or harm, the second reference in (a) is the existing agent without the stored records, compared after the same steps of the baseline procedure.
A rejected solution of this agent that is incorrect is counted with a reward of 0.
\end{enumerate}
\end{corollary}

For $Z_t=Z^{\mathsf{o}}_t=0$, the loss is thus at most $B$ where only the records are added, and at most $B_{\mathsf{o}}+B$ where a retry is added as well.
The conditions of (b) and (c) hold, for example, when the issues are run one after another from their saved states of the code, the agent carries nothing from one to the next, and the assessments follow a schedule that is counted in memory-free steps.
In deployment, an incorrect solution that stays in the code can impair the memory-free solution of every later issue, and only part (a) is claimed.
Retries that the existing agent already makes belong to the baseline procedure, because no budget bounds the loss when an account refuses them.
The costs of selecting a record, of the assessments and of a verifier that the user does not already run are not included.

\begin{proof}
For part (a), at most one extra attempt replaces the solution of the baseline procedure on an issue.
If the retry is accepted, no last attempt is made.
If it fails, is refused or is not part of the plan, only the last attempt can replace this solution.
The reward differences of both are measured relative to the same solution, and the cost of the baseline procedure is the same on both sides.
The cumulative net gains of the two accounts therefore add up to the difference between the last-place rule and its baseline procedure, issue by issue and at every time.
The cumulative net gain of the records alone is the difference between the last-place rule and its memory-free plans, which by Assumption~\ref{ass:separation} do not depend on the record of their issue.
Theorem~\ref{thm:account} for the account of the records gives the first bound, and its sum over both accounts gives the second.

For part (b), the memory-free side is the same in the last-place rule and in the last-place rule with an empty store.
By induction over the memory-free steps, the available balance of the account of the retries is then the same in both, so the same retries are admitted.
The memory-free solutions of the last-place rule are thus the solutions of the last-place rule with an empty store.

For part (c), the last-place rule with an empty store can still make retries and flag rejected solutions.
Under the conditions, neither changes the solution of the baseline procedure on another issue, so this solution is that of the existing agent without the stored records.
This agent may return rejected incorrect solutions without a flag, and counting them as 0 can only raise the reference.
The bound therefore also holds against this agent.
\end{proof}

The cost of the assessments can be charged to the account that pays for the attempts.
Let the assessments of an attempt that is returned and of the solution that it replaced cost at most $v$ together.
Then $c+v$ is deducted instead of $c$, and $v$ is charged with the cost of the attempt when it is returned.
To the account this is an attempt with a higher cost, so Equation~\eqref{eq:account} holds for the cumulative net gain after the cost of the assessments, and the budget is used up sooner.
In all numbers of this paper $v=0$.

The last place can have several sources in a fixed order, each with an account of its own.
No further source is used once a last attempt has been made, so at most one extra attempt still replaces the solution of the baseline procedure on an issue.
The proof of Corollary~\ref{cor:references} then applies with the sums of the cumulative net gains, of the budgets and of the uncovered losses $Z_t$ of the sources in the place of those of the records.
Part (b) then has its condition for every last attempt, and its reference is the rule that makes none.

As a second source, a further memory-free attempt can be made in a clean context when no record is selected or when the account of the records does not cover an attempt.
Its account has the budget $B_{\mathsf{f}}$, and the attempt is tested, charged and returned in the same way as an attempt with a record.
In Equation~\eqref{eq:result} and in Assumption~\ref{ass:separation} it counts as an attempt with a blank record.
With this option, $B+B_{\mathsf{f}}$ takes the place of $B$ in the bounds.
Relative to the rule without the option, the loss is not bounded by $B_{\mathsf{f}}$, because an assessment of a memory-free last attempt can delay an assessment of an attempt with a record and so keep the records suspended.

The budget has to end the use of a harmful source, but not that of a helpful one by chance.
The \emph{history} of an attempt consists of everything that is settled before it is requested, with the true reward differences of all earlier attempts, assessed or not.

\begin{proposition}[Budget size]\label{prop:budget}
Let the attempts of a source be made one at a time, all with the cap $c$ and the reserve $a$.
Whenever an attempt is requested, let at most $K$ earlier attempts that were returned be without an assessment, which may be delayed or missing.
Let costs stay within the cap, let reward differences lie in $[-a,1]$, and let every credit equal the true reward difference once its assessment has arrived.
Let $X=d-e$ be the net gain of an attempt that is made, with $d=0$ if it is not returned.
For some $\theta>0$, which plays the role of the adjustment coefficient in ruin theory, let every attempt that is made satisfy $\E[\exp(-\theta X)]\le1$ given its history.
Then an account opened with
\begin{equation}\label{eq:budget}
B=(c+a)+K(1+a)+\frac{\ln(1/\delta_B)}{\theta},
\qquad 0<\delta_B<1,
\end{equation}
ever refuses an attempt with probability at most $\delta_B$.
\end{proposition}

For $K=0$ this is the classical inequality of Lundberg on the ruin of an insurer.
As an example, let the cost be 0.02, the cap 0.05 and $L=M=1$, and let the replaced solution be incorrect and assessed at once with the attempt.
For records whose attempts are correct in three of ten cases and falsely accepted in one of twenty, an account with a budget of 5 then refuses an attempt within 130 uses with a probability of 0.005.
Where the replaced solution is not assessed, a correct attempt is credited with nothing, and even a useful source is suspended in the end.

The proof uses Ville's inequality \cite{howard2020time}.
A nonnegative sequence is termed a \emph{supermartingale} if each term is determined by its history and the mean of the next term, given this history, is at most the term itself.

\begin{lemma}[Ville]\label{lem:ville}
Let $W_0,W_1,\ldots$ be a nonnegative supermartingale for the filtration $\mathcal{F}_0\subseteq\mathcal{F}_1\subseteq\cdots$, with $\E[W_0]\le1$.
Then the probability that $W_n\ge1/\eta$ for some $n$ is at most $\eta$, for every $\eta>0$.
\end{lemma}

\begin{proof}
For a fixed $m$, let $\tau$ be the smallest $n\le m$ with $W_n\ge1/\eta$, or $m$ if there is none.
The history $\mathcal{F}_n$ determines whether $\tau>n$, so for every $n<m$
\[
\E\bigl[W_{\min(n+1,\tau)}-W_{\min(n,\tau)}\bigr]
=\E\bigl[\ind\{\tau>n\}\,\bigl(\E[W_{n+1}\mid\mathcal{F}_n]-W_n\bigr)\bigr]\le0 .
\]
A sum over $n<m$ gives $\E[W_\tau]\le\E[W_0]\le1$.
If the level $1/\eta$ is reached by time $m$, then $W_\tau\ge1/\eta$, which by the inequality of Markov has probability at most $\eta$.
These events grow with $m$, and their union is the event of the lemma, so the bound is kept in the limit.
\end{proof}

\begin{proof}[Proof of Proposition~\ref{prop:budget}]
The requested attempts are numbered $j=1,2,\ldots$, and $X_j$ is the net gain of the $j$th.
From the first refusal on, and where no further attempt is requested, $X_j$ is set to 0.
Let $\mathcal{F}_j$ be the history of attempt $j+1$, or the whole run if this attempt is never requested.
It contains $X_1,\ldots,X_j$, and it determines whether attempt $j+1$ is made, because the available balance is settled before the attempt is requested.
Costs are at most $c$ and reward differences at least $-a$, so $X_j\ge-(c+a)$, and the exponentials below are bounded.

Let attempt $n+1$ be requested and no earlier one be refused.
Costs stay within the cap, reward differences are at least $-a$, and a credit is either $-a$ or the true reward difference.
Only harm outside the solution can therefore enter $Z_t$, and it leaves $N_t+Z_t$ unchanged.
Hence $N_t+Z_t=\sum_{j\le n}X_j$.
No attempt is being made at this time.
An attempt that is returned and not assessed adds $d+a\le1+a$ to $T_t$, and every other attempt adds 0, so $T_t\le K(1+a)$.
Lemma~\ref{lem:level} gives
\begin{equation}\label{eq:app-free}
U_t\ \ge\ B+\sum_{j=1}^{n}X_j-K(1+a).
\end{equation}

Now let attempt $n+1$ be the first that is refused, so that $U_t<c+a$.
Equations~\eqref{eq:budget} and~\eqref{eq:app-free} then give $\sum_{j\le n}X_j<-\ln(1/\delta_B)/\theta$.
The sequence $W_n=\exp\bigl(-\theta\sum_{j\le n}X_j\bigr)$ is therefore above $1/\delta_B$ at this $n$.

The sequence starts at $W_0=1$, and $W_n$ is nonnegative and determined by $\mathcal{F}_n$.
Given $\mathcal{F}_n$, the next factor $\exp(-\theta X_{n+1})$ has a mean of at most 1, by the condition of the proposition where attempt $n+1$ is made and because $X_{n+1}=0$ where it is not.
The sequence is thus a supermartingale, and Lemma~\ref{lem:ville} with $\eta=\delta_B$ gives the claim.
\end{proof}

\subsection{Formal verification}\label{app:lean}

The statements were also proved in Lean \cite{demoura2021lean} with its library Mathlib \cite{themathlibcommunity2020lean}, and these proofs were checked by the kernel of Lean.
A formal version exists for every theorem, proposition, corollary and lemma above, for Equation~\eqref{eq:order}, for the sum over several accounts and for several sources in the last place.
The statements on the gate in Appendix~\ref{app:gate}, the charge for the cost of assessments and the examples have no formal version.
The formal versions assume that Assumptions~\ref{ass:separation} and~\ref{ass:harm} hold, that the last-place rule changes its state only by Algorithm~\ref{alg:extra} and the steps of Table~\ref{tab:steps}, that the compared policies receive the same attempts, and that assessments are correct where a statement says so.
The kernel checks neither these assumptions nor whether a formal statement says the same as the sentence of the paper.
The known differences are the following.
The formal version of Proposition~\ref{thm:place} requires the bound $-M$ on every last attempt, also on one that is not returned, and it covers random draws of the rule only for each fixed outcome of them.
That the bound of Theorem~\ref{thm:nochoice} is attained for all values of the costs is formal through Corollary~\ref{cor:any} with two attempts that fail.
The formal version of Proposition~\ref{prop:worth} covers finitely many outcomes and a loss of exactly $L$.
It takes the mean over correct and incorrect records as a definition, and its condition on $p$ is written in odds, for $p<1$ and for a net gain of at least 0.
In the formal version of Lemma~\ref{lem:level}, an amount may also be discarded, so it is an inequality.
The formal version of Corollary~\ref{cor:references} fixes the memory-free side beforehand, so part (a) is read with the memory-free side of the run at hand, and the conditions of (b) and (c) are assumed.
It leaves out the cost of the baseline procedure and charges harm that this procedure does outside its solution to the account of the retries.
It joins the end of the procedure and the request for a retry in one step.
The last step of part~(c), on rejected solutions without a flag, is proved only here.
The formal version of Proposition~\ref{prop:budget} requires the condition on $\theta$ also after a refusal and has no harm outside the solution.

\section{Selection of a record with a bounded error rate}\label{app:gate}

The optional gate of Section~\ref{subsec:naming} withholds a record whose estimated risk of being incorrect is too high.
It compares a risk score with a threshold that is calibrated on labeled events, and it bounds how often an incorrect record is selected.
No experiment on code used the gate, and it was evaluated on public forums only.
The letters below are local to this appendix, apart from the older records $\mathcal{M}_i$ of Section~\ref{sec:method}.

\subsection{Gate}\label{subsec:gate}

An event $i$ is one decision whether a record is selected.
It consists of a query, the older records $\mathcal{M}_i$ and labels that mark the correct records for this query.
The five records with the highest text similarity to the query are the candidates $c_{i,1},\ldots,c_{i,5}$, in decreasing order.
The similarity is the Okapi BM25 score \cite{robertson2009probabilistic} with the parameters 1.2 and 0.75, and its term statistics are those of $\mathcal{M}_i$ alone.
The label $\Hh_i$ is 1 when the first candidate $c_{i,1}$ is incorrect, and 0 otherwise.

A risk score $\rs_i\in[0,1]$ is meant to be larger where the first candidate is more probably incorrect.
Two scores are compared:
\begin{equation}\label{eq:scores}
\rH(\ev_i)=1-\ev_i^{(1)},
\qquad
\rL(\ev_i)=\sigma\bigl(w^{\top}\ev_i+w_0\bigr).
\end{equation}
The feature vector $\ev_i\in[0,1]^{11}$ is computed from the query and the older records, without any label, and its features are scaled to this range.
Its first feature $\ev_i^{(1)}$ is the similarity of the first candidate divided by the similarity of the query to itself, clipped at 1.
The second feature is the same quotient for the second candidate.
The next four are the difference of the two quotients, the ratio of the two similarities, the entropy of the five similarities, and the proportion of candidates with at least 0.8 of the highest similarity.
Three features measure the overlap of the query with the first candidate, in title words, in identifiers and in code.
The last two are the agreement with a ranking by titles alone and the length of the query on a logarithmic scale.

The \emph{similarity score} $\rH$ needs no training.
The \emph{learned score} $\rL$ is a logistic regression \cite{pedregosa2012scikit} with the logistic function $\sigma$.
Its weights $w$ and $w_0$ minimize the sum of the log losses of the labels $\Hh_i$ on a separate training set plus the penalty $\tfrac12\lVert w\rVert_2^2$, and they are then frozen.
A score that is undefined is set to 1.

An event is \emph{released} when $\rs_i<\thr$, and it is withheld otherwise.
The gate loss is 1 when an event is released and its first candidate is incorrect:
\begin{equation}\label{eq:gate}
\Lg_i(\thr)=\ind\{\rs_i<\thr\}\,\Hh_i,
\qquad
\thr\in[0,1].
\end{equation}
The threshold is calibrated on $\ncal$ labeled events outside the training set, for a level $\alphalev\in(0,1)$ that is fixed beforehand:
\begin{equation}\label{eq:crc}
\thrhat=\sup\Bigl\{\thr\in[0,1]:\ \frac{1}{\ncal+1}\Bigl(1+\sum_{i=1}^{\ncal}\Lg_i(\thr)\Bigr)\le\alphalev\Bigr\}.
\end{equation}
If no threshold fulfills the condition, which is the case exactly when $\ncal+1<1/\alphalev$, then $\thrhat=0$ and nothing is released.
At the level 0.05, a release thus needs at least 19 calibration events.
The comparison $\rs_i<\thr$ is strict, because the bound can fail for tied scores otherwise.

\subsection{Guarantee}\label{subsec:guarantee}

A selection is \emph{incorrect} when none of the selected records is correct.
The indicator $\FI_i$ is 1 for an incorrect selection at event $i$ and 0 otherwise, also when nothing is selected.

\begin{assumption}[Gate]\label{ass:gate}
(a)~The risk score is a fixed function that does not depend on which events serve for calibration and which for the test.
(b)~The pairs $(\rs_i,\Hh_i)$ of the $\ncal$ calibration events and of the test event $\ncal+1$ are exchangeable, given the training set.
(c)~Every selection at an event contains its first candidate.
(d)~No selection changes the pair $(\rs_i,\Hh_i)$ of a later event.
\end{assumption}

\begin{theorem}[Risk control in expectation]\label{thm:gate-exp}
Under Assumption~\ref{ass:gate}(a) and~(b), for every $\alphalev\in(0,1)$ and every $\ncal\ge1$,
\begin{equation}\label{eq:thm-exp}
\E\bigl[\Lg_{\ncal+1}(\thrhat)\bigr]\le\alphalev ,
\end{equation}
where the mean is taken over the calibration events and the test event, given the training set.
\end{theorem}

\begin{proposition}[Containment]\label{prop:containment}
Let Assumption~\ref{ass:gate}(c) hold, and let a record selector act only at events that are released at a threshold $\thr$, which may be random.
Then $\FI_i\le\Lg_i(\thr)$ at every event, whatever the selector has observed or learned before.
Under all parts of Assumption~\ref{ass:gate} and with $\thr=\thrhat$, the probability of an incorrect selection at the test event is at most $\alphalev$.
Over a fixed number of test events that each fulfill the assumption, the expected rate of incorrect selections per event is then also at most $\alphalev$, in every order of the events.
\end{proposition}

The theorem follows the argument of conformal risk control \cite{angelopoulos2022conformal}.
The selector may learn online, while the score and the threshold stay frozen.
The restriction of a learner to actions that a separate mechanism allows is known as shielding in safe reinforcement learning \cite{alshiekh2017safe}.
Both statements are proved here by hand and are not part of the formal verification of Appendix~\ref{app:lean}.

\begin{proof}[Proof of Theorem~\ref{thm:gate-exp}]
As a function of $\thr$, the loss $\Lg_i(\thr)$ is 0 up to $\rs_i$ and equals $\Hh_i$ above it.
It is therefore non-decreasing and left-continuous, and $\Lg_i(0)=0$ because $\rs_i\ge0$.
The mean loss over all $\ncal+1$ events and its largest admissible threshold are
\begin{equation}\label{eq:app-full}
\Rhat(\thr)=\frac{1}{\ncal+1}\sum_{i=1}^{\ncal+1}\Lg_i(\thr),
\qquad
\thr'=\sup\bigl\{\thr\in[0,1]:\ \Rhat(\thr)\le\alphalev\bigr\}.
\end{equation}
The function $\Rhat$ has the same properties as each loss.
The set under the supremum therefore contains 0 and also $\thr'$ itself, so $\Rhat(\thr')\le\alphalev$.
Since $\Lg_{\ncal+1}(\thr)\le1$, every threshold that fulfills the condition of Equation~\eqref{eq:crc} also fulfills $\Rhat(\thr)\le\alphalev$.
Hence $\thrhat\le\thr'$, which is also true for $\thrhat=0$, and $\Lg_{\ncal+1}(\thrhat)\le\Lg_{\ncal+1}(\thr')$.

The threshold $\thr'$ is a symmetric function of the $\ncal+1$ pairs, and these are exchangeable.
The losses $\Lg_1(\thr'),\ldots,\Lg_{\ncal+1}(\thr')$ therefore have the same mean, and
\begin{equation}\label{eq:app-step3}
\E\bigl[\Lg_{\ncal+1}(\thrhat)\bigr]
\le\E\bigl[\Lg_{\ncal+1}(\thr')\bigr]
=\E\bigl[\Rhat(\thr')\bigr]
\le\alphalev .
\end{equation}
This proves Equation~\eqref{eq:thm-exp}.
\end{proof}

\begin{proof}[Proof of Proposition~\ref{prop:containment}]
Without a selection, $\FI_i=0\le\Lg_i(\thr)$.
With a selection, the event is released, so $\rs_i<\thr$.
The selection contains the first candidate and can be incorrect only if this candidate is incorrect, so $\FI_i\le\Hh_i=\Lg_i(\thr)$.
By part~(d), the selector does not change the pair of a test event, and Theorem~\ref{thm:gate-exp} gives $\E[\FI_{\ncal+1}]\le\E[\Lg_{\ncal+1}(\thrhat)]\le\alphalev$.
For a fixed number of test events, this holds for each of them, so the mean of the indicators over them has an expectation of at most $\alphalev$, whatever their order.
\end{proof}

The bound of the theorem holds for the mean over calibration samples and events, so the rate after one calibration or on one forum can lie above the level.
It counts incorrect selections per event, and the precision of the selections is not bounded.
It also holds for a gate that releases nothing, so the number of correct selections has to be measured.
In the method, a record is retrieved only after a detected failure.
The bound then holds per issue when part~(b) is fulfilled with events drawn from all issues, and per failed issue when it is fulfilled with events drawn from failed issues.
New issues come after the calibration events and have larger memories, so part~(b) is an assumption in deployment and does not follow from the design.
It can fail when the proportion of issues with a correct record in memory changes.

\subsection{Experiment on public forums}\label{subsec:learner}

The experiment used duplicate questions of twelve public forums \cite{hoogeveen2015cqadupstack} in the format of a retrieval benchmark \cite{thakur2021beir}.
An older question represents a record, the title of a later question for the query, and the duplicate mark of a person for the label of a correct record.
No agent read a selected record, so its benefit for a repair was not measured.
An event is a question with at least one marked duplicate among the older questions.
The first collection comprises \FNv{forum.first.events} events of seven software forums (android, gis, programmers, tex, unix, webmasters and wordpress).
The second collection comprises \FNv{forum.second.events} events of five other forums (english, gaming, mathematica, physics and stats).
At each event, the marked duplicates were removed before the ranking with probability 0.5, by one draw that was kept for all splits.
The term statistics still counted them.
An event without them is termed unanswerable, and every selection at it is incorrect.
It represents an issue whose repair was never stored.
Notices in the texts that revealed the correct record, and records younger than the query, had been removed before these numbers were computed.

For each collection, \FNv{forum.first.splits} random splits were drawn.
The training set took 40\% of the events of every forum.
The other events were pooled, permuted at random and split into halves for calibration and test, which gives Assumption~\ref{ass:gate}(b) for every test event.
Parts~(a) and~(d) hold because the score was fitted on the training set and no selection changes the memory of another event.
The splits are not ordered in time, so the score and the threshold can rest on questions that are later than a test event.
In a further run on the software forums, the proportion of answerable events was halved in the test set alone, which violates part~(b).

Four selection rules were compared (Table~\ref{tab:naming}).
The gate with the similarity score and the gate with the learned score select the first candidate at every released event.
LinUCB in the gate is a linear contextual bandit \cite{li2010contextual} behind the learned score, which is initialized again in every split and learns from the net rewards of its own selections.
At a released event, it selects the first candidate, the first three or none.
The cost-aware selector uses the learned score with the smaller of $\thrhat$ and a second threshold that maximizes the net reward on the calibration events.
The results on the software forums were used in its design, and those on the five other forums were not.
All four fulfill Assumption~\ref{ass:gate}(c) and act at released events only, so Proposition~\ref{prop:containment} covers them.

The net reward of a selection of $m_i$ records at event $i$ is $2\,(1-\FI_i)-4\,\FI_i-0.01\,m_i$, and it is 0 when nothing is selected.
The weights were set by hand as in \cite{iscan2026remember}.
With them, the selection of one record has a positive expected net reward only if it is correct with a probability above 0.668.

The rates of incorrect and of correct selections are taken over the test events, and the precision over all selections of all splits.
The primary comparison was the gate with the learned score at $\alphalev=0.05$.
The bound of Theorem~\ref{thm:gate-exp} was counted as violated when the mean rate of incorrect selections over the splits exceeded $\alphalev+2\,\mathrm{SE}$, where $\mathrm{SE}$ is the standard deviation of the rates of the splits divided by the square root of their number.
This criterion was fixed before the first run.
The rules had already been run on the same forums before the texts and the records were cleaned, so this was no blind evaluation.
The splits share the same questions, so $\mathrm{SE}$ describes the random split and not the variation over new forums.
Further rules and the level 0.10 were run as well, and their rates are not reported.

\section{Prompts, settings and records}\label{app:details}

A record begins with the report of a function and its failing test and ends with a resolution.
Table~\ref{tab:record-kinds} shows the resolutions for one function of HumanEvalFix, whose faulty line is \mbox{\texttt{max\_depth -= 1}}.
All records were generated automatically.
For the extra attempts, the function, its arguments and its variables were renamed in the repair records and in the incorrect-patch records, and an overfitting-patch record kept the names in the function study.
The settings of the experiments are listed in Table~\ref{tab:run-settings}.

Every attempt in a clean context saw the following prompt.
An attempt with feedback also saw the failed solution and the output of its tests.
The part in the middle, from \enquote{The issue memory} on, was shown in an attempt with a record only.
{\footnotesize
\begin{verbatim}
You repair Python functions. Reply with the complete corrected function in one
```python code block and nothing else.

Issue: `<name>()` gives <symptom>.
Current code: <code>
Failing check: <check>

The issue memory returned this earlier report. It may or may not apply to this issue.
<record>

Fix the function.
\end{verbatim}
}

{\footnotesize\renewcommand{\arraystretch}{1.08}
\begin{longtable}{@{}l >{\raggedright\arraybackslash}p{76mm} r r@{}}
\caption{Kinds of record, with the resolution for one function.}\label{tab:record-kinds}\\
\toprule
 & & \multicolumn{2}{c}{\hd{Functions}} \\
\cmidrule(l){3-4}
\hd{Kind} & \hd{Resolution} & HumanEvalFix & MBPP+ \\
\midrule
\endfirsthead
\toprule
 & & \multicolumn{2}{c}{\hd{Functions}} \\
\cmidrule(l){3-4}
\hd{Kind} & \hd{Resolution} & HumanEvalFix & MBPP+ \\
\midrule
\endhead
\bottomrule
\endfoot
Repair & Replace \texttt{max\_depth -= 1} with \texttt{depth -= 1} & 108 & 274 \\
Diagnosis & The cause was variable misuse at the line \texttt{max\_depth -= 1}. & 108 & 274 \\
Symptom only & None yet, the report is still open. & 108 & 274 \\
Incorrect patch & Replace \texttt{if c == '(':} with \texttt{if c != '(':} & 108 & 274 \\
Of another function & Replace \texttt{if current\_depth < 0:} with \texttt{if current\_depth == 0:} & 108 & 274 \\
Overfitting patch & Replace \texttt{max\_depth -= 1} with \texttt{depth -= 2} & 33 & 94 \\
\end{longtable}}

{\footnotesize\renewcommand{\arraystretch}{1.08}
\begin{longtable}{@{}>{\raggedright\arraybackslash}p{27mm} >{\raggedright\arraybackslash}p{\dimexpr\linewidth-27mm-2\tabcolsep\relax}@{}}
\caption{Settings of the experiments.}\label{tab:run-settings}\\
\toprule
\hd{Item} & \hd{Setting} \\
\midrule
\endfirsthead
\toprule
\hd{Item} & \hd{Setting} \\
\midrule
\endhead
\bottomrule
\endfoot
LLMs & Quantized to about 4 bits per weight, context window of 4,096 tokens, at most 900 output tokens \\
\addlinespace[1.5pt]
Execution of tests & No network access, timeout of 5 seconds per test set and one rerun with 30 seconds \\
\addlinespace[1.5pt]
HumanEvalFix & 164 functions, of which 36 were excluded because no incorrect patch could be made or the visible tests do not detect the fault, 20 were used for tuning and \FNv{q4.tasks} for the study \\
\addlinespace[1.5pt]
MBPP+ & 378 functions, of which 104 were excluded by rules that need no attempt. Of these, 33 repeated other functions, 32 had unsuitable tests or results, 9 had a slow correct solution, and for 30 no usable fault or record could be made. For each of the others, one injected fault at one place that fails a visible test was sampled \\
\addlinespace[1.5pt]
Pairs of attempts & Two retries are two different ones of the three logged retries, averaged over the six ordered pairs. A retry and an attempt with a record are averaged over all nine pairs \\
\addlinespace[1.5pt]
Streams & Functions and logged attempts sampled uniformly with replacement, two retries on the same function without replacement. Intervals from 1,000 bootstrap resamples of the functions with 40 streams each \\
\addlinespace[1.5pt]
Budgets & 5 for the records and 3 for the retries, which are refused within 130 uses with a probability of 0.09 at the rates of the function study. The further memory-free attempt where the records are suspended has an account of its own with a budget of 3 \\
\addlinespace[1.5pt]
Learned policies & Thompson sampling with one Dirichlet posterior per arm over the outcomes correct, falsely accepted and rejected. With shared posteriors, one posterior per attempt and state in which it is made, for all orders that make it. Upper confidence bound with $R\sqrt{2\ln t/n}$ for the range $R$ of the net reward. Explore-first, with ten pulls of every arm and then the best one. $\varepsilon$-greedy, with a random arm at probability 0.1. The arms are the retry, the record and none, and for up to two attempts also two retries and both orders of a retry and a record. The arm of no attempt has the known reward 0 and is never explored. The prior is uniform, ties are broken at random, and each policy learns only from the arm that it has pulled \\
\addlinespace[1.5pt]
Learned selector & At most one attempt per issue, the retry, the record or none, with an account with a budget of 5 for each source. In Table~\ref{tab:choosers-all}, a fair coin selects between the retry and the record until a betting test at the level 0.05 shows that the record is better, and then on one issue in ten. In Table~\ref{tab:streams}, the outcomes of three attempts of every source are observed on every issue \\
\addlinespace[1.5pt]
Simulated streams & 400 streams of 130 failed issues, with immediate assessments and two retries without an account. The issues differ in difficulty, with standard deviations of 0.5 between projects and 1.5 between issues on the logistic scale, so an issue with a failed attempt is harder for the next one. In the first four settings of Table~\ref{tab:streams}, an attempt with a record differs from a retry by a constant shift on this scale, which is chosen to give the stated difference in mean reward. Memory-free attempts correct on one in ten failed issues. False rejection rate of 3\%. An attempt with a repair record correct with probability 0.85. No attempt with a record correct in the last two settings of Table~\ref{tab:streams} \\
\addlinespace[1.5pt]
Real repairs & Changes of one function and a test file with at most 40 lines. Records are earlier changes of the project that alter code and either a test or, by their description, a fault. Changes that contain or undo the whole repair excluded. Retrieved, last and random changes truncated to 60 lines \\
\addlinespace[1.5pt]
Published runs & Runs with equal settings in both conditions. The hidden tests serve as the verifier, except on SWE-bench Verified and for tests written by the agent. Seven bugs with their own repair in the added context excluded \\
\end{longtable}}

\end{document}